%% file: main.tex
\documentclass[10pt,twocolumn,letterpaper]{article}
\pdftrailerid{}
\ifdefined\pdfsuppressptexinfo\pdfsuppressptexinfo=-1\fi
\usepackage[pagenumbers]{cvpr}

\input{preamble}
\usepackage{booktabs}
\usepackage{multirow}
\usepackage{colortbl}
\usepackage{amsmath,amssymb}
\usepackage{xspace}
\usepackage{microtype}
\usepackage{graphicx}
\usepackage{adjustbox}

\definecolor{cvprblue}{rgb}{0.21,0.49,0.74}
\usepackage[pagebackref,breaklinks,colorlinks,allcolors=cvprblue]{hyperref}

\def\confName{CVPR}
\def\confYear{2027}

\newcommand{\nfe}{NFE\xspace}
\newcommand{\xhat}{\hat{x}_0}
\newcommand{\hps}{HPSv2.1\xspace}

\input{tab/human_macros}   

\title{Rethinking the Final Update: Recovering Quality\\ in Few-Step Diffusion with Distilled Students}

\input{authors}

\begin{document}
\maketitle
\input{fig/teaser}
\input{sec/0_abstract}
\input{sec/1_intro}
\input{sec/2_related}
\input{sec/3_method}
\input{sec/4_experiments}
\input{sec/5_conclusion}
\input{sec/6_llm}
{
    \small
    \label{mark:refs}
    \nocite{ahn2026correction,balaji2022ediffi,lin2024vqascore,liu2023omsdpm,liu2026dmsampler,lu2026pid,pan2024tstitch,xu2023imagereward,yan2024hybridsd}
    \bibliographystyle{ieeenat_fullname}
    \bibliography{main}
}

\clearpage
\input{arxiv_supplement}

\end{document}

%% file: preamble.tex
\usepackage{cuted} 

\usepackage{currfile} 

\usepackage{caption} 



%% file: tab/human_macros.tex
\def\humanAaRaters{eight}
\def\humanAaP{63}

\def\humanAaTies{24}

\def\humanAbP{54}

\def\humanAbTies{26}

\def\humanCaP{87}

\def\humanCaTies{8}
\def\humanDaRaters{six}
\def\humanDaP{84}

\def\humanDaTies{7}

%% file: authors.tex
\author{%
WANG JING$^{1}$\qquad Lin Dehui$^{1}$\qquad CHEN LIU$^{1}$\\
Jovin Ng$^{1}$\qquad Chee Keong Kwoh$^{1}$\qquad Zhuoyi Lin$^{2}$\\[0.3em]
$^{1}$Nanyang Technological University\\
$^{2}$Agency for Science, Technology and Research (A*STAR)
}
\hypersetup{pdfauthor={WANG JING, Lin Dehui, CHEN LIU, Jovin Ng, Chee Keong Kwoh, Zhuoyi Lin}}

%% file: fig/teaser.tex
\begin{strip}
\centering
\includegraphics[width=\textwidth]{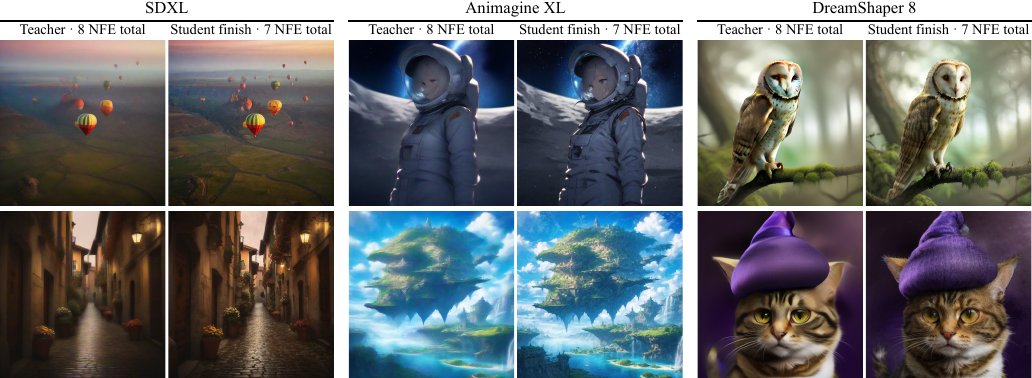}
\captionsetup{hypcap=false}
\captionof{figure}{\textbf{Same first three updates; only the final update changes.} Left: the teacher's four-step sampler (8~network evaluations, NFE). Right: our \mbox{S-Finish}, which computes the last update with one call of the base model's public student (7~NFE, no training). Same prompt and noise in each pair; prompts selected by us.}
\captionsetup{hypcap=true}
\label{fig:teaser}
\end{strip}

%% file: sec/0_abstract.tex
\begin{abstract}
In few-step text-to-image diffusion, DDIM, DPM-Solver++ and flow-matching Euler end with an update that returns the denoiser's posterior-mean estimate, averaging out the detail the last noisy latent leaves undecided. Keeping the preceding trajectory fixed and replacing only this update by the ODE solution from the same latent closes 14--48\% of the four-step HPSv2.1 gap to a long run on SD1.5, SDXL, SD3 and FLUX.1-dev, yet removes only 2--8\% of the squared distance to the long run's image: the last update mainly decides how well the image is rendered. A distilled student approximates this solution in one evaluation. Our \emph{Student Finish} (S-Finish) keeps the teacher's first $N{-}1$ updates and computes the last with the model's public distilled student, without training or added network evaluations. Blind human raters preferred S-Finish over the teacher's own last update on held-out prompts in $85\%$ and $87\%$ of non-tie judgements on SD1.5 (Hyper-SD, LCM) and in $64\%$ on SD3, and it raises HPSv2.1 by $0.008$--$0.038$ on all four models. At equal cost, the student alone scores higher on learned preference, but on SD1.5 S-Finish stays closer to real photographs: on held-out COCO prompts, seven evaluations with the Hyper-SD finish reach the KID of the 50-evaluation teacher.
\end{abstract}

%% file: sec/1_intro.tex
\section{Introduction}
\label{sec:intro}

Deterministic solvers~\cite{song2021ddim,lu2022dpmsolverpp} let text-to-image diffusion models sample in four to eight steps, but these images remain worse than those of a long run with many steps. Existing methods narrow this gap by optimizing the time grid~\cite{karras2022edm,sabour2024ays} or raising the solver order~\cite{zhao2023unipc}; both act on the sampler as a whole. Yet individual updates play different roles. Each intermediate update ends at a lower noise level, where later updates can still refine its result, whereas the final update must map the remaining noisy latent $x_{t_N}$ to a clean image, with no later update to correct it. We ask how much of the gap this update alone can close when the preceding updates are kept fixed.

DDIM~\cite{song2021ddim}, DPM-Solver++~\cite{lu2022dpmsolverpp} and the Euler sampler of flow matching~\cite{lipman2023flow,liu2023flow} all end the same way: the final update returns the network's denoised prediction $\xhat$ at $x_{t_N}$. This estimate approximates the posterior mean $\mathbb{E}[x_0\mid x_{t_N},c]$~\cite{robbins1956empirical,efron2011tweedie}, the average of all clean latents still consistent with $x_{t_N}$. Detail that $x_{t_N}$ leaves undecided is therefore averaged out rather than chosen, as in regression-based super-resolution~\cite{saharia2022sr3}, and the more so the larger the last step~\cite{xiao2022ddgan}. Classifier-free guidance~\cite{ho2022cfg} shifts this mean but does not turn it into a sample. Consistency models have replaced the mean in inverse problem solvers~\cite{xu2024cmposterior}, yet how much of the few-step quality gap this averaging causes has not been measured.

We isolate the final update to directly assess its contribution to the few-step quality gap. For each prompt and initial noise, we fix the first $N{-}1$ updates of the base model, the \emph{teacher}, and replace only its final update by $x^\star$, the endpoint of its guided probability-flow ODE from the same $x_{t_N}$ (32 substeps), a single image instead of an average. At four steps on SD1.5, SDXL, SD3 and FLUX.1-dev, this closes $14$--$48\%$ of the \hps gap~\cite{wu2023hpsv2} to a long run of the teacher, and the whole KID gap on SD1.5 and SD3, yet removes only $2$--$8\%$ of the squared latent distance to the long run's image (\cref{fig:headroom}). The first $N{-}1$ updates decide what the image shows; the last one mainly decides how well it is rendered. We call this gain the \emph{terminal headroom}. Reaching $x^\star$, however, takes 32 sub-steps; recovering it within the sampler's budget calls for a model that approximates $x^\star$ in one evaluation.

\IfFileExists{fig/fig2.pdf}{%
\begin{figure}[t]
  \centering
  \includegraphics[width=0.96\columnwidth]{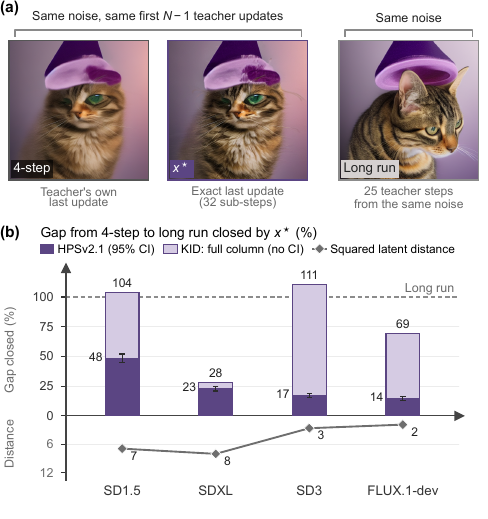}
        \caption{\textbf{Terminal headroom at $N{=}4$} (development split). Replacing only the last update by $x^\star$, the result of 32 teacher sub-steps from the same latent, improves how the image is rendered, not what it shows. (a)~SD1.5: $x^\star$ keeps the content of the four-step image; a long teacher run does not. (b)~Share of the gap to the long run that $x^\star$ closes in \hps (dark; 95\% bootstrap intervals), KID (light) and squared latent distance (grey). $N{=}8$: \cref{tab:headroom}.}
  \label{fig:headroom}
\end{figure}
}{}

Distilled students are built for such large steps~\cite{song2023consistency,luo2023lcm,zheng2024tcd,ren2024hypersd,yin2024dmd2}: a consistency student maps any point of the teacher's ODE trajectory to its end, so from $x_{t_N}$ it approximates $x^\star$ in one evaluation. Our \emph{Student Finish} (\emph{\mbox{S-Finish}}) keeps the teacher's first $N{-}1$ updates and computes the final one with one call of the model's public student (\cref{fig:teaser,fig:overview}), with no training, new hyperparameter or added evaluation. It recovers most of the terminal headroom, and at four steps five of nine students, DMD2 and Hyper-SDXL most of all, recover more than $x^\star$ does, because their training adds a prior of their own. This prior is why the student takes only the final update: earlier, where updates still decide what the image shows, a student step also raises preference but moves the images away from real photographs. Diversity distillation~\cite{gandikota2025diversity} gives the first step to the base model for diversity; we give the last step to the student.

Human raters prefer \mbox{S-Finish}: in blind pairs on held-out prompts, they chose the Hyper-SD and LCM finishes over the teacher's own final update in $\humanDaP\%$ and $\humanCaP\%$ of non-tie judgements on SD1.5, and the Hyper-SD3 finish in $\humanAaP\%$ on SD3. The learned scores agree: at four steps, \mbox{S-Finish} raises \hps by $0.008$ to $0.038$ on all four models and lowers KID~\cite{binkowski2018kid} with every student but the adversarial SDXL-Lightning, also with LCM and TCD, which were not tuned with a preference reward~\cite{luo2023lcm,zheng2024tcd}. In both learned scores and human judgements, the gain shrinks as the final update starts from a lower noise level, and in learned scores none remains by fourteen steps, as the averaging argument predicts.

\paragraph{Contributions.}
\begin{enumerate}[label=\arabic*),leftmargin=*,itemsep=1pt,topsep=2pt]
  \item We uncover a key conceptual distinction in few-step diffusion sampling: the final update governs rendering rather than content. Replacing only this update with the ODE solution recovers up to half of the \hps gap to a long run, while removing only $2$--$8\%$ of the squared latent distance.
  \item We propose \textbf{Student Finish (\mbox{S-Finish})}, a plug-in method that delegates this update to one call of the model's public distilled student, without training or added evaluations. At four steps it raises \hps on all four models in tests registered in advance, and in a blind pairwise study raters prefer it in $\humanAaP$ to $\humanCaP\%$ of non-tie judgements on SD3 and SD1.5.
  \item We model the student's output as the ODE solution plus a prior from distillation, which explains when the gain vanishes, why the student takes only the final update, and why students with a strong prior surpass ODE solution.
  \item We find that, at equal cost, the student alone scores higher on learned preference, while on SD1.5 \mbox{S-Finish} is more diverse and closer to real photographs, also ControlNet.
\end{enumerate}

%% file: sec/2_related.tex
\section{Related work}
\label{sec:related}

\paragraph{Few-step distillation.}
Progressive distillation~\cite{salimans2022progressive} repeatedly compresses two teacher updates into one. Consistency models~\cite{song2023consistency} and LCM~\cite{luo2023lcm,luo2023lcmlora} map any point of the probability-flow ODE trajectory to its endpoint, and CTM~\cite{kim2024ctm} and TCD~\cite{zheng2024tcd} to intermediate noise levels as well. ADD~\cite{sauer2023add} and SDXL-Lightning~\cite{lin2024lightning} add an adversarial loss to teacher supervision. DMD~\cite{yin2024dmd} and DMD2~\cite{yin2024dmd2} match the teacher's distribution through diffusion scores, with a regression loss (DMD) or an adversarial loss on real images (DMD2), and TDM~\cite{luo2025tdm} matches marginals along the trajectory. Hyper-SD~\cite{ren2024hypersd} combines segmented consistency distillation with human feedback and score distillation. CrossDistill~\cite{liu2026crossdistill} (for video) and DP-DMD~\cite{wu2026dpdmd} preserve diversity by training the first, high-noise steps with a different objective and the remaining steps with distribution matching; we make this split at inference time, without training.

\paragraph{Combining models during sampling.}
Starodubcev~\etal~\cite{starodubcev2024student} find that raters prefer the student's sample to the teacher's in about 30\% of cases; a quality estimator decides per prompt whether to keep it or to improve it with the teacher, by regeneration or SDEdit' s style refinement~\cite{meng2022sdedit}. Distillation++~\cite{park2025distillationpp} guides the student's early steps with score distillation from the teacher. Closest to our work, diversity distillation~\cite{gandikota2025diversity} lets the base model take the first of four DMD2 steps on SDXL, because a distilled model fixes the composition in that step; this restores diversity at the student's cost, whereas steps of the base model at the end do not. ReSeed~\cite{tang2026reseed} instead trains small biases that act only in the student's first step (see also \cref{sec:ablations}). None of these methods, nor the hybrid samplers in \cref{tab:related}, gives only the last update of the teacher's sampler to an existing distilled student, or measures what that update is worth.

\paragraph{The final update and the posterior mean.}
A denoiser trained with squared error predicts the posterior mean~\cite{robbins1956empirical,efron2011tweedie}, which averages the modes of a multimodal posterior and blurs regression based restoration~\cite{saharia2022sr3}; the denoising distribution becomes more multi-modal as the step grows~\cite{xiao2022ddgan}. Denoising the final Langevin sample closes the FID gap between annealed Langevin sampling and GANs~\cite{jolicoeur2021asm}, and deterministic samplers end with the same prediction. For inverse problems, Xu~\etal~\cite{xu2024cmposterior} argue that the posterior mean lies off the image manifold while the probability-flow ODE solution does not, and replace the mean by a consistency model. We apply this replacement to the last update of a text-to-image sampler and measure it against the teacher's own ODE solution from the same latent. Some students gain more than this solution while ending farther from it, which the posterior-mean argument alone does not explain. Such as Vouitsis~\etal~\cite{vouitsis2024inconsistencies} find that consistency models trained directly on ODE solutions solve the ODE more accurately but produce worse samples. Other work improves every update of the sampler: higher-order solvers~\cite{lu2022dpmsolverpp,zhang2023deis,zhao2023unipc}, step schedules~\cite{karras2022edm,lin2024commonflaws,sabour2024ays,tong2025ld3}, guidance~\cite{ho2022cfg,kynkaanniemi2024interval} and Restart sampling~\cite{xu2023restart}. \Cref{sec:ablations} compares several at equal cost.

%% file: sec/3_method.tex
\section{Refining the final sampling update}
\label{sec:method}

\subsection{Preliminaries}
\label{sec:prelim}

A noisy latent is formed as $x_t=\alpha_t x_0+\sigma_t\epsilon$, where $x_0$ is a clean latent and $\epsilon\sim\mathcal{N}(0,I)$.
SD1.5 and SDXL use variance preserving schedules with $\alpha_t^2+\sigma_t^2=1$ and predict the noise $\epsilon$.
SD3 and FLUX.1-dev use rectified flows~\cite{liu2023flow,esser2024sd3}, with $t\in[0,1]$, $\alpha_t=1-t$, $\sigma_t=t$, and velocity target $v=\epsilon-x_0$.
Conditioned on a prompt $c$, either parameterization gives a denoised prediction
\begin{equation}
  \xhat =
  \begin{cases}
    (x_t-\sigma_t\hat\epsilon_\theta)/\alpha_t, & \text{variance preserving},\\
    x_t-t\,\hat v_\theta, & \text{rectified flow},
  \end{cases}
  \label{eq:x0}
\end{equation}
where the arguments $(x_t,t,c)$ of the predictions are omitted.
For an ideal predictor trained with a squared error, $\xhat$ is the posterior mean $\mathbb{E}[x_0\mid x_t,c]$~\cite{efron2011tweedie,robbins1956empirical}.
Classifier-free guidance~\cite{ho2022cfg} forms $\hat{x}_{0,\varnothing}+w(\hat{x}_{0,c}-\hat{x}_{0,\varnothing})$, which for $w>1$ extrapolates past the conditional posterior mean, away from the unconditional one; FLUX.1-dev instead takes an embedded guidance scale as an input~\cite{flux2024}. Every prediction below includes the guidance used at inference.

We study deterministic samplers that integrate the probability-flow ODE~\cite{song2021score} on a grid $t_1>\cdots>t_N>t_{N+1}=0$, with $\alpha_0=1$ and $\sigma_0=0$.
We call the base model with its sampler the \emph{teacher} and its distilled variants the \emph{students}.
After its first $N-1$ updates, the teacher reaches $x_{t_N}$, the input to its last update.

\subsection{Posterior mean versus ODE solution}
\label{sec:terminal}

DDIM~\cite{song2021ddim} recombines the clean and noise estimates at $t_i$ to reach the next node, $x_{t_{i+1}}=\alpha_{t_{i+1}}\xhat+\sigma_{t_{i+1}}\hat\epsilon_\theta$; for rectified flows, $\hat\epsilon_\theta=x_t+(1-t)\hat v_\theta$, so this recombination is exactly the Euler update.
Every update but the last ends at a lower noise level, where later updates can still refine the image; the last one, at $t_{N+1}=0$, returns $\xhat(x_{t_N},t_N,c)$ itself.
So do the DPM-Solver++ configuration we use~\cite{lu2022dpmsolverpp} and UniPC~\cite{zhao2023unipc}, whose last updates are first order.
Detail that $x_{t_N}$ leaves undecided is therefore averaged out rather than chosen, and the image is blurrier~\cite{saharia2022sr3}, the more so the larger the last step~\cite{xiao2022ddgan}.
On SD1.5, with or without guidance, $\xhat$ indeed lies at the mean of 16 stochastic samples drawn from the same $x_{t_N}$ (within $1.3$ standard errors), and at $N{=}4$, on $60\%$ of the prompts, it is farther from every sample than any sample is from its nearest neighbour (DreamSim).
We therefore fix the teacher's first $N-1$ updates and compare three completions from the same $x_{t_N}$:
\begin{enumerate}[leftmargin=*,itemsep=1pt,topsep=2pt]
  \item \textbf{Teacher prediction:} the standard last update, $\xhat$.
  \item \textbf{Teacher continuation:} $K$ guided teacher sub-steps from $t_N$ to $0$, which converge to $x^\star$, the solution at $t{=}0$ of the guided probability-flow ODE started from $x_{t_N}$.
  \item \textbf{Student prediction:} one call $f_\phi(x_{t_N},t_N,c)$ of a distilled student.
\end{enumerate}
The continuation measures what refining the last interval can gain; the student, how much of it one evaluation recovers.

\subsection{Measuring terminal headroom}
\label{sec:oracle_method}
\label{sec:oracle}

We compute $x^\star$ with $K{=}32$ sub-steps, DDIM on the variance preserving models and Euler on the rectified flows, at the teacher's guidance; with 16 sub-steps, mean \hps changes by less than $0.001$ at $N{=}4$ and $8$.
For a metric $Q$ computed on matched prompts and initial noise, the \emph{terminal headroom}
\begin{equation}
  H=Q(x^\star)-Q(\xhat)
  \label{eq:headroom}
\end{equation}
is what solving the ODE over the last interval adds to the standard last update, and $H/(Q_{\mathrm{long}}-Q(\xhat))$ is the share of the gap to a long teacher run that it closes. A student can add more than $H$.

At four updates, $x^\star$ closes $14$ to $48\%$ of the \hps gap on the four models (\cref{fig:headroom}). It lowers KID to the level of the long run on SD1.5 ($9.0\to3.3$; long run: $3.5$) and SD3 ($12.8\to9.6$; long run: $9.9$), and closes a quarter of the KID gap on SDXL and two thirds on FLUX.1-dev. Yet it removes only $2$ to $8\%$ of the squared latent distance to the long run's output: the last update decides how the image is rendered, not what it shows. With a smaller last step the headroom shrinks: at $N{=}8$ it is at most $0.006$ \hps on every model.

\subsection{S-Finish}
\label{sec:student_finish}

\begin{figure}[t]
  \centering
  \includegraphics[width=\columnwidth]{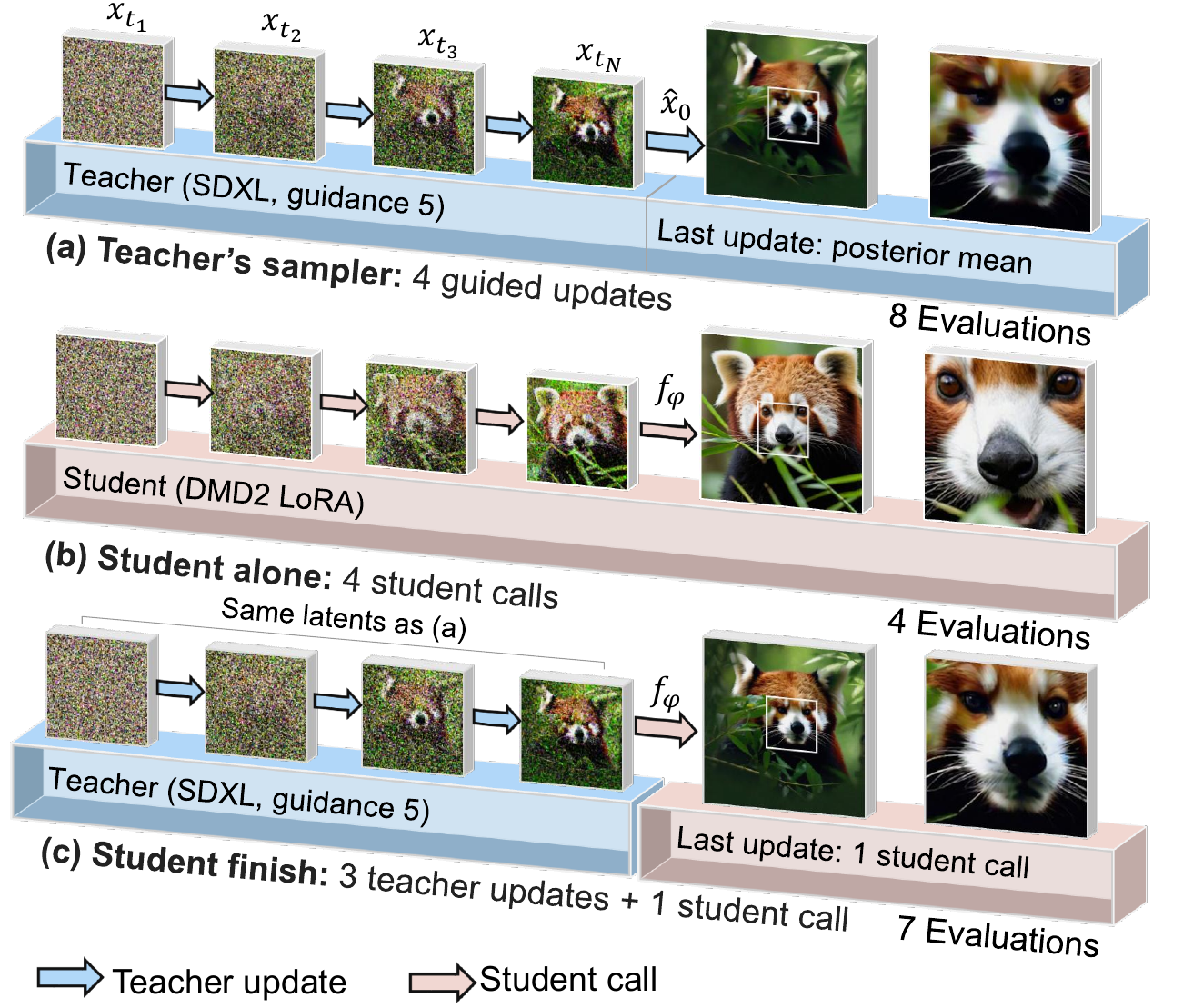}
  \caption{\textbf{\mbox{S-Finish} at four updates.}
  SDXL with DMD2, using the same prompt, initial noise, and time grid in all rows.
  (a) The teacher (8 \nfe). (b) The student alone (4 \nfe).
  (c) \mbox{S-Finish}: the first three teacher updates of (a), then one student call on the same $x_{t_N}$ (7 \nfe).
  Blue and pink indicate teacher and student updates.
  Intermediate latents are decoded with the VAE; white boxes mark enlarged regions.}
  \label{fig:overview}
\end{figure}

The \emph{student finish} (\mbox{S-Finish}) keeps the teacher's first $N{-}1$ updates and computes only the last one with the student (\cref{fig:overview}):
\begin{equation}
  x_0^{\mathrm{student}}=f_\phi(x_{t_N},t_N,c),
  \label{eq:finish}
\end{equation}
where $f_\phi$ is the denoised prediction of the model's public LoRA student, obtained from its noise or velocity output through \cref{eq:x0}, at its default guidance: none for the SD1.5 and SDXL students, $w{=}3$ for Hyper-SD3 and embedded guidance $3.5$ for Hyper-FLUX. The sampler is otherwise unchanged, and nothing is trained or tuned. Counting conditional and unconditional predictions as separate network function evaluations (\nfe), \mbox{S-Finish} uses $2N{-}1$ instead of $2N$ on SD1.5 and SDXL, and as many as the teacher on SD3 ($2N$) and FLUX.1-dev ($N$).

\paragraph{Why does a student help?}
\label{sec:account}
A student's output at $x_{t_N}$ consists of an approximation of $x^\star$ and the student's learned shift. Consistency students~\cite{song2023consistency,luo2023lcm,zheng2024tcd} are trained to map any point of the teacher's ODE trajectory to its end, so at $x_{t_N}$ they aim at $x^\star$. Students such as Hyper-SD, SDXL-Lightning and DMD2~\cite{ren2024hypersd,lin2024lightning,yin2024dmd2} are trained towards the teacher's distribution of images or a reward rather than the end of its trajectory. They approximate $x^\star$ in part and add the student's \emph{prior} as a learned shift not produced by the teacher's ODE. Closer agreement with $x^\star$ therefore need not mean a better image~\cite{vouitsis2024inconsistencies}. This account makes three predictions, which we test in \cref{sec:ablations}.

\noindent\textbf{Noise level (P1):} The noisier the last node, the more detail $\xhat$ averages out and the farther it lies from $x^\star$, so the gain should follow the noise level of the last node rather than $N$, and vanish when this level is low.

\noindent\textbf{Position (P2):} A student step at an earlier node feeds the next update, and the teacher's remaining updates still solve the ODE, so the step adds mainly its prior; preference should rise but fidelity fall, and both can improve only near the end.

\noindent\textbf{Type of student (P3):} With $u=x^\star-\xhat$, a consistency student should move from $\xhat$ along $u$ and end closer to $x^\star$ than $\xhat$ is, whereas a student with a larger prior also moves orthogonally to $u$; it may then end farther from $x^\star$ than $\xhat$ and still be preferred, since the mean is optimal for squared error, not for perceptual quality~\cite{blau2018perception}.

%% file: sec/4_experiments.tex
\section{Experiments}
\label{sec:experiments}

\input{tab/results}

\subsection{Setup}
\label{sec:setup}

\paragraph{Models, solvers and students.}
We use Stable Diffusion 1.5~\cite{rombach2022ldm} at $512^2$ with DPM-Solver++~\cite{lu2022dpmsolverpp} (DDIM~\cite{song2021ddim} in the placement ablation), SDXL~\cite{podell2024sdxl} at $1024^2$ with DPM-Solver++, SD3-medium~\cite{esser2024sd3} at $1024^2$ without its T5 text encoder, with flow-matching Euler and time shift 3, and the guidance-distilled FLUX.1-dev~\cite{flux2024} at $1024^2$ with flow-matching Euler on its pipeline's grid and embedded guidance $3.5$ (one evaluation per step). Teacher steps use guidance $w{=}5$ ($3.5$ on FLUX.1-dev) on an $N$-node ``trailing'' grid that starts from the schedule's last, highest-noise timestep~\cite{lin2024commonflaws}, and \cref{sec:ablations} compares other grids. The \emph{long run} is the same sampler with 25 steps (28 on SD3 and FLUX.1-dev). The students, public LoRA adapters of each teacher at their default settings, are the Hyper-SD one-step LoRA~\cite{ren2024hypersd} (human feedback), LCM-LoRA~\cite{luo2023lcmlora} and TCD~\cite{zheng2024tcd} (no human feedback) on SD1.5, the four-step Hyper-SDXL, SDXL-Lightning~\cite{lin2024lightning} (adversarial) and DMD2~\cite{yin2024dmd2} (distribution matching) on SDXL, the four-step Hyper-SD3 on SD3, which uses guidance ($w{=}3$) and so costs two evaluations, and the eight- and sixteen-step Hyper-FLUX on FLUX.1-dev.

\paragraph{Data and splits.}
Prompts come from the COCO Karpathy test captions~\cite{lin2014coco,karpathy2015} (3000 sampled once, split into 1000 development and 2000 held-out) and from PartiPrompts~\cite{yu2022parti} (300 held out, 25 per category). Development experiments use the first 300 development captions unless stated otherwise. The held-out evaluation uses the 300 held-out PartiPrompts and the 2000 held-out COCO captions for SD1.5, and the first 600 held-out COCO captions for SD3, SDXL and FLUX.1-dev.

\paragraph{Metrics.}
\hps~\cite{wu2023hpsv2} and PickScore~\cite{kirstain2023pickscore} measure learned human preference, CLIP score~\cite{radford2021clip} (ViT-L/14, cosine $\times100$) measures prompt adherence, and FID~\cite{heusel2017fid} and KID~\cite{binkowski2018kid} measure the distance to a reference set, COCO photos unless stated. A high-frequency (HF) ratio, the share of spectral energy above a quarter of the Nyquist frequency, measures sharpness. Diversity is the mean pairwise DreamSim~\cite{fu2023dreamsim} and LPIPS~\cite{zhang2018lpips} distance among the images of four seeds. All comparisons are paired by prompt and seed, and we report mean paired differences with 95\% bootstrap intervals over prompts. FID and KID are set-level metrics, and the standard errors of KID and of paired KID differences are computed over the generated images by half-sampling.

\paragraph{Protocol.}
Before generating any held-out image, we registered the held-out tests with their margins. For SD1.5 and SD3, these are \hps at $N{=}4$ and $8$, HF ratio at $N{=}4$, and non-inferiority of CLIP score at $N{=}8$ and of \hps at $N{=}25$ and $28$. A second registration added ten \hps tests for SDXL and FLUX.1-dev. After Holm correction, only the non-inferiority of CLIP score on SD3 at $N{=}8$ fails (\cref{sec:plugin}). All other results are exploratory. The supplement lists every test (\cref{tab:decisions}) and gives the full tables and the protocol of the human study.

\IfFileExists{fig/fig4.pdf}{%
\begin{figure*}[t]
  \centering
  \includegraphics[width=\textwidth]{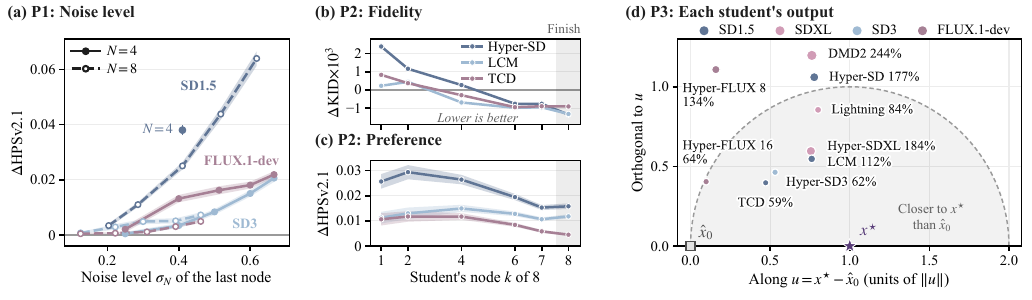}
  \caption{\textbf{Testing the three predictions} (development split). (a) P1. \hps gain of \mbox{S-Finish} against the noise level $\sigma_N$ of the last node, with filled markers for $N{=}4$ and open markers for $N{=}8$. The noise level is moved by the time shift of the grid on SD3 and FLUX.1-dev and directly on SD1.5, where $\sigma_N=\sigma/(\alpha+\sigma)$ ($t_N{=}62$ to $500$ gives $0.20$ to $0.62$). (b), (c) P2. Change in KID and \hps on SD1.5 when the student takes only the update at node $k$ of the teacher's eight-node grid. (d) P3. Each student's output at $N{=}4$, as its components along $u=x^\star-\xhat$ and orthogonal to $u$ (in units of $\|u\|$), labelled with (and sized by) the share of the \hps headroom it recovers. Inside the shaded semicircle, an output is closer to $x^\star$ than $\xhat$ is. Bands and bars show 95\% intervals.}
  \label{fig:oracle}
\end{figure*}
}{}

\subsection{Main results}
\label{sec:plugin}

\paragraph{Four steps.}
At $N{=}4$, \mbox{S-Finish} raises \hps and PickScore with every student on every held-out set. The \hps gain is $+0.008$ to $+0.038$, with intervals far from zero, and is positive on $82$ to $100\%$ of the prompts (\cref{tab:effects_full}). On held-out COCO, the SD1.5 finish also lowers KID from $8.15$ to $3.47$ ($-4.68\pm0.28$, \cref{tab:effects}) and FID from $49.7$ to $38.7$ (\cref{tab:main}). LCM and TCD, which were not tuned with a preference reward, gain $+0.023$ and $+0.012$. In the second registration, the DMD2, Hyper-SDXL and Lightning finishes gain $+0.034$, $+0.025$ and $+0.012$ on SDXL, and the eight- and sixteen-step Hyper-FLUX finishes $+0.017$ and $+0.008$ on FLUX.1-dev (\cref{tab:decisions}). All but Lightning also lower KID. In wall-clock time, \mbox{S-Finish} is up to $9\%$ faster than the teacher (one evaluation fewer on SD1.5 and SDXL) and at most $1\%$ slower (SD3, \cref{tab:latency}).

\paragraph{Eight steps and more.}
At $N{=}8$, the same students gain $+0.001$ to $+0.011$ \hps, Lightning aside. CLIP score drops on COCO prompts by $0.1$ to $0.5$, but replacing the last update by $x^\star$ lowers it just as much ($-0.1$ to $-0.5$), so the drop is not specific to the student. On SD3 this drop, $-0.25$ $[-0.35,-0.15]$, fails the non-inferiority test we had registered. On the trailing grids we test, the gain is largest at four steps and, except for Lightning, within $0.004$ \hps of zero from fourteen steps on (\cref{fig:dose}), where the registered non-inferiority tests ($N{=}25$ and $28$) pass. SDXL-Lightning degrades when the last update starts from lower noise. Its finish raises \hps at $N{=}4$ ($+0.012$) but lowers it at $N{=}8$ ($-0.003$, as we had registered) and $N{=}16$ ($-0.006$), because this adversarial student produces artefacts when called at $t\le125$. The student must therefore be reliable at the noise level of the last node, and consistency students are trained for every noise level.

\subsection{Ablations}
\label{sec:ablations}
\label{sec:mechanism}

\IfFileExists{tab/alternatives.tex}{%
\begin{table}[t]
  \centering
      \caption{\textbf{Other ways to improve the four-step sampler} (SD1.5, $N{=}4$, development prompts). Differences to the teacher's default sampler on the same prompts and seeds (KID$\times10^3$). Teacher rows give its default sampler and the best of eight other settings at equal cost for \hps and for KID, and Last update rows other ways to compute this update. Bold marks the best with at most eight evaluations. $^{a}$ 1000 prompts instead of 300.}
  \label{tab:alternatives}
  \footnotesize
  \setlength{\tabcolsep}{5pt}
  \renewcommand{\arraystretch}{0.95}
  \input{tab/alternatives}
\end{table}
}{}
\IfFileExists{fig/keeps.pdf}{%
\begin{figure*}[t]
  \centering
  \includegraphics[width=\textwidth]{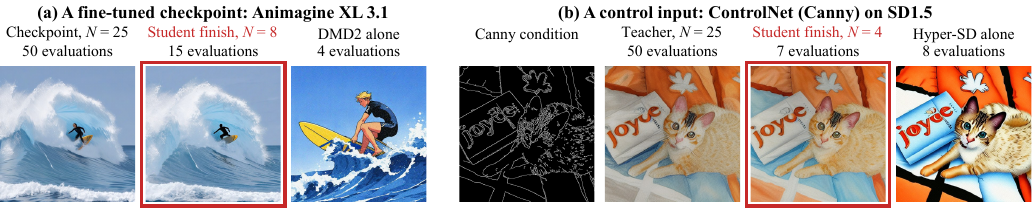}
  \caption{\textbf{What \mbox{S-Finish} keeps and the student alone does not} (COCO captions). The 50-evaluation reference and \mbox{S-Finish} share the initial noise, and the students alone use their own samplers. (a) Animagine XL~3.1, a fine-tune of SDXL, with the base model's DMD2 student. \mbox{S-Finish} keeps the look of the checkpoint's own images, while DMD2 alone does not. (KID above the floor is $12.7$ for DMD2 alone with 4 evaluations, $4.7$ for \mbox{S-Finish} with 7, and $1.5$ for the \mbox{S-Finish} image shown, with 15.) (b) SD1.5 with a Canny ControlNet at every evaluation, including the student call. At about the same cost, Hyper-SD alone follows the edges but changes colour and contrast (KID $7.6$, against $1.9$ for \mbox{S-Finish} and $2.5$ for the 50-evaluation teacher). Numbers in \cref{tab:custom_xl,tab:budget}, more examples in \cref{fig:finetune,fig:control}.}
  \label{fig:keeps}
\end{figure*}
}{}

\IfFileExists{tab/budget.tex}{%
\begin{table*}[t]
  \centering
   \caption{\textbf{The same budget spent in two ways}, the teacher with \mbox{S-Finish} (shaded) or the student by itself for eight steps, at 8 and 16 evaluations (held-out COCO captions, 300 unless stated, exploratory). \mbox{S-Finish} (Hyper-SD) uses its one-step LoRA, Hyper-SD its eight-step LoRA, and Hyper-SD-CFG the eight-step LoRA that keeps guidance ($w{=}5$). F1 measures the agreement between the edges of the image and the Canny condition. KID$\times10^3$ is measured against COCO photos, and $\Delta$KID$_{\text{own}}$ against samples from the checkpoint's own long run, relative to the noise floor (the $N{=}25$ row). Bold marks the best value within each budget, and $\pm$ gives the standard error. $^{a}$ The LCM version of DreamShaper 8 released by its author, which exists only for this fine-tune (--).}
  \label{tab:budget}
  \scriptsize
  \setlength{\tabcolsep}{2.8pt}
  \renewcommand{\arraystretch}{0.95}
  \adjustbox{max width=\textwidth}{\input{tab/budget}}
\end{table*}
}{}

\paragraph{The gain follows the noise level of the last node (P1).}
\Cref{fig:oracle}a separates the effect of $t_N$ from that of $N$. With $N{=}8$ fixed on SD1.5 and the last node moved to $t_N\in\{62,125,250,375,500\}$, the gain of \mbox{S-Finish} rises monotonically from $+0.003$ to $+0.064$ \hps, and its KID reduction from $1.3$ to $10.6$ points. At $t_N{=}250$, the four-step grid gains $+0.038$ and an eight-step grid ending at the same node $+0.025$. The noise level thus explains most of the gain, and a coarser grid before the last node adds to it. On SD3 and FLUX.1-dev, moving the last node with the time shift of the grid gives the same rise, at $N{=}4$ and $8$.

\paragraph{Fidelity improves only at the last nodes (P2).}
We move the single student step to node $k$ of the teacher's eight-node grid, at equal cost (\cref{fig:oracle}b,c). The fidelity gain appears only at the end. With each of the three students, a student step at node 1 or 2 raises KID and a step at node 6, 7 or 8 lowers it. With Hyper-SD, KID goes from $2.4$ points above the teacher at node 1 to $1.4$ below at node 8 (from $+2.2$ to $-1.3$ on SD3). The preference gain appears at every node, as \hps and PickScore rise for every $k$. A student step at node 2 or 4 even raises \hps more than \mbox{S-Finish}, because the student's sharp prediction there fixes the composition and changes the image (LPIPS to the teacher's image $0.33$ to $0.44$ at node 1, at most $0.10$ at node 8). Giving the student more of the last updates raises \hps further but costs diversity and, eventually, fidelity. In the run of \cref{tab:tail} (four-step LoRA), when Hyper-SD takes all eight updates, DreamSim among four seeds is $0.35$ and KID $10.4$, against $0.40$ and $4.6$ for \mbox{S-Finish} and $0.41$ and $7.3$ for the teacher.

\paragraph{Where each student's output lies (P3).}
\Cref{fig:oracle}d places each student's output at $N{=}4$ relative to $\xhat$ and $x^\star$. On SD1.5, SDXL and SD3, every student moves along $u$ (cosine $0.53$ to $0.80$), as an ODE solver would, and also orthogonally to $u$. The orthogonal part is $0.4$ to $0.6\,\|u\|$ for TCD, LCM, Hyper-SD3 and Hyper-SDXL, which end about a third closer to $x^\star$ than $\xhat$. It is $0.9$ to $1.2\,\|u\|$ for Lightning, Hyper-SD and DMD2, and the Hyper-FLUX students move almost only orthogonally. Three students, Hyper-SD, DMD2 and the eight-step Hyper-FLUX, end outside the shaded semicircle, farther from $x^\star$ than $\xhat$. Yet these three recover the most headroom on their models. Within each model, Lightning aside, the larger the orthogonal part, the more headroom a student recovers ($59\%$ for TCD, $112\%$ for LCM and $177\%$ for Hyper-SD on SD1.5). More than $100\%$ cannot come from solving the ODE, since $x^\star$ itself recovers exactly $100\%$, so the excess comes from the student's prior.

\paragraph{Other ways to improve the sampler.}
\Cref{tab:alternatives} compares other options on SD1.5 at $N{=}4$. Of eight other teacher settings at the same eight evaluations (step grids, among them Karras~\cite{karras2022edm} and Align Your Steps~\cite{sabour2024ays}, solvers and guidance scales), the best for \hps gains $+0.005$ but raises KID, and the best for KID lowers \hps, so tuning the teacher trades one metric for the other. Removing guidance from the last update lowers \hps and raises KID. An unsharp mask on the teacher's image reaches the HF ratio of \mbox{S-Finish}, but at most a third of its \hps gain. Four guided sub-steps for the last update gain $+0.016$ with six extra evaluations, and $x^\star$ gains $+0.022$ with $70$ evaluations in total. One student call gains $+0.013$ to $+0.038$ with one evaluation fewer. On SD3 and FLUX.1-dev we sweep the time shift of the grid at equal cost. With the shift that is best for the teacher, \mbox{S-Finish} adds $+0.021$ and $+0.022$ at $N{=}4$, with lower KID (\cref{tab:grids_flow}).

\subsection{S-Finish versus the student alone}
\label{sec:what}

\label{sec:allocation}
A distilled student can also be run by itself (\cref{fig:overview}b). \Cref{tab:budget} spends the same evaluations in two ways, on the teacher with \mbox{S-Finish} or on eight steps of the student alone.

\paragraph{Preference.}
On \hps, the eight-step Hyper-SD student alone is ahead of the teacher with the better of its two finishes by $0.012$ to $0.043$ at eight evaluations and, with guidance, by $0.007$ to $0.021$ at sixteen (SD1.5 with and without ControlNet, and two fine-tunes of SD1.5). LCM-LoRA alone is within $0.005$ of that finish.

\paragraph{What the teacher with a finish keeps.}
On the 2000 held-out COCO captions , eight steps of the Hyper-SD or LCM student alone are farther from the photographs than even the four-step teacher (KID $9.7$ and $12.4$, against $8.2$). The teacher with a Hyper-SD finish reaches KID $3.5$ and FID $38.7$ at seven evaluations (FID $50.2$ for Hyper-SD alone), the level of the 50-evaluation teacher (KID $3.9$, FID $39.5$, \cref{tab:heldout_se}). At sixteen evaluations it reaches KID $3.1$, against $7.7$ for the guided student alone.
ControlNet~\cite{zhang2023controlnet} is trained for the base model. With its Canny model at every teacher evaluation, and the control input also given to the student call, the Hyper-SD finish raises the edge F1 at $N{=}4$ from $0.68$ to $0.82$ and lowers KID from $5.2$ to $1.9$. With seven evaluations it matches or beats the 50-evaluation teacher on every metric but CLIP score. With eight evaluations, the students alone follow the edges more closely, but have lower CLIP scores and two to four times the KID of \mbox{S-Finish} with the same student.

\paragraph{Fine-tuned checkpoints.}
Few fine-tuned checkpoints have their own student, so users apply the base model's student to them, and we measure KID against samples from the checkpoint's own long run. At eight evaluations, the eight-step Hyper-SD student alone is closer to these samples than the Hyper-SD finish and within $0.6$ of the LCM finish, on DreamShaper~8~\cite{dreamshaper8} and on Realistic Vision~5.1~\cite{realisticvision51} (\cref{tab:custom}). At sixteen evaluations, the teacher with the LCM finish stays at the floor ($+0.1$ on both) and the guided student alone is $0.5$ to $0.7$ above it. The Hyper-SD finish moves \emph{away} from DreamShaper's samples at $N{=}8$ ($+1.9$ against $+0.4$ for the teacher), so whether a student's prior stays within the teacher's distribution depends on the student. On Animagine XL~3.1~\cite{animaginexl31}, an anime fine-tune of SDXL, DMD2 alone draws in a style the checkpoint does not use (\cref{fig:keeps}a).

\paragraph{Other base models and pipelines.}
On SD3, the Hyper-SD3 students alone, which use classifier-free guidance, score higher on \hps than the teacher with a finish and are also closer to the model's own samples at both budgets. On SDXL, the four-step students alone are as close to these samples as the four-step finish or closer. Inside SDEdit~\cite{meng2022sdedit} on SD1.5, \mbox{S-Finish} adds $+0.005$ to $+0.021$ \hps and stays closer to the source image.
\label{sec:gates}

\subsection{Human study}
\label{sec:human}

\IfFileExists{fig/human.pdf}{%
\begin{figure}[t]
  \centering
  \includegraphics[width=\columnwidth]{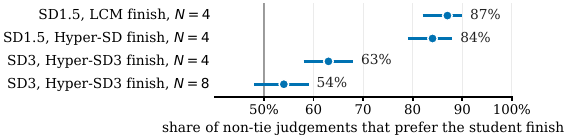}
  \caption{\textbf{Human preference} for \mbox{S-Finish} over the teacher's last update (blind pairs of held-out images, Wilson 95\% intervals). Ties are excluded. From top to bottom, they make up $\humanCaTies$, $\humanDaTies$, $\humanAaTies$ and $\humanAbTies\%$ of the judgements.}
  \label{fig:human}
\end{figure}
}{}

Because learned scorers may favour students trained on human preference data, consenting volunteers judged blind pairs of held-out images that differ only in the last update (50 pairs per comparison, sides randomised, ``can't tell'' allowed), and judgements by the authors were not counted. On SD3, where the student gains least on the learned scores, \humanAaRaters{} raters preferred \mbox{S-Finish} at $N{=}4$ in $\humanAaP\%$ of non-tie judgements (\cref{fig:human}). At $N{=}8$ the share is $\humanAbP\%$, with an interval that includes one half, so the preference weakens when the last step is smaller, as with the learned scores. On SD1.5 at $N{=}4$, \humanDaRaters{} raters preferred the Hyper-SD and LCM finishes in $\humanDaP\%$ and $\humanCaP\%$ of non-tie judgements.

%% file: tab/results.tex
\begin{table*}[t]
  \centering
   \caption{\textbf{Main results on held-out prompts (SD1.5 and SD3): only the last update changes.} Within a block, all rows share the initial noise and the teacher's first $N{-}1$ updates; they differ only in who takes the last update: the teacher, or one call of a public distilled student at the same or one fewer network evaluation (NFE). Hyper-SD is tuned on human preference; LCM and TCD are not. Every \hps gain over the teacher has a 95\% bootstrap interval above zero; bold: best of each block in each column. No prompt here was used during development. $^{\dagger}$: comparisons registered before the held-out images were generated; on SD1.5 the registered tests use PartiPrompts, and the LCM and TCD rows were added later on the same captions and noise. KID is descriptive; the standard error of each difference to the teacher is at most $0.4$.}
  \label{tab:effects}
  \scriptsize
  \setlength{\tabcolsep}{3pt}
  \begin{tabular*}{\textwidth}{@{\extracolsep{\fill}}l*{10}{c}@{}}
  \toprule
   & \multicolumn{5}{c}{$N{=}4$ steps} & \multicolumn{5}{c}{$N{=}8$ steps} \\
  \cmidrule(lr){2-6}\cmidrule(l){7-11}
  Last update by & NFE & HPSv2.1$\uparrow$ & PickScore$\uparrow$ & CLIP$\uparrow$ & KID$\times10^3{\downarrow}$ & NFE & HPSv2.1$\uparrow$ & PickScore$\uparrow$ & CLIP$\uparrow$ & KID$\times10^3{\downarrow}$ \\
  \midrule
  \multicolumn{11}{@{}l}{\emph{SD1.5}: U-Net, DPM-Solver++, CFG $w{=}5$; 2000 held-out COCO captions} \\
  Teacher & 8 & 0.2088 & 20.46 & 25.38 & \hphantom{0}8.15 & 16 & 0.2431 & 21.14 & \textbf{26.14} & 4.47 \\
  Hyper-SD & 7 & \textbf{0.2471} & \textbf{21.36} & \textbf{25.86} & \hphantom{0}3.47 & 15 & \textbf{0.2540} & \textbf{21.45} & 25.95 & \textbf{3.10} \\
  LCM & 7 & 0.2323 & 20.88 & 25.49 & \hphantom{0}\textbf{3.28} & 15 & 0.2512 & 21.30 & 25.96 & 3.59 \\
  TCD & 7 & 0.2208 & 20.67 & 25.44 & \hphantom{0}4.66 & 15 & 0.2461 & 21.21 & 26.03 & 3.71 \\
  \midrule
  \multicolumn{11}{@{}l}{\emph{SD3-medium}: MM-DiT, flow-matching Euler, CFG $w{=}5$; 600 held-out COCO captions} \\
  Teacher & 8 & 0.2062 & 20.58 & 25.31 & 12.84 & 16 & 0.2623 & 21.85 & \textbf{26.77} & 8.62 \\
  Hyper-SD3$^{\dagger}$ (CFG $w{=}3$) & 8 & \textbf{0.2145} & \textbf{20.73} & \textbf{25.36} & \textbf{10.25} & 16 & \textbf{0.2660} & \textbf{21.94} & 26.52 & \textbf{7.59} \\
  \bottomrule
  \end{tabular*}
\end{table*}

%% file: tab/alternatives.tex
\begin{tabular}{@{}llrrr@{}}
\toprule
\multicolumn{2}{@{}l}{Method} & NFE & $\Delta$HPSv2.1 & $\Delta$KID \\
\midrule
\multirow{3}{*}{Teacher} & Default & 8 & $0$ & $0$ \\
 & Guidance $7.5$ & 8 & $+0.005$ & $+2.0$ \\
 & Align Your Steps & 8 & $-0.003$ & $-1.9$ \\
\midrule
\multirow{3}{*}{Last update} & Unguided$^{a}$ & 7 & $-0.008$ & $+1.4$ \\
 & 4 guided sub-steps & 14 & $+0.016$ & $-4.0$ \\
 & 32 guided sub-steps ($x^\star$) & 70 & $+0.022$ & $-5.7$ \\
\midrule
\multirow{3}{*}{\mbox{S-Finish}} & TCD & 7 & $+0.013$ & $-3.6$ \\
 & LCM & 7 & $+0.024$ & $\mathbf{-4.7}$ \\
 & Hyper-SD & 7 & $\mathbf{+0.038}$ & $-4.3$ \\
\bottomrule
\end{tabular}

%% file: tab/budget.tex
\scriptsize\setlength{\tabcolsep}{8.25pt}%
\begin{tabular}{lccccccccccc}
\toprule
 & & \multicolumn{3}{c}{SD1.5 (2000 captions)} & \multicolumn{4}{c}{SD1.5 + Canny ControlNet} & \multicolumn{3}{c}{DreamShaper 8 (SD1.5 fine-tune)} \\
\cmidrule(lr){3-5}\cmidrule(lr){6-9}\cmidrule(lr){10-12}
Sampler & NFE & HPS$\uparrow$ & CLIP$\uparrow$ & KID$\downarrow$ & F1$\uparrow$ & HPS$\uparrow$ & CLIP$\uparrow$ & KID$\downarrow$ & HPS$\uparrow$ & CLIP$\uparrow$ & $\Delta$KID$_{\text{own}}\!\downarrow$ \\
\midrule
Teacher, $N{=}4$ & 8 & 0.209 & 25.4 & 8.2\,{\tiny$\pm$0.2} & 0.68 & 0.227 & \textbf{25.7} & 5.2\,{\tiny$\pm$0.3} & 0.247 & 25.8 & $+4.8${\tiny$\,\pm\,$0.6} \\
\rowcolor{gray!12} \mbox{S-Finish} (Hyper-SD) & 7 & 0.247 & \textbf{25.9} & 3.5\,{\tiny$\pm$0.2} & 0.82 & 0.243 & 25.5 & \textbf{1.9}\,{\tiny$\pm$0.2} & 0.272 & \textbf{26.0} & $+3.3${\tiny$\,\pm\,$0.2} \\
\rowcolor{gray!12} \mbox{S-Finish} (LCM) & 7 & 0.232 & 25.5 & \textbf{3.3}\,{\tiny$\pm$0.1} & 0.82 & 0.240 & 25.4 & 2.2\,{\tiny$\pm$0.2} & 0.262 & 25.8 & $\mathbf{+0.8}${\tiny$\,\pm\,$0.2} \\
Hyper-SD, $N{=}8$ & 8 & \textbf{0.280} & 25.7 & 9.7\,{\tiny$\pm$0.2} & 0.87 & \textbf{0.255} & 25.0 & 7.6\,{\tiny$\pm$0.5} & \textbf{0.307} & 25.9 & $+1.4${\tiny$\,\pm\,$0.2} \\
LCM, $N{=}8$ & 8 & 0.250 & 24.5 & 12.4\,{\tiny$\pm$0.2} & \textbf{0.90} & 0.248 & 24.6 & 5.8\,{\tiny$\pm$0.5} & 0.275 & 25.1 & $+1.5${\tiny$\,\pm\,$0.3} \\
DreamShaper-LCM, $N{=}8^{a}$ & 8 & -- & -- & -- & -- & -- & -- & -- & 0.278 & 25.3 & $+1.8${\tiny$\,\pm\,$0.2} \\
\midrule
Teacher, $N{=}8$ & 16 & 0.243 & \textbf{26.1} & 4.5\,{\tiny$\pm$0.1} & 0.78 & 0.237 & \textbf{25.8} & 3.6\,{\tiny$\pm$0.3} & 0.277 & \textbf{26.6} & $+0.4${\tiny$\,\pm\,$0.2} \\
\rowcolor{gray!12} \mbox{S-Finish} (Hyper-SD) & 15 & 0.254 & 26.0 & \textbf{3.1}\,{\tiny$\pm$0.2} & 0.82 & 0.245 & 25.6 & \textbf{1.8}\,{\tiny$\pm$0.2} & 0.284 & 26.5 & $+1.9${\tiny$\,\pm\,$0.3} \\
\rowcolor{gray!12} \mbox{S-Finish} (LCM) & 15 & 0.251 & 26.0 & 3.6\,{\tiny$\pm$0.1} & 0.82 & 0.243 & 25.6 & 2.2\,{\tiny$\pm$0.2} & 0.284 & 26.4 & $\mathbf{+0.1}${\tiny$\,\pm\,$0.1} \\
Hyper-SD-CFG, $N{=}8$ & 16 & \textbf{0.275} & \textbf{26.1} & 7.7\,{\tiny$\pm$0.3} & \textbf{0.85} & \textbf{0.252} & \textbf{25.8} & 3.9\,{\tiny$\pm$0.2} & \textbf{0.291} & \textbf{26.6} & $+0.7${\tiny$\,\pm\,$0.2} \\
\midrule
Teacher, $N{=}25$ & 50 & 0.254 & 26.1 & 3.9\,{\tiny$\pm$0.1} & 0.80 & 0.241 & 25.6 & 2.5\,{\tiny$\pm$0.3} & 0.284 & 26.8 & 0 {\tiny(floor)} \\
\bottomrule
\end{tabular}

%% file: sec/5_conclusion.tex
\section{Limitations and conclusion}
\label{sec:limitations}
\label{sec:conclusion}

\mbox{S-Finish} needs a large last step and a student that works at its noise level. No gain remains from 14 steps on, and SDXL-Lightning, which produces artefacts at low noise, loses from 8 steps on. A student trained with human feedback can also move the result away from the teacher's own samples. If learned preference is the goal, the same evaluations are better spent on the student alone, which on SD3 is also closer to the model's own samples. The human study covers two of the four models.

The last update of a deterministic few-step sampler returns a posterior mean, which averages out the detail that the last noisy latent leaves undecided. At four steps, solving the teacher's ODE over this step instead closes 14 to 48\% of the \hps gap to a long run and a quarter to all of the KID gap. \mbox{S-Finish}, one call of the model's public distilled student in its place, recovers at least $59\%$ of this preference headroom without an extra network evaluation, from SD1.5 to FLUX.1-dev. At four steps, it raises \hps with every student on all four models in tests registered in advance, and blind human raters prefer it in $\humanAaP$ to $\humanCaP\%$ of non-tie judgements. When running the teacher with few steps, let the student take the last step.\label{mark:mainend}

%% file: sec/6_llm.tex
\section*{LLM Usage Statement}\label{mark:llm}
This work studies few-step sampling of text-to-image diffusion models. LLMs are not part of the proposed method, the baselines or the evaluation, and no LLM was used to generate images, scores or any other data that enter the results. Large language models were used as coding and writing polishing assistants under the authors' direction: to implement the sampling, assist to change code in its tests and the experiment configurations, to summarise related work, and to assist with manuscript polishing and language editing. All AI-assisted code and text were reviewed and revised by the authors. The authors independently verified the reported experimental results and take full responsibility for the methods, findings and final content of this paper.

%% file: arxiv_supplement.tex
\setcounter{table}{0}
\setcounter{figure}{0}
\renewcommand{\theHsection}{supp.\arabic{section}}
\renewcommand{\theHsubsection}{supp.\arabic{section}.\arabic{subsection}}
\renewcommand{\theHfigure}{supp.\arabic{figure}}
\renewcommand{\theHtable}{supp.\arabic{table}}
\input{supplement/sec/X_supple}

%% file: supplement/sec/X_supple.tex
\makeatletter
\newcommand{\supplementbibcite}[2]{\@ifundefined{b@#1}{\bibcite{#1}{#2}}{}}
\renewcommand{\hyper@natlinkstart}[1]{}
\renewcommand{\hyper@natlinkend}{}
\renewcommand{\hyper@natlinkbreak}[2]{#1}
\makeatother
\supplementbibcite{fu2023dreamsim}{{9}{2023}{{Fu et~al.}}{{Fu, Tamir, Sundaram, Chai, Zhang, Dekel, and Isola}}}
\supplementbibcite{gandikota2025diversity}{{10}{2026}{{Gandikota and Bau}}{{}}}
\supplementbibcite{meng2022sdedit}{{34}{2022}{{Meng et~al.}}{{Meng, He, Song, Song, Wu, Zhu, and Ermon}}}
\supplementbibcite{park2025distillationpp}{{36}{2025}{{Park et~al.}}{{Park, Lee, and Ye}}}
\supplementbibcite{song2021ddim}{{47}{2021{}}{{Song et~al.}}{{Song, Meng, and Ermon}}}
\supplementbibcite{podell2024sdxl}{{37}{2024}{{Podell et~al.}}{{Podell, English, Lacey, Blattmann, Dockhorn, M{\"u}ller, Penna, and Rombach}}}
\supplementbibcite{starodubcev2024student}{{50}{2024}{{Starodubcev et~al.}}{{Starodubcev, Fedorov, Babenko, and Baranchuk}}}
\supplementbibcite{tang2026reseed}{{51}{2026}{{Tang et~al.}}{{Tang, Wang, Cheng, and Saukh}}}

\setcounter{section}{0}
\renewcommand{\thesection}{\Alph{section}}
\renewcommand{\thetable}{S\arabic{table}}
\renewcommand{\thefigure}{S\arabic{figure}}

\newenvironment{supplementwideblock}[1][table]{%
  \par\addvspace{\medskipamount}%
  \noindent\begin{minipage}{\textwidth}%
  \captionsetup{type=#1}%
  \centering
}{%
  \end{minipage}\par\addvspace{\medskipamount}%
}
\newenvironment{supplementcoltable}{%
  \par\addvspace{\medskipamount}%
  \noindent\begin{minipage}{\dimexpr(\textwidth-\columnsep)/2\relax}%
  \captionsetup{type=table}%
  \centering
}{%
  \end{minipage}\par\addvspace{\medskipamount}%
}

\onecolumn
\ifdefined\nolinenumbers\nolinenumbers\fi
\raggedbottom
\captionsetup{font=small}
{\centering\Large\textbf{Rethinking the Final Update: Recovering Quality\\
in Few-Step Diffusion with Distilled Students\\[0.4em] Supplementary Material}\par}
\smallskip
{\small\noindent\textbf{Cross-reference to the submitted main paper.}
The supplementary displays below are numbered in order of appearance.
The mapping is submitted number $\to$ number in this supplement.\par
\noindent\textbf{Tables.} S1 $\to$ \ref{tab:decisions}, S2 $\to$ \ref{tab:related}, S10 $\to$ \ref{tab:main}, S14 $\to$ \ref{tab:headroom}, S15 $\to$ \ref{tab:effects_full}, S17 $\to$ \ref{tab:tail}, S21 $\to$ \ref{tab:grids_flow}, S27 $\to$ \ref{tab:latency}, S33 $\to$ \ref{tab:custom}, S35 $\to$ \ref{tab:custom_xl}, S37 $\to$ \ref{tab:heldout_se}.\par
\noindent\textbf{Figures.} S10 $\to$ \ref{fig:dose}, S12 $\to$ \ref{fig:finetune}, S13 $\to$ \ref{fig:control}.\par}
\medskip

\begin{supplementwideblock}
  \raggedright
  \section{Statistical Tests}
  \label{supp:prereg}
  \centering
  \caption{\textbf{First pre-registration: SD1.5 and SD3.}
  $A$ is the teacher finish and $B$ is the student finish at the same $N$.
  The table reports paired bootstrap confidence intervals.
  For a non-inferiority test with margin $m>0$, the lower confidence
  bound for $B-A$ must exceed $-m$.}
  \label{tab:decisions}
  \scriptsize
  \setlength{\tabcolsep}{3pt}
  \renewcommand{\arraystretch}{1.15}
  \adjustbox{max width=\linewidth}{%
    \begin{tabular}{@{}llrl@{}}
      \toprule
      ID & Pre-registered claim & $B-A$ [95\% CI] & Result \\
      \midrule
      C1a & SD1.5, $N{=}4$: Hyper-SD finish $>$ teacher finish (HPSv2.1) & +0.0315 [+0.0295, +0.0337] & Pass \\
      C1b & SD1.5, $N{=}8$: Hyper-SD finish $>$ teacher finish (HPSv2.1) & +0.0094 [+0.0082, +0.0105] & Pass \\
      C1c & SD1.5, $N{=}4$: TCD finish $>$ teacher finish (HPSv2.1) & +0.0088 [+0.0078, +0.0099] & Pass \\
      C1d & SD1.5, $N{=}4$: LCM finish $>$ teacher finish (HPSv2.1) & +0.0188 [+0.0173, +0.0206] & Pass \\
      C1e & SD3, $N{=}4$: Hyper-SD3 finish $>$ teacher finish (HPSv2.1) & +0.0083 [+0.0075, +0.0091] & Pass \\
      C1f & SD3, $N{=}8$: Hyper-SD3 finish $>$ teacher finish (HPSv2.1) & +0.0037 [+0.0031, +0.0043] & Pass \\
      C2a & SD1.5, $N{=}25$: non-inferior on HPSv2.1 (margin 0.002) & +0.0007 [-0.0000, +0.0014] & Pass \\
      C2b & SD3, $N{=}28$: non-inferior on HPSv2.1 (margin 0.002) & +0.0010 [+0.0004, +0.0015] & Pass \\
      C3a & SD1.5, $N{=}4$: higher HF ratio & +0.032 [+0.029, +0.036] & Pass \\
      C3b & SD3, $N{=}4$: higher HF ratio & +0.004 [+0.004, +0.005] & Pass \\
      C4a & SD1.5, $N{=}8$: non-inferior on CLIP (margin 0.3) & +0.07 [-0.07, +0.21] & Pass \\
      C4b & SD3, $N{=}8$: non-inferior on CLIP (margin 0.3) & -0.25 [-0.35, -0.15] & \textbf{Fail} \\
      \bottomrule
    \end{tabular}%
  }
\end{supplementwideblock}

\begin{supplementwideblock}
  \ContinuedFloat
  \caption{\textbf{Second pre-registration: SDXL and FLUX.1-dev} (continued).
  The metric is HPSv2.1. The student finish is arm $B$ except in C5f,
  where the teacher is arm $B$. All ten tests pass the Holm correction for the second registration. Before the second registration, SDXL
  images for the first 300 of the 600 COCO prompts had already been
  generated and scored with HPSv2.1 using the same comparison arms
  and seed.}
  \scriptsize
  \setlength{\tabcolsep}{3pt}
  \renewcommand{\arraystretch}{1.15}
  \adjustbox{max width=\linewidth}{%
    \begin{tabular}{@{}llrl@{}}
      \toprule
      ID & Pre-registered claim & $B-A$ [95\% CI] & Result \\
      \midrule
      C5a & SDXL, $N=4$: DMD2 wins & +0.0342 [+0.0332, +0.0352] & Pass \\
      C5b & SDXL, $N=4$: Hyper-SDXL wins & +0.0254 [+0.0245, +0.0262] & Pass \\
      C5c & SDXL, $N=4$: SDXL-Lightning wins & +0.0124 [+0.0115, +0.0133] & Pass \\
      C5d & SDXL, $N=8$: DMD2 wins & +0.0088 [+0.0082, +0.0094] & Pass \\
      C5e & SDXL, $N=8$: Hyper-SDXL wins & +0.0066 [+0.0061, +0.0072] & Pass \\
      C5f & SDXL, $N=8$: SDXL-Lightning loses & +0.0029 [+0.0023, +0.0035] & Pass \\
      C5g & FLUX.1-dev, $N=4$: Hyper-FLUX (8-step) wins & +0.0173 [+0.0163, +0.0182] & Pass \\
      C5h & FLUX.1-dev, $N=4$: Hyper-FLUX (16-step) wins & +0.0084 [+0.0078, +0.0089] & Pass \\
      C5i & FLUX.1-dev, $N=8$: Hyper-FLUX (8-step) wins & +0.0013 [+0.0010, +0.0016] & Pass \\
      C5j & FLUX.1-dev, $N=8$: Hyper-FLUX (16-step) wins & +0.0011 [+0.0009, +0.0013] & Pass \\
      \bottomrule
    \end{tabular}%
  }
\end{supplementwideblock}

\begin{supplementwideblock}
  \raggedright
  \section{Hybrid samplers}
  \label{supp:related}
  \centering
  \caption{\textbf{Model roles in few-step sampling.}
  The last column summarizes the aim of each approach.}
  \label{tab:related}

  \small
  \setlength{\tabcolsep}{4pt}
  \renewcommand{\arraystretch}{1.15}
  \begin{tabular}{@{}>{\raggedright\arraybackslash}p{0.22\linewidth}
                      >{\raggedright\arraybackslash}p{0.37\linewidth}
                      >{\raggedright\arraybackslash}p{0.16\linewidth}
                      >{\raggedright\arraybackslash}p{0.19\linewidth}@{}}
    \toprule
    Method & Model roles during sampling & Model preparation & Aim \\
    \midrule
    Teacher sampler
      & Teacher at every update
      & Existing teacher & Baseline \\
    Adaptive collaboration~\cite{starodubcev2024student}
      & Student draft followed by teacher refinement or regeneration
      & Existing models & Preference \\
    Distillation++~\cite{park2025distillationpp}
      & Teacher guides early student updates
      & Existing models & Student quality \\
    Diversity distillation~\cite{gandikota2025diversity}
      & Base model at the first update and student thereafter
      & Existing models & Diversity \\
    ReSeed~\cite{tang2026reseed}
      & Student throughout with a learned correction at the first update
      & Trained correction & Diversity \\
    SDXL refiner~\cite{podell2024sdxl}
      & Base model at higher noise levels and refiner at lower noise levels
      & Dedicated refiner & Image quality \\
    \midrule
    \rowcolor{cvprblue!9}
    \textbf{S-Finish (ours)}
      & \textbf{Original teacher for $N-1$ updates and released student
        for the final update}
      & Existing models & Fidelity and preference \\
    \bottomrule
  \end{tabular}
\end{supplementwideblock}

\section{Implementation details}
\label{supp:impl}

\paragraph{Sampling and cost.}
SD1.5 and SDXL use a trailing grid with nominal nodes
$\tilde t_i=T-(i-1)T/N$ for $T=1000$ and $i=1,\ldots,N$.
The scheduler maps these nodes to integer timesteps starting at $999$.
SD3 uses a time shift of $3$, and FLUX.1-dev uses its default
pipeline grid with a shift of $3.16$ at resolution $1024^2$.
S-Finish uses the teacher for the first $N-1$ updates and calls
the student once at $x_{t_N}$. We compute the reference endpoint
$x^\star$ from the same latent with 32 substeps on a trailing
grid at the teacher's guidance scale. We use DDIM for SD1.5
and SDXL and Euler integration for SD3 and FLUX.1-dev.
Counting conditional and unconditional predictions separately,
S-Finish uses $2N-1$ NFE on SD1.5 and SDXL, $2N$ on SD3,
and $N$ on FLUX.1-dev.

\paragraph{Evaluation.}
CLIP score is the cosine similarity from ViT-L/14 multiplied
by $100$. We report KID in units of $10^{-3}$ and measure diversity
using mean pairwise LPIPS and DreamSim~\cite{fu2023dreamsim}
distances across four seeds per prompt. For the main comparisons
on held out prompts, we obtain 95\% percentile confidence
intervals from $10{,}000$ bootstrap resamples of the paired
differences across prompts.
\label{supp:kidse}%
We estimate KID standard errors from 200 random half samples,
each scored against the full reference set. For paired differences,
we use matched subsets in both runs and take the standard
deviation of the differences.

\section{The final update}
\label{supp:terminal}
\label{supp:more}

\paragraph{Terminal headroom.} We solve the teacher ODE from the same final latent to obtain $x^\star$. At $N{=}4$, the endpoint closes 14--48\% of the HPSv2.1 gap across the four models. On SD1.5 and SD3, KID reaches the level of the long run, while the squared latent distance to that run falls by at most 8\%.

\begin{supplementwideblock}
  \centering
  \captionsetup{justification=justified,singlelinecheck=false}
  \caption{\textbf{How much of the quality gap can the final update close?}
    On 300 paired development prompts, we compare the standard $N$-step
    teacher output, a 32-substep ODE continuation from the same final
    latent ($x^\star$), and the long-run teacher output
    (25 steps for SD1.5 and SDXL, 28 for SD3 and FLUX.1-dev).
    For HPSv2.1 and PickScore, the reported share is the gain from
    replacing the final update with $x^\star$ divided by the gap
    between the $N$-step and long-run teacher scores.
    At $N{=}4$, this replacement closes \textbf{48\%} of the HPSv2.1
    gap on SD1.5, \textbf{23\%} on SDXL, \textbf{17\%} on SD3,
    and \textbf{14\%} on FLUX.1-dev. On SD1.5 and SD3,
    it also brings KID to the level of the long run.}
  \label{tab:headroom}
  \scriptsize
  \setlength{\tabcolsep}{3pt}
  \adjustbox{max width=\linewidth}{\input{supplement/tab/headroom}}
\end{supplementwideblock}

\begin{supplementwideblock}
  \centering
  \caption{\textbf{How much room for improvement remains at the final step, and how much of it do accelerated models (students) actually capture?}
  Results are paired across 300 development prompts (SD1.5 KID is computed on 1,000 prompts, and brackets denote 95\% bootstrap confidence intervals).
  \textbf{Top:} We replace only the final step of a few-step generation with a fine-grained 32-substep ODE continuation (yielding $x^\star$) as a numerical ODE reference, and measure what fraction of the total quality gap between the few-step baseline and a full multi-step run (25 steps for SD1.5 and SDXL; 28 for SD3 and FLUX.1-dev) this single refinement closes.
  \textbf{Bottom:} We measure the quality gain of each accelerated student model at the final step and divide it by the 32 substeps ODE gain above to see how much of this potential headroom is actually recovered.
  Key takeaways: On 4-step SD1.5, refining just the final step closes \textbf{48\%} of the HPSv2.1 preference gap to the full 25-step run. Under the same setting, Hyper-SD achieves \textbf{177\%} of the ODE gain in HPSv2.1, though the 32 substeps ODE continuation still produces more faithful image distributions in terms of KID (\textbf{3.30} versus 4.73). Note that recovery ratios can appear very large when the baseline ODE gain itself is small, as seen on 8-step SDXL.}
  \label{tab:headroom_full}
  \scriptsize
  \setlength{\tabcolsep}{4pt}
  \adjustbox{max width=\textwidth}{\input{supplement/tab/headroom_full}}
\end{supplementwideblock}

\begin{supplementwideblock}
  \centering
 \caption{\textbf{Replacing the final update only slightly reduces
  latent distance to the long-run teacher.}
  We compare the standard few-step output and its 32-substep ODE
  finish against a long-run teacher output generated from the same
  initial noise, using 25 steps for SD1.5 and SDXL, and 28 for SD3 and
  FLUX.1-dev.
  RMS latent distances are averaged over 300 development prompts, with
  the last column reporting the percentage reduction in squared
  latent distance relative to the standard few-step output.
  Across all tested settings, replacing the final update removes
  at most \textbf{8\%} of this squared distance.}
  \label{tab:long_split}
  \scriptsize
  \setlength{\tabcolsep}{4pt}
  \input{supplement/tab/long_split}
\end{supplementwideblock}

\begin{supplementwideblock}
  \captionsetup{justification=justified,singlelinecheck=false}
\caption{\textbf{Preference gains and latent distance to the teacher ODE endpoint.}
  All final updates start from the same teacher latent for each prompt.
  The reference endpoint is obtained using 32 guided teacher substeps.
  In the four-step setting, Hyper-SD on SD1.5, DMD2 on SDXL, and the
  8-step Hyper-FLUX adapter on FLUX.1-dev improve HPSv2.1 over the
  standard teacher finish while increasing latent RMS distance to
  the ODE endpoint.}
  \label{tab:oracle_full}
  \scriptsize
  \setlength{\tabcolsep}{4pt}
  \adjustbox{max width=\textwidth}{\input{supplement/tab/oracle_full_a}}
\end{supplementwideblock}

\begin{supplementwideblock}
  \ContinuedFloat
  \centering
  \caption{\textbf{Latent distance to the teacher ODE endpoint and changes in HPSv2.1}. }
  \scriptsize
  \setlength{\tabcolsep}{3pt}
  \adjustbox{max width=\textwidth}{\input{supplement/tab/oracle_full_b}}
\end{supplementwideblock}

\paragraph{Sample versus mean.} From each terminal latent we draw 16 completions using stochastic DDIM with fresh noise at each of 25 substeps. At $N{=}4$ the guided teacher prediction lies 1.26 empirical standard errors from the completion mean. In DreamSim it is farther from the completions than they are from one another on 60\% of prompts. \Cref{tab:svm,tab:svm_controls,fig:svm} show the guided and unguided comparisons.

\begin{supplementwideblock}
  \centering
  \caption{\textbf{Proximity to the sample mean and to individual samples.}
  For each of 200 development prompts, we draw 16 stochastic DDIM
  completions from the same final latent of SD1.5 with DPM-Solver++
  and guidance scale 5. At four steps, the teacher finish is closest
  to the sample mean in latent space, but has the highest DreamSim
  outlier rate (\textbf{60\%}, versus \textbf{0\%} for the 32-substep
  ODE finish). At eight steps, the teacher's outlier rate falls to
  \textbf{18\%}.}
  \label{tab:svm}
  \scriptsize
  \setlength{\tabcolsep}{4pt}
  \adjustbox{max width=\textwidth}{\input{supplement/tab/sample_vs_mean_w5}}
\end{supplementwideblock}

\begin{supplementwideblock}
  \centering
  \caption{\textbf{Sample versus mean without guidance.} We repeat the analysis in \cref{tab:svm} on the first 50 prompts with $w{=}1$ for the teacher, $x^\star$ and the stochastic completions.}
  \label{tab:svm_controls}
  \scriptsize
  \setlength{\tabcolsep}{4pt}
  \adjustbox{max width=\textwidth}{\input{supplement/tab/sample_vs_mean_w1}}
\end{supplementwideblock}

\begin{supplementwideblock}[figure]
  \centering
  \includegraphics[width=\textwidth]{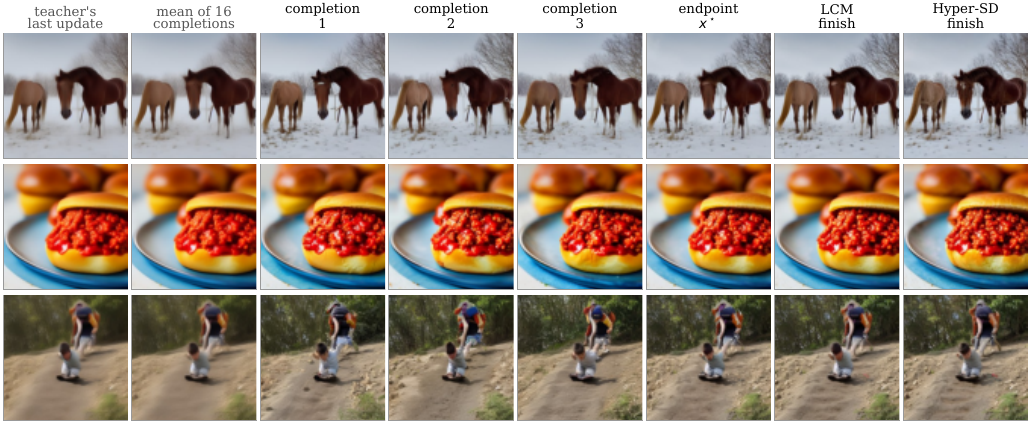}
  \caption{\textbf{Sample versus mean in images} (SD1.5, $N{=}4$, $w{=}5$; three of the first prompts of the test). Every column starts from the same latent $x_{t_N}$: the teacher's last update, the decoded mean of sixteen stochastic samples, three of the samples, $x^\star$, and two student finishes. The teacher's last update looks like the mean of the samples and like none of the samples themselves. $x^\star$ and the finishes are as sharp as the samples, which differ from one another in the details that the remaining noise decides.}
  \label{fig:svm}
\end{supplementwideblock}

\paragraph{Last-update controls.} From the same latent, we compare the student finish with the teacher's guided and unguided predictions and four guided substeps (\cref{tab:terminal}). On SD1.5 at $N{=}4$, sharpening the teacher output recovers at most one third of the student finish's HPSv2.1 gain (\cref{tab:sharpen_full}).

\begin{supplementwideblock}
  \centering
  \caption{\textbf{Last update from a shared latent} (development split, 300 prompts). From the same $x_{t_N}$, the last update is computed by the teacher's guided $\xhat$ (the usual teacher finish, used as reference), its unguided $\xhat$, four guided teacher sub-steps, or a student. Paired differences with 95\% intervals. Only standard teacher prefixes are included.}
  \label{tab:terminal}
  \scriptsize
  \setlength{\tabcolsep}{5pt}
  \input{supplement/tab/terminal}
\end{supplementwideblock}

\begin{supplementwideblock}
  \centering
  \caption{\textbf{Sharpening control}
  (SD1.5, 300 held-out PartiPrompts).
  We apply Pillow's unsharp mask to the decoded teacher images and
  compare the result with the Hyper-SD finish.
  Differences are paired against the standard teacher at the same
  step count, with 95\% confidence intervals.
  At four steps, the stronger mask improves HPSv2.1 by
  \textbf{0.0105}, one third of the \textbf{0.0315} gain from
  the Hyper-SD finish.}
  \label{tab:sharpen_full}
  \scriptsize
  \setlength{\tabcolsep}{4pt}
  \adjustbox{max width=\textwidth}{\input{supplement/tab/sharpen_full}}
\end{supplementwideblock}

\section{Performance and ablations}
\label{supp:performance}

\paragraph{Held-out results.} The highest HPSv2.1 and PickScore values in the SD1.5 and SD3 blocks come from standalone students. Replacing the final update reduces KID in the paired few-step comparisons in \cref{tab:main}.

\begin{supplementwideblock}
  \centering
  \caption{\textbf{Held-out performance of teacher, student-only,
  and student-finish sampling.}
  We compare the standard teacher, the student run with its own sampler,
  and the teacher with only its final update replaced by the student.
  At four and eight steps, the student finish raises HPSv2.1 and
  PickScore over the standard teacher and lowers KID wherever it is
  reported. The highest HPSv2.1 and PickScore in both model blocks
  come from student-only sampling. NFE denotes total network
  evaluations. A star marks a setting with a preregistered test.
  Bold indicates the best value in each model block.}
  \label{tab:main}
  \scriptsize
  \setlength{\tabcolsep}{5pt}
  \begin{tabular}{@{}lrrrrrr@{}}
\toprule
Allocation & NFE & HPSv2.1$\uparrow$ & PickScore$\uparrow$ & CLIP$\uparrow$ & FID$\downarrow$ & KID$\times10^3\downarrow$ \\
\midrule
\multicolumn{7}{@{}l}{\textit{SD1.5, DPM-Solver++ (CFG 5), $512^2$; held-out: PartiPrompts 300 (HPSv2.1, PickScore, CLIP), COCO 2000 (FID, KID)}} \\
Student only: Hyper-SD LoRA, 1 step & 1 & 0.2671 & 21.27 & 25.72 & 46.7 & 7.24 \\
Student only: Hyper-SD LoRA, 4 steps & 4 & \textbf{0.2837} & \textbf{21.97} & 26.16 & 46.3 & 8.55 \\
Student only: Hyper-SD LoRA, 8 steps & 8 & 0.2811 & 21.92 & 25.98 & 46.2 & 7.58 \\
Student only: Hyper-SD 8-step CFG LoRA (CFG 5) & 16 & 0.2688 & 21.46 & \textbf{26.58} & 43.0 & 7.06 \\
Student only: TCD, 4 steps & 4 & 0.2463 & 21.08 & 25.32 & 43.3 & 6.27 \\
Student only: LCM, 4 steps & 4 & 0.2350 & 20.87 & 24.86 & 49.8 & 9.52 \\
Teacher, $N=4$ & 8 & 0.2072 & 20.44 & 24.93 & 49.7 & 8.15 \\
\quad $N-1$ + Hyper-SD finish$^\star$ & 7 & 0.2388 & 21.17 & 25.68 & 38.7 & 3.47 \\
\quad $N-1$ + TCD finish$^\star$ & 7 & 0.2161 & 20.62 & 25.03 & -- & -- \\
\quad $N-1$ + LCM finish$^\star$ & 7 & 0.2261 & 20.77 & 25.17 & -- & -- \\
Teacher, $N=8$ & 16 & 0.2357 & 20.96 & 25.88 & 41.2 & 4.47 \\
\quad $N-1$ + Hyper-SD finish$^\star$ & 15 & 0.2450 & 21.21 & 25.95 & \textbf{37.7} & \textbf{3.10} \\
Teacher, $N=25$ & 50 & 0.2445 & 21.12 & 25.80 & -- & -- \\
\quad $N-1$ + Hyper-SD finish$^\star$ & 49 & 0.2451 & 21.11 & 25.97 & -- & -- \\
\midrule
\multicolumn{7}{@{}l}{\textit{SD3-medium, flow-Euler (CFG 5), $1024^2$; held-out COCO 600}} \\
Student only: Hyper-SD3 4-step LoRA, 4 steps (CFG 3) & 8 & 0.2808 & 22.22 & 26.28 & 78.9 & 9.46 \\
Student only: Hyper-SD3 8-step LoRA, 8 steps (CFG 5) & 16 & \textbf{0.2931} & \textbf{22.55} & 26.23 & 78.8 & 9.93 \\
Teacher, $N=4$ & 8 & 0.2062 & 20.58 & 25.31 & 93.6 & 12.84 \\
\quad $N-1$ + Hyper-SD3 finish$^\star$ & 8 & 0.2145 & 20.73 & 25.36 & 89.9 & 10.25 \\
Teacher, $N=8$ & 16 & 0.2623 & 21.85 & \textbf{26.77} & 78.8 & 8.62 \\
\quad $N-1$ + Hyper-SD3 finish$^\star$ & 16 & 0.2660 & 21.94 & 26.52 & 77.6 & \textbf{7.59} \\
Teacher, $N=28$ & 56 & 0.2895 & 22.53 & 26.44 & 78.3 & 9.65 \\
\quad $N-1$ + Hyper-SD3 finish$^\star$ & 56 & 0.2905 & 22.54 & 26.42 & \textbf{77.6} & 9.50 \\
\bottomrule
\end{tabular}
\end{supplementwideblock}

\begin{supplementwideblock}
  \centering
  \caption{\textbf{Paired differences for the available main-result comparisons}: student finish minus the teacher finish, from the same latent at the same $N$ (95\% bootstrap intervals over prompts). Wins: share of prompts on which the finish has the higher \hps. NFE and KID: teacher $\to$ finish, with the standard error of the KID difference where half-samples exist. $^{\dagger}$: the \hps comparison was specified before the held-out images were generated. The SD3 row at $N{=}8$ also contains the only specified test that fails: non-inferiority of CLIP score with margin $0.3$.}
  \label{tab:effects_full}
  \footnotesize
  \setlength{\tabcolsep}{5pt}
  \renewcommand{\arraystretch}{0.94}
  \input{supplement/tab/effects}
\end{supplementwideblock}

\begin{supplementwideblock}
\centering
  \caption{\textbf{Four- and eight-step student finishes on SDXL and FLUX.1-dev.}
  Each setting uses 600 COCO captions. At four steps, every tested
  student finish improves HPSv2.1 over the corresponding teacher.
  At eight steps, SDXL-Lightning is the only finish that scores
  below its teacher (\textbf{0.2637} versus \textbf{0.2666}).
  HPSv2.1 was the prespecified outcome for the second registration.
  The other metrics are reported descriptively.
  Before that registration, SDXL images for the first 300 captions
  had already been generated and scored on HPSv2.1 using the same
  comparison settings and seed.}
\label{tab:heldout_second}
\scriptsize
\input{supplement/tab/heldout_second}
\end{supplementwideblock}

\paragraph{Step count and cost.} The HPSv2.1 gain decreases with the step count on the trailing grid (\cref{fig:dose,tab:e1_full}). SDXL-Lightning loses preference at $N{=}8$ and $16$. \Cref{tab:latency} reports generation time and memory.

\begin{supplementwideblock}[figure]
  \centering
  \includegraphics[width=0.93\textwidth]{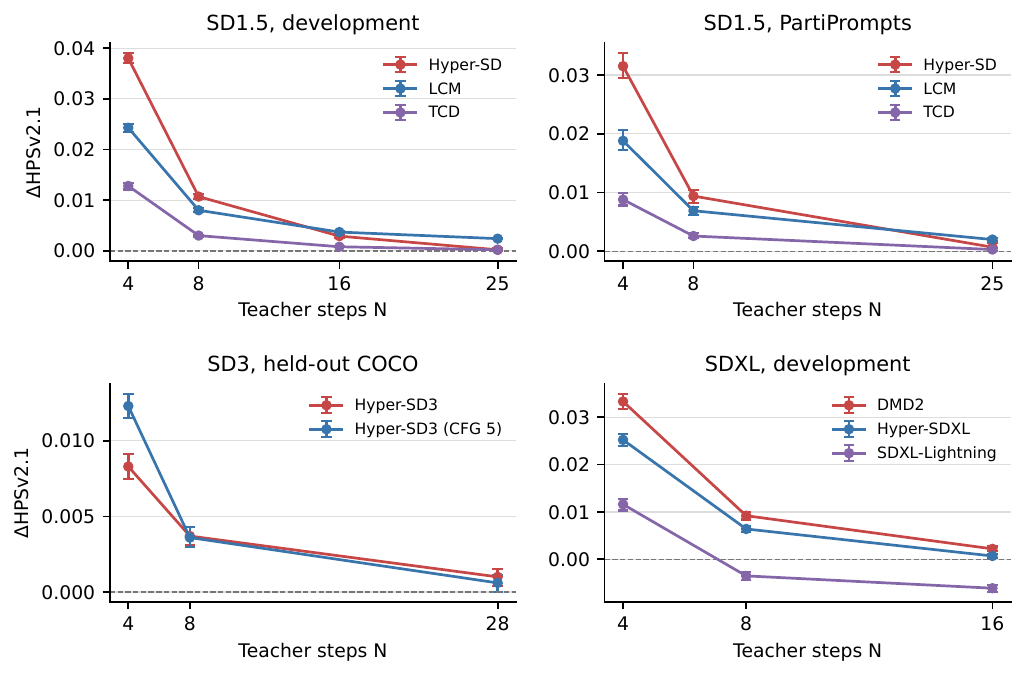}
    \caption{\textbf{HPSv2.1 gains from the student finish shrink as the
  teacher takes more steps.}
  Each point shows the paired HPSv2.1 difference between the student
  finish and the standard teacher finish at the same step count.
  Error bars show 95\% confidence intervals, and the dashed line marks
  zero difference. All plotted students gain the most at four steps.
  At the largest step count in each panel, gains are below 0.004
  for all students except SDXL-Lightning, which scores below the
  teacher at both eight and sixteen steps.}
  \label{fig:dose}
\end{supplementwideblock}

\begin{supplementwideblock}
  \centering
 \caption{\textbf{Student finishes across step counts on development prompts.}
  Each student finish is paired with the standard teacher at the
  same step count. HPSv2.1 gains are largest at four steps and
  shrink at higher step counts. SDXL-Lightning raises HPSv2.1
  but increases KID at four steps, and its HPSv2.1 gain turns
  negative at eight and sixteen steps. Brackets show paired
  95\% confidence intervals. Win is the share of prompts on
  which the student finish scores higher on HPSv2.1.}
  \label{tab:e1_full}
  \scriptsize
  \setlength{\tabcolsep}{4pt}
  \adjustbox{max width=\textwidth}{\input{supplement/tab/e1_full_development}}
\end{supplementwideblock}

\begin{supplementwideblock}
  \ContinuedFloat
  \centering
  \caption{\textbf{Student finishes on held-out prompts} (continued).
  Each student replaces only the final update of the teacher at the
  same step count. HPSv2.1 gains are largest at four steps, reaching
  \textbf{+0.0383}, and are at most \textbf{+0.0020} at 25 or 28 steps.
  Brackets give paired 95\% confidence intervals. Win is the share
  of prompts on which the student finish scores higher on HPSv2.1.}
  \scriptsize
  \setlength{\tabcolsep}{3pt}
  \adjustbox{max width=\textwidth}{\input{supplement/tab/e1_full_heldout}}
\end{supplementwideblock}
\begin{supplementwideblock}
  \centering
  \captionsetup{justification=justified,singlelinecheck=false}
  \caption{\textbf{Wall-clock time and memory.}
    End-to-end time per image during generation (text encoding, sampling,
    VAE decoding and PNG writing, at the batch size shown; measured from
    logs, not a benchmark), and peak GPU memory. Where the finish saves
    an evaluation (SD1.5, SDXL), it is up to 9\% faster than the teacher
    at the same $N$; where it costs the same (SD3), it is at most 1\%
    slower. Measured peak memory is comparable: unchanged at the reported
    precision on SD1.5/SDXL and at most 0.1\,GB higher on SD3.}
  \label{tab:latency}
  \scriptsize
  \setlength{\tabcolsep}{3pt}
  \adjustbox{max width=\linewidth}{\input{supplement/tab/latency}}
\end{supplementwideblock}

\paragraph{Place the student at the final update?}
At a fixed step count, the HPSv2.1 gain from the student finish grows
as the final update starts from a noisier latent. Using the student
at an early update can also raise HPSv2.1, while increasing KID.
Giving the student more of the last updates can further raise HPSv2.1,
with lower diversity and eventually higher KID. A single student
update at the end improves HPSv2.1 and lowers KID in these placement
comparisons.

\begin{supplementwideblock}
  \centering
  \caption{\textbf{Teacher grids at equal \nfe, full table} (SD1.5, DPM-Solver++, $w{=}5$, development split, 300 prompts). For each grid and $N$: the $N$-step teacher; the same grid's first $N{-}1$ steps plus the unguided Hyper-SD finish, paired against that teacher; and our default, the trailing grid's first $N{-}1$ steps plus the finish, paired against the same teacher with one evaluation fewer. $t_N$ is the grid's last node on the 1000-step schedule.}
  \label{tab:grids_full}
  \scriptsize
  \setlength{\tabcolsep}{4pt}
  \adjustbox{max width=\textwidth}{\input{supplement/tab/grids_full}}
\end{supplementwideblock}

\begin{supplementwideblock}
  \centering
  \caption{\textbf{Student-finish gains across sampling grids on SD3 and FLUX.1-dev.}
  On 300 development prompts, we vary the sampling grid at four and
  eight steps. Within each grid, the two runs share the teacher prefix
  and use the same number of network evaluations.
  At both step counts, grids with higher noise at the final update
  yield larger HPSv2.1 gains. On four-step SD3, for example, the gain
  rises from \textbf{+0.0004} to \textbf{+0.0206} as the final noise
  level increases from 0.25 to 0.67. KID changes vary across grids.
  A dagger marks the default grid shift. KID errors are standard
  errors estimated by half-sampling.}
  \label{tab:grids_flow}
  \scriptsize
  \setlength{\tabcolsep}{4pt}
  \adjustbox{max width=\textwidth}{\input{supplement/tab/grids_flow}}
\end{supplementwideblock}

\begin{supplementwideblock}
  \centering
  \caption{\textbf{Noise level of the last node at fixed $N{=}8$, full table} (SD1.5, DPM-Solver++, $w{=}5$, development split, 300 prompts). Eight nodes evenly spaced from $T{-}1$ down to $t_N$. The teacher on all eight nodes is compared with the teacher on seven nodes plus the unguided Hyper-SD finish. $t_N{=}125$ is the trailing grid.}
  \label{tab:handoff_full}
  \scriptsize
  \setlength{\tabcolsep}{4pt}
  \adjustbox{max width=\textwidth}{\input{supplement/tab/handoff_full}}
\end{supplementwideblock}

\begin{supplementwideblock}
  \centering
  \caption{\textbf{Placement by type of student, full table} (SD1.5, DDIM, teacher $N{=}8$ at $w{=}5$, development split, 300 prompts, all images kept). One unguided student step at node $k$, for Hyper-SD (reward-tuned) and for LCM and TCD (no human feedback), paired against the all-teacher run. The last two columns give the LPIPS distance of each output to the teacher's image and to the four-step student's own image for the same prompt and seed.}
  \label{tab:family_full}
  \scriptsize
  \setlength{\tabcolsep}{4pt}
  \adjustbox{max width=\textwidth}{\input{supplement/tab/family_full}}
\end{supplementwideblock}

\begin{supplementwideblock}
  \centering
  \caption{\textbf{Placement ablation on SD3-medium} (flow-matching Euler, shifted grid, teacher $N{=}8$ at $w{=}5$, development split, 300 prompts). One Hyper-SD3 $\xhat$ step at $w{=}3$ replaces the teacher's step at the listed node(s); every run costs 16 NFE. Paired differences against the all-teacher run, with 95\% intervals.}
  \label{tab:placement_sd3_full}
  \scriptsize
  \setlength{\tabcolsep}{4pt}
  \adjustbox{max width=\textwidth}{\input{supplement/tab/placement_sd3_full}}
\end{supplementwideblock}

\input{supplement/tab/tail_caption}
\begin{supplementwideblock}
  \centering
  \caption{\tailcaption}
  \label{tab:tail}
  \scriptsize
  \setlength{\tabcolsep}{3pt}
  \adjustbox{max width=\textwidth}{\input{supplement/tab/tail}}
\end{supplementwideblock}

\begin{supplementwideblock}
  \centering
  \caption{\textbf{Teacher guidance and solver, full table} (SD1.5, development split, 300 prompts). Each row pairs a teacher run with the same teacher stopped one node early plus the unguided Hyper-SD finish. Paired differences (finish minus teacher) with 95\% intervals.}
  \label{tab:cfg_solver_full}
  \scriptsize
  \setlength{\tabcolsep}{4pt}
  \adjustbox{max width=\textwidth}{\input{supplement/tab/cfg_solver_full}}
\end{supplementwideblock}

\section{Applications}
\label{supp:applications}

\paragraph{Fidelity to the teacher.} On Animagine, the eight-step DMD2 finish is closer to the checkpoint’s long-run sample distribution than DMD2 alone. At four steps the finish also lowers KID relative to the four-step checkpoint sampler.

\begin{supplementwideblock}
  \centering
  \caption{\textbf{A single student finish lowers KID on held-out COCO.}
  On 2,000 held-out COCO captions, Hyper-SD, LCM, and TCD
  each lower KID relative to the four- and eight-step SD1.5
  teacher while saving one network evaluation. At four steps,
  Hyper-SD lowers KID from \textbf{8.12} to \textbf{3.44}.
  KID is measured against COCO photographs.
  Paired differences use the teacher at the same step count
  for student finishes and at the same evaluation budget
  for the reported student-only comparisons.
  KID standard errors are estimated by half-sampling.
  A star marks a difference whose magnitude exceeds 1.96
  standard errors. The four- and eight-step teacher and
  Hyper-SD finish outputs were regenerated for this analysis.}
  \label{tab:heldout_se}
  \scriptsize
  \setlength{\tabcolsep}{4pt}
  \adjustbox{max width=\textwidth}{\input{supplement/tab/heldout_se_display}}
\end{supplementwideblock}

\begin{supplementwideblock}
  \centering
  \caption{\textbf{SD1.5 students improve four-step sampling on
  DreamShaper and Realistic Vision.}
  On 300 held-out COCO captions, Hyper-SD and LCM replace only
  the final update of each checkpoint's sampler. At four steps,
  both students raise HPSv2.1 and lower KID on both fine-tunes.
  With LCM, KID drops from \textbf{4.75 to 0.79} on DreamShaper 8
  and from \textbf{4.59 to 1.14} on Realistic Vision 5.1.
  At eight steps, Hyper-SD raises HPSv2.1 but increases KID on
  both fine-tunes.
  KID is measured against each checkpoint's own 25-step samples.}

  \label{tab:custom}
  \scriptsize
  \setlength{\tabcolsep}{3pt}
  \adjustbox{max width=\textwidth}{\input{supplement/tab/app_custom}}
\end{supplementwideblock}

\begin{supplementwideblock}
  \centering

  \caption{\textbf{Distance to the teacher's own distribution: SDXL and SD3} (same measure as \cref{tab:custom}: KID against the base model's own long-run samples for the same 300 held-out COCO captions and three other seeds; exploratory). The runs that do not use the teacher's trajectory are the students with their standard samplers and, on SDXL, diversity distillation. The noise floor, the long teacher with the runs' seed, is below zero. This is because the reference set holds three images of every caption and a run holds one, so for samples from the same distribution the cross term of the unbiased estimate counts more same-caption pairs than the reference term. Every run shares this offset, so distances are interpreted relative to that shared floor, with standard errors of paired differences. On SD3, the Hyper-SD3 students alone are as close to the teacher's own samples as the eight-step teacher with or without a finish.}
  \label{tab:own}
  \scriptsize
  \setlength{\tabcolsep}{3pt}
  \adjustbox{max width=\textwidth}{\input{supplement/tab/app_own}}
\end{supplementwideblock}

\begin{supplementwideblock}
  \centering
  \caption{\textbf{Distance to the fine-tuned checkpoint's own distribution on Animagine~XL~3.1.} KID is measured against samples from the checkpoint's own long run on held-out COCO captions. The students were distilled from SDXL. The standalone runs apply each student to Animagine and use its standard sampler.}
  \label{tab:custom_xl}
  \scriptsize
  \setlength{\tabcolsep}{3pt}
  \adjustbox{max width=\textwidth}{\begin{tabular}{@{}lrrrrrlll@{}}
\toprule
Arm & NFE & HPSv2.1$\uparrow$ & PickScore$\uparrow$ & CLIP$\uparrow$ & KID to own$\,\times10^3\downarrow$ & $\Delta$HPSv2.1 [95\% CI] & $\Delta$CLIP [95\% CI] & $\Delta$KID to own \\
\midrule
\multicolumn{9}{@{}l}{\emph{Animagine XL 3.1 (community fine-tune of SDXL)}} \\
fine-tune, $N{=}4$ & 8 & 0.1972 & 20.37 & 24.72 & 6.50\,{\tiny$\pm$0.71} & -- & -- & -- \\
\quad $N{-}1$ + DMD2 finish & 7 & 0.2314 & 20.97 & 25.11 & 3.98\,{\tiny$\pm$0.44} & +0.0342 [+0.0325, +0.0361] & +0.39 [+0.16, +0.62] & $-2.52\pm0.72$$^{*}$ \\
\quad $N{-}1$ + Hyper-SDXL finish & 7 & 0.2189 & 20.79 & 24.62 & 4.19\,{\tiny$\pm$0.54} & +0.0218 [+0.0204, +0.0231] & -0.10 [-0.31, +0.10] & $-2.31\pm0.43$$^{*}$ \\
fine-tune, $N{=}8$ & 16 & 0.2390 & 21.19 & 25.71 & 0.39\,{\tiny$\pm$0.28} & -- & -- & -- \\
\quad $N{-}1$ + DMD2 finish & 15 & 0.2502 & 21.39 & 25.42 & 0.76\,{\tiny$\pm$0.43} & +0.0112 [+0.0104, +0.0121] & -0.28 [-0.43, -0.14] & $+0.37\pm0.49$ \\
\quad $N{-}1$ + Hyper-SDXL finish & 15 & 0.2444 & 21.32 & 25.42 & 0.15\,{\tiny$\pm$0.29} & +0.0054 [+0.0047, +0.0061] & -0.28 [-0.41, -0.17] & $-0.24\pm0.27$ \\
fine-tune, $N{=}25$ & 50 & 0.2533 & 21.44 & 25.64 & -0.69\,{\tiny$\pm$0.22} & -- & -- & -- \\
DMD2 alone, 4 steps & 4 & 0.2687 & 21.51 & 25.49 & 12.05\,{\tiny$\pm$1.27} & +0.0297 [+0.0262, +0.0335] & -0.22 [-0.54, +0.11] & $+11.65\pm1.37$$^{*}$ \\
Hyper-SDXL alone, 4 steps & 4 & 0.2834 & 21.72 & 25.15 & 2.52\,{\tiny$\pm$0.40} & +0.0444 [+0.0406, +0.0485] & -0.56 [-0.89, -0.23] & $+2.13\pm0.49$$^{*}$ \\
diversity distillation: base step 1, DMD2 steps 2-4 & 4 & 0.2590 & 21.46 & 25.43 & 15.43\,{\tiny$\pm$1.36} & +0.0200 [+0.0166, +0.0236] & -0.27 [-0.56, +0.04] & $+15.04\pm1.43$$^{*}$ \\
\bottomrule
\end{tabular}}
\end{supplementwideblock}

\begin{supplementwideblock}[figure]
  \centering
  \includegraphics[width=\textwidth]{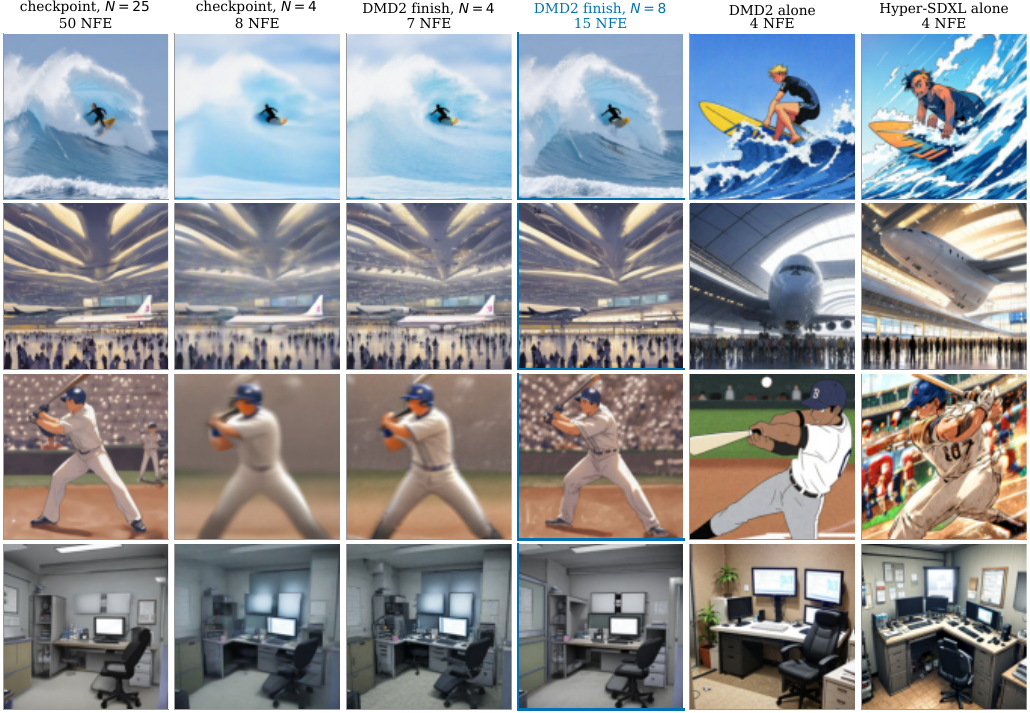}
  \caption{\textbf{A DMD2 finish restores detail in Animagine XL 3.1
  at eight steps.}
  Each row shows one held-out COCO caption. The first four columns
  share the same initial noise. In these examples, the eight-step
  DMD2 finish (15 NFE, blue outline) recovers details visible in
  the 50-NFE checkpoint reference, while the four-step finish
  remains soft. The last two columns show student-only runs with
  their own samplers, which produce different styles for the
  same captions.}
  \label{fig:finetune}
\end{supplementwideblock}

\paragraph{Text-to-image generation with Canny edge control.}
Given a COCO caption and the Canny edge map of its corresponding
photo, we generate an image with SD1.5 and ControlNet. We pass the
same edge condition to the student at the final update. In the
four-step setting, replacing the teacher's last update raises
edge F1 from 0.68 to 0.82 and lowers KID from 5.2 to 1.9.
Omitting the edge condition from the student update drops edge
F1 to 0.64.

\begin{supplementwideblock}
  \centering
  \caption{\textbf{Application to ControlNet on SD1.5.}
  We evaluate Canny-edge conditioning across 300 held-out COCO captions using shared prompts, seeds, and initial noise, where the teacher (DPM-Solver++, $w=5$) receives ControlNet residuals at every evaluation and NFE counts UNet forward passes (each accompanied by one ControlNet pass when conditioned).
  Edge F1 measures alignment between the Canny edges of the generated image and the input condition with a one-pixel tolerance under identical thresholds.
  The table is organized into three blocks.
  \textbf{Top:} Paired comparisons between the standard teacher finish and student finishes at the same step count $N$.
  \textbf{Middle:} Standalone baselines, including the 50-evaluation teacher and standalone student models using the same ControlNet at every step, where each row reports differences against an equal-budget teacher baseline (comparing four-step students and eight-step guided Hyper-SD against the $N=8$ teacher, and eight-step unguided students against the $N=4$ teacher).
  \textbf{Bottom:} Unconditioned runs without ControlNet to establish baseline edge scores.
  Overall, retaining ControlNet during the student finish preserves spatial control and improves both Edge F1 and HPSv2.1, whereas omitting ControlNet residuals in the final student step degrades edge alignment.}
  \label{tab:control}
  \scriptsize
  \setlength{\tabcolsep}{3pt}
  \adjustbox{max width=\textwidth}{\input{supplement/tab/app_control}}
\end{supplementwideblock}

\begin{supplementwideblock}[figure]
  \centering
  \includegraphics[width=\textwidth]{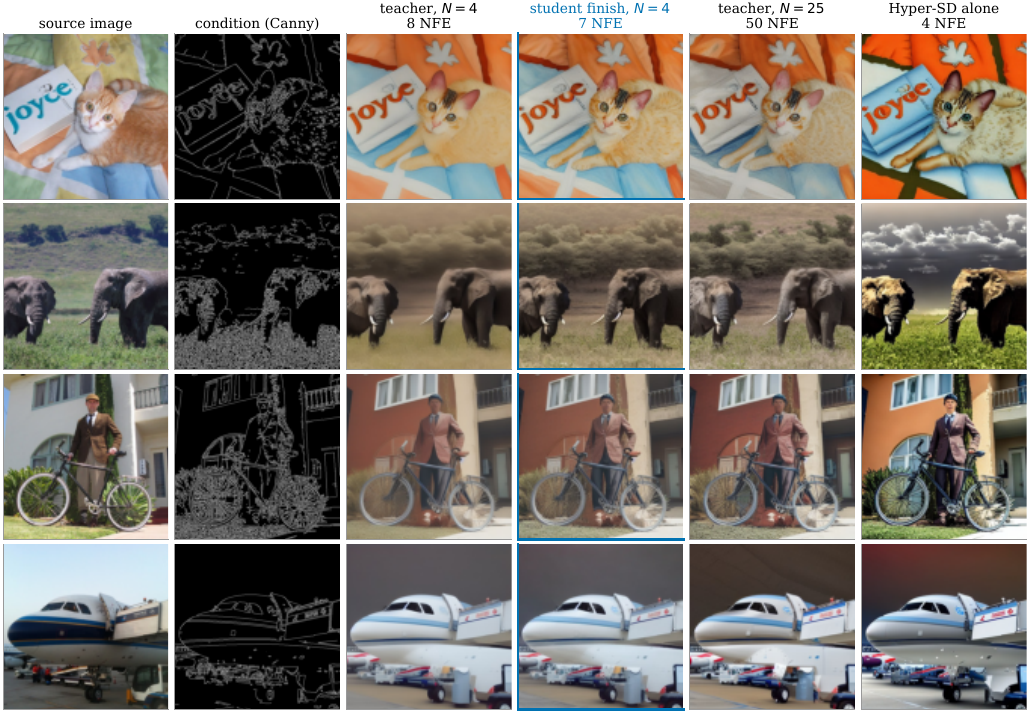}
  \caption{\textbf{ControlNet (Canny) on SD1.5}, with the same prompt, condition and initial noise in every column. The four-step teacher's image is soft. The same three updates followed by one Hyper-SD call reach the look of the 50-evaluation teacher. Hyper-SD alone, with the ControlNet at each of its four steps, follows the edges but changes colour and contrast (KID $6.0$ against $1.9$; \cref{tab:control}).}
  \label{fig:control}
\end{supplementwideblock}

\paragraph{Image-to-image refinement.} In SDEdit on SD1.5, replacing the final update raises HPSv2.1 by 0.005 to 0.021 and lowers LPIPS to the source image.

\begin{supplementwideblock}
  \centering
  \caption{\textbf{Application: SDEdit image-to-image on SD1.5} (300 held-out COCO captions; the source is the caption's COCO image). The source is encoded with the VAE, noised to strength $t_r$, and refined by the teacher on an $N$-node grid; the last update is either the teacher's (ordinary SDEdit) or the unguided Hyper-SD student's. Source LPIPS is the distance to the source image (lower is closer). Paired differences, finish minus teacher.}
  \label{tab:app}
  \scriptsize
  \setlength{\tabcolsep}{4pt}
  \adjustbox{max width=\textwidth}{\input{supplement/tab/app_sdedit}}
\end{supplementwideblock}

\section{Human study and qualitative examples}
\label{supp:human}
\label{supp:qual}

\paragraph{Design.} Each comparison uses 50 held-out prompts and matched seeds. Raters compare the teacher finish with Hyper-SD3 at $N{=}4$ and $8$ on SD3, and with LCM and Hyper-SD at $N{=}4$ on SD1.5. Each pair shares the teacher trajectory up to the final update. The rating page displays the prompt above the images in randomized left and right order and offers a tie option. The non-author volunteers did not know the method identities or the hypothesis.

\paragraph{Scoring and consent.} Eight non-author raters judged each SD3 comparison and six judged each SD1.5 comparison. \Cref{tab:human} reports 95\% Wilson intervals over non-tie judgements and prompt-level bootstrap intervals when ties count as half a vote. Volunteers consented before starting and could stop at any time. The rating page recorded a nickname, the study identifier, choices, and session and per-pair timing.

\begin{supplementwideblock}
  \centering
  \caption{\textbf{Blind pairwise human study on held-out prompts.}
  Raters compared the student finish with the standard teacher
  finish. We report the student-finish win rate among non-tie
  judgements with Wilson 95\% confidence intervals. The last
  column counts ties as half a win and reports prompt-level
  bootstrap intervals.
  At four steps, the student finish is preferred in 63--87\%
  of non-tie judgements across the three comparisons. On eight-step
  SD3, the preference rate is 54\% (95\% CI: 48--59\%).}
  \label{tab:human}
  \scriptsize
  \setlength{\tabcolsep}{3pt}
  \adjustbox{max width=\textwidth}{\begin{tabular}{@{}llrrrrr@{}}
\toprule
Setting & Ours vs. & Raters & Judg. & Ties & $P(\text{ours})$, non-tie & ties $=\tfrac12$ \\
\midrule
SD3, COCO, $N{=}4$ & student finish vs.\ teacher finish & 8 & 400 & 24\% & \textbf{0.63} [0.58, 0.68] & 0.60 [0.55, 0.65] \\
SD3, COCO, $N{=}8$ & student finish vs.\ teacher finish & 8 & 400 & 26\% & \textbf{0.54} [0.48, 0.59] & 0.53 [0.47, 0.59] \\
SD1.5, Parti, $N{=}4$ & LCM finish vs.\ teacher finish & 6 & 300 & 8\% & \textbf{0.87} [0.82, 0.90] & 0.84 [0.79, 0.88] \\
SD1.5, Parti, $N{=}4$ & Hyper-SD finish vs.\ teacher finish & 6 & 300 & 7\% & \textbf{0.84} [0.79, 0.88] & 0.81 [0.78, 0.85] \\
\bottomrule
\end{tabular}}
\end{supplementwideblock}

\begin{supplementwideblock}[figure]
  \centering
  \includegraphics[width=\textwidth]{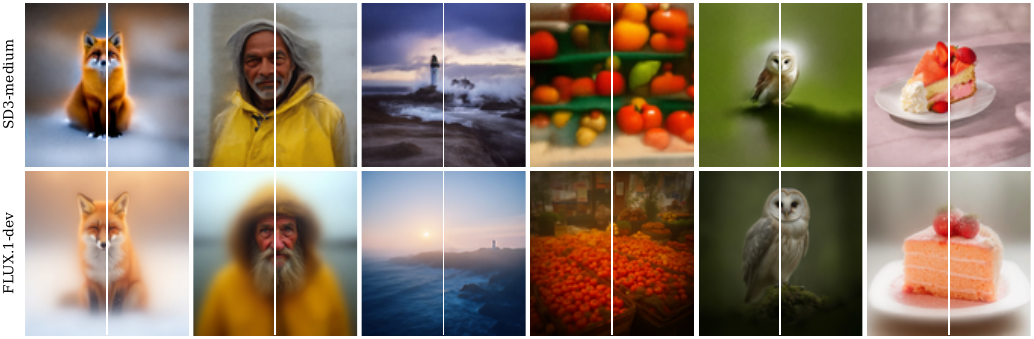}
  \caption{\textbf{Additional examples on SD3-medium and FLUX.1-dev} ($N{=}4$). Each image is split down the middle. Left: the teacher's last update. Right: the Hyper-SD3 ($w{=}3$) or Hyper-FLUX finish from the same latent, at equal cost. On these models the four-step image is farther from its long run, and the last update accounts for a smaller share of the gap. A single student update sharpens the displayed examples while some details remain unresolved.}
  \label{fig:wall_flow}
\end{supplementwideblock}

\begin{supplementwideblock}[figure]
  \centering
  \includegraphics[width=\textwidth]{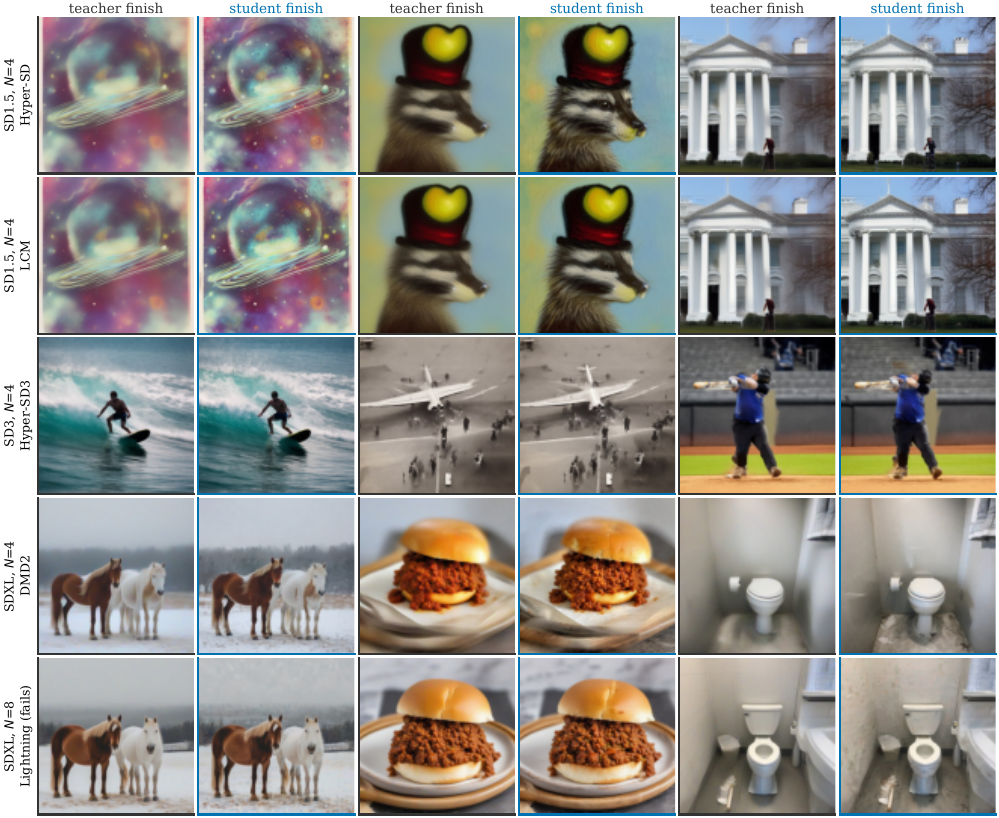}
  \caption{\textbf{Visual comparison between teacher and student finishes on full images.}
  Each pair shares the same initial noise and all teacher updates except the final step, evaluated on PartiPrompts for SD1.5, held-out COCO for SD3 and SDXL, and development COCO for the final Lightning row.
  Across the top four rows, the student finish consistently sharpens textures and details over the teacher baseline.
  In the last row, calling the SDXL-Lightning student at $t_N = 125$ ($N = 8$) introduces high-frequency artifacts visible in the tiles and walls at full resolution and lowers HPSv2.1.}
  \label{fig:qual}
\end{supplementwideblock}

%% file: supplement/tab/headroom.tex
\begin{tabular}{@{}lrrrrrrr@{}}
\toprule
 & & \multicolumn{3}{c}{HPSv2.1} & \multicolumn{2}{c}{Share of the gap} & KID$\times10^3$ \\
\cmidrule(lr){3-5}\cmidrule(lr){6-7}\cmidrule(lr){8-8}
backbone & $N$ & teacher & $x^\star$ & long & HPSv2.1 & PickScore & teacher / $x^\star$ / long \\
\midrule
SD1.5 & 4 & 0.207 & 0.229 & 0.252 & \textbf{48\%} & 34\% & 9.0 / \textbf{3.3} / 3.5 \\
 & 8 & 0.241 & 0.247 & 0.252 & 54\% & 29\% & 4.9 / 2.8 / 3.5 \\
\midrule
SDXL & 4 & 0.219 & 0.233 & 0.279 & \textbf{23\%} & 24\% & 8.7 / \textbf{7.5} / 4.4 \\
 & 8 & 0.265 & 0.266 & 0.279 & 9\% & 25\% & 4.3 / 4.6 / 4.4 \\
\midrule
SD3 & 4 & 0.207 & 0.220 & 0.286 & \textbf{17\%} & 15\% & 12.8 / \textbf{9.6} / 9.9 \\
 & 8 & 0.257 & 0.262 & 0.286 & 15\% & 19\% & 8.3 / 6.4 / 9.9 \\
\midrule
FLUX.1-dev & 4 & 0.218 & 0.230 & 0.301 & \textbf{14\%} & 14\% & 20.6 / \textbf{12.4} / 8.7 \\
 & 8 & 0.280 & 0.280 & 0.301 & 0\% & 23\% & 7.5 / 7.0 / 8.7 \\
\bottomrule
\end{tabular}

%% file: supplement/tab/headroom_full.tex
\begin{tabular}{@{}lrrrrrrrr@{}}
\toprule
backbone & $N$ & HPSv2.1 teacher / $x^\star$ / long & headroom (HPSv2.1) [95\% CI] & deficit (HPSv2.1) [95\% CI] & share, HPSv2.1 & share, PickScore & KID$\times10^3$ teacher / $x^\star$ / long & \\
\midrule
SD1.5 & 4 & 0.2073 / 0.2288 / 0.2519 & +0.0215 [+0.0200, +0.0231] & +0.0446 [+0.0415, +0.0479] & \textbf{48\%} [45, 52] & 34\% [30, 38] & 9.02 / \textbf{3.30} / 3.50 & \\
SD1.5 & 8 & 0.2412 / 0.2470 / 0.2519 & +0.0058 [+0.0051, +0.0064] & +0.0107 [+0.0089, +0.0126] & 54\% [46, 65] & 29\% [21, 38] & 4.87 / 2.83 / 3.50 & \\
SD1.5 & 16 & 0.2498 / 0.2517 / 0.2519 & +0.0020 [+0.0015, +0.0024] & +0.0021 [+0.0012, +0.0031] & 92\% [61, 168] & -1\% [-70, 50] & 4.48 / 3.53 / 3.50 & \\
SDXL & 4 & 0.2193 / 0.2329 / 0.2791 & +0.0137 [+0.0126, +0.0148] & +0.0598 [+0.0568, +0.0628] & \textbf{23\%} [21, 25] & 24\% [21, 27] & 8.69 / \textbf{7.48} / 4.42 & \\
SDXL & 8 & 0.2647 / 0.2661 / 0.2791 & +0.0013 [+0.0006, +0.0020] & +0.0143 [+0.0126, +0.0161] & 9\% [5, 14] & 25\% [19, 32] & 4.29 / 4.58 / 4.42 & \\
SD3 & 4 & 0.2066 / 0.2201 / 0.2865 & +0.0135 [+0.0123, +0.0147] & +0.0799 [+0.0758, +0.0838] & \textbf{17\%} [15, 19] & 15\% [13, 17] & 12.83 / \textbf{9.57} / 9.89 & \\
SD3 & 8 & 0.2572 / 0.2616 / 0.2865 & +0.0044 [+0.0034, +0.0053] & +0.0293 [+0.0267, +0.0319] & 15\% [12, 18] & 19\% [14, 23] & 8.28 / 6.38 / 9.89 & \\
SD3 & 14 & 0.2781 / 0.2778 / 0.2865 & -0.0002 [-0.0012, +0.0008] & +0.0084 [+0.0066, +0.0103] & -3\% [-16, 9] & 10\% [-5, 25] & 9.15 / 7.86 / 9.89 & \\
FLUX.1-dev & 4 & 0.2181 / 0.2302 / 0.3015 & +0.0121 [+0.0106, +0.0136] & +0.0833 [+0.0791, +0.0876] & \textbf{14\%} [13, 16] & 14\% [11, 17] & 20.56 / \textbf{12.39} / 8.74 & \\
FLUX.1-dev & 8 & 0.2804 / 0.2805 / 0.3015 & +0.0001 [-0.0005, +0.0006] & +0.0211 [+0.0184, +0.0238] & 0\% [-3, 3] & 23\% [17, 31] & 7.48 / 7.00 / 8.74 & \\
\midrule
backbone & $N$ & finisher & finish gain (HPSv2.1) [95\% CI] & & headroom realised, HPSv2.1 & realised, PickScore & KID$\times10^3$ of the finish & \\
\midrule
SD1.5 & 4 & Hyper-SD & \textbf{+0.0380} [+0.0362, +0.0399] & & 177\% [169, 185] & \textbf{273\%} [249, 301] & 4.73 & \\
SD1.5 & 4 & LCM & \textbf{+0.0242} [+0.0226, +0.0258] & & 112\% [108, 117] & \textbf{130\%} [120, 142] & 4.28 & \\
SD1.5 & 4 & TCD & \textbf{+0.0128} [+0.0117, +0.0139] & & 59\% [56, 63] & \textbf{71\%} [63, 79] & 5.47 & \\
SD1.5 & 8 & Hyper-SD & +0.0110 [+0.0101, +0.0119] & & 191\% [177, 206] & 392\% [325, 496] & 3.07 & \\
SD1.5 & 8 & LCM & +0.0081 [+0.0075, +0.0087] & & 140\% [131, 151] & 203\% [172, 251] & 3.77 & \\
SD1.5 & 8 & TCD & +0.0031 [+0.0027, +0.0035] & & 54\% [49, 59] & 90\% [75, 112] & 4.00 & \\
SD1.5 & 16 & Hyper-SD & +0.0029 [+0.0022, +0.0035] & & 146\% [124, 170] & -- & 3.27 & \\
SD1.5 & 16 & LCM & +0.0036 [+0.0033, +0.0039] & & 182\% [156, 219] & -- & 3.92 & \\
SD1.5 & 16 & TCD & +0.0008 [+0.0006, +0.0010] & & 38\% [31, 46] & -- & 3.98 & \\
SDXL & 4 & DMD2 & \textbf{+0.0333} [+0.0318, +0.0349] & & 244\% [227, 262] & \textbf{226\%} [206, 251] & 4.32 & \\
SDXL & 4 & Hyper-SDXL & \textbf{+0.0252} [+0.0240, +0.0265] & & 184\% [174, 197] & \textbf{167\%} [155, 183] & 5.74 & \\
SDXL & 4 & SDXL-Lightning & \textbf{+0.0116} [+0.0103, +0.0128] & & 85\% [77, 91] & \textbf{75\%} [66, 85] & 9.54 & \\
SDXL & 8 & DMD2 & +0.0092 [+0.0084, +0.0099] & & 681\% [469, 1357] & 285\% [238, 354] & 3.86 & \\
SDXL & 8 & Hyper-SDXL & +0.0064 [+0.0057, +0.0071] & & 477\% [333, 950] & 214\% [181, 260] & 3.60 & \\
SDXL & 8 & SDXL-Lightning & -0.0035 [-0.0044, -0.0027] & & -263\% [-633, -147] & -34\% [-78, -2] & 5.43 & \\
SD3 & 4 & Hyper-SD3 & \textbf{+0.0084} [+0.0073, +0.0093] & & 62\% [56, 67] & \textbf{57\%} [49, 65] & 10.35 & \\
SD3 & 8 & Hyper-SD3 & +0.0049 [+0.0039, +0.0058] & & 111\% [102, 121] & 99\% [92, 107] & 6.69 & \\
SD3 & 14 & Hyper-SD3 & +0.0005 [-0.0005, +0.0014] & & -- & -- & 8.00 & \\
FLUX.1-dev & 4 & Hyper-FLUX (16-step) & \textbf{+0.0078} [+0.0069, +0.0086] & & 64\% [58, 71] & \textbf{46\%} [38, 56] & 15.06 & \\
FLUX.1-dev & 4 & Hyper-FLUX (8-step) & \textbf{+0.0162} [+0.0147, +0.0176] & & 134\% [124, 146] & \textbf{90\%} [76, 107] & 10.84 & \\
FLUX.1-dev & 8 & Hyper-FLUX (16-step) & +0.0010 [+0.0007, +0.0013] & & -- & 32\% [23, 40] & 7.12 & \\
FLUX.1-dev & 8 & Hyper-FLUX (8-step) & +0.0011 [+0.0007, +0.0016] & & -- & 54\% [43, 66] & 6.51 & \\
\bottomrule
\end{tabular}

%% file: supplement/tab/long_split.tex
\begin{tabular}{@{}lrrrrrrl@{}}
\toprule
backbone & $N$ & $\|\hat{x}_0-x_L\|$ & $\|x^\star-x_L\|$ & $D=\|\hat{x}_0-x^\star\|$ & removed & $\cos$ & student finishes, $\|f_\phi-x_L\|$ \\
\midrule
SD1.5 & 4 & 0.466 & 0.446 & 0.158 & \textbf{7\%} & -0.06 & Hyper-SD 0.473, LCM 0.456, TCD 0.453 \\
 & 8 & 0.356 & 0.348 & 0.088 & \textbf{4\%} & -0.05 & Hyper-SD 0.358, LCM 0.357, TCD 0.351 \\
 & 16 & 0.203 & 0.204 & 0.054 & 1\% & -0.18 & Hyper-SD 0.215, LCM 0.206, TCD 0.201 \\
\midrule
SDXL & 4 & 0.449 & 0.429 & 0.187 & \textbf{8\%} & -0.11 & DMD2 0.468, Hyper-SDXL 0.437, SDXL-Lightning 0.436 \\
 & 8 & 0.345 & 0.345 & 0.122 & \textbf{-1\%} & -0.19 & DMD2 0.367, Hyper-SDXL 0.351, SDXL-Lightning 0.350 \\
\midrule
SD3 & 4 & 0.686 & 0.677 & 0.166 & \textbf{3\%} & -0.07 & Hyper-SD3 0.678 \\
 & 8 & 0.616 & 0.613 & 0.159 & \textbf{1\%} & -0.11 & Hyper-SD3 0.614 \\
 & 14 & 0.508 & 0.507 & 0.176 & 0\% & -0.17 & Hyper-SD3 0.508 \\
\midrule
FLUX.1-dev & 4 & 0.793 & 0.785 & 0.202 & \textbf{2\%} & -0.09 & Hyper-FLUX (16-step) 0.794, Hyper-FLUX (8-step) 0.819 \\
 & 8 & 0.695 & 0.695 & 0.115 & \textbf{-0\%} & -0.09 & Hyper-FLUX (16-step) 0.699, Hyper-FLUX (8-step) 0.711 \\
\bottomrule
\end{tabular}

%% file: supplement/tab/oracle_full_a.tex
\begin{tabular}{@{}rlrrrrrrrr@{}}
\toprule
$N$ & Last update & NFE & RMS to $x^\star$ & along $u$ & orthogonal & HPS & CLIP & KID$\times10^3$ & $\Delta$HPS [95\% CI] \\
\midrule
\multicolumn{10}{@{}l}{\textit{SD1.5, DPM-Solver++, CFG 5, development COCO 300}} \\
4 & teacher $\hat{x}_0$ (the teacher finish) & 8 & \textbf{0.158} $\pm$ 0.013 & -- & -- & 0.2073 & 25.10 & 9.02 & -- \\
 & teacher, 4 guided sub-steps & 14 & 0.061 $\pm$ 0.004 & 0.66 $\pm$ 0.02 & 0.18 $\pm$ 0.02 & 0.2233 & 25.53 & 5.01 & +0.0160 [+0.0148, +0.0171] \\
 & teacher, 8 guided sub-steps & 22 & 0.032 $\pm$ 0.002 & 0.83 $\pm$ 0.01 & 0.12 $\pm$ 0.01 & 0.2264 & 25.51 & 4.08 & +0.0191 [+0.0178, +0.0206] \\
 & teacher, 16 guided sub-steps & 38 & 0.013 $\pm$ 0.001 & 0.94 $\pm$ 0.01 & 0.05 $\pm$ 0.01 & 0.2280 & 25.49 & 3.68 & +0.0207 [+0.0193, +0.0222] \\
 & teacher, 32 guided sub-steps & 70 & 0.000 $\pm$ 0.000 & 1.00 $\pm$ 0.00 & 0.00 $\pm$ 0.00 & 0.2288 & 25.46 & 3.30 & +0.0215 [+0.0200, +0.0231] \\
 & Hyper-SD finish & 7 & \textbf{0.172} $\pm$ 0.028 & 0.78 $\pm$ 0.15 & 1.06 $\pm$ 0.14 & 0.2453 & 25.52 & 4.73 & \textbf{+0.0380} [+0.0362, +0.0399] \\
 & LCM finish & 7 & 0.098 $\pm$ 0.010 & 0.76 $\pm$ 0.09 & 0.57 $\pm$ 0.04 & 0.2315 & 25.26 & 4.28 & +0.0242 [+0.0226, +0.0258] \\
 & TCD finish & 7 & 0.105 $\pm$ 0.009 & 0.47 $\pm$ 0.04 & 0.40 $\pm$ 0.05 & 0.2201 & 25.24 & 5.47 & +0.0128 [+0.0117, +0.0139] \\
8 & teacher $\hat{x}_0$ (the teacher finish) & 16 & 0.088 $\pm$ 0.004 & -- & -- & 0.2412 & 25.89 & 4.87 & -- \\
 & teacher, 4 guided sub-steps & 22 & 0.035 $\pm$ 0.001 & 0.63 $\pm$ 0.02 & 0.15 $\pm$ 0.01 & 0.2454 & 25.77 & 3.75 & +0.0042 [+0.0037, +0.0046] \\
 & teacher, 8 guided sub-steps & 30 & 0.019 $\pm$ 0.001 & 0.81 $\pm$ 0.01 & 0.11 $\pm$ 0.01 & 0.2463 & 25.73 & 3.35 & +0.0050 [+0.0045, +0.0056] \\
 & teacher, 16 guided sub-steps & 46 & 0.008 $\pm$ 0.000 & 0.93 $\pm$ 0.01 & 0.05 $\pm$ 0.00 & 0.2468 & 25.71 & 3.07 & +0.0055 [+0.0049, +0.0061] \\
 & teacher, 32 guided sub-steps & 78 & 0.000 $\pm$ 0.000 & 1.00 $\pm$ 0.00 & 0.00 $\pm$ 0.00 & 0.2470 & 25.70 & 2.83 & +0.0058 [+0.0051, +0.0064] \\
 & Hyper-SD finish & 15 & 0.077 $\pm$ 0.011 & 0.98 $\pm$ 0.17 & 0.86 $\pm$ 0.13 & 0.2522 & 25.66 & 3.07 & +0.0110 [+0.0101, +0.0119] \\
 & LCM finish & 15 & 0.054 $\pm$ 0.005 & 0.68 $\pm$ 0.08 & 0.53 $\pm$ 0.03 & 0.2493 & 25.74 & 3.77 & +0.0081 [+0.0075, +0.0087] \\
 & TCD finish & 15 & 0.060 $\pm$ 0.003 & 0.41 $\pm$ 0.03 & 0.34 $\pm$ 0.05 & 0.2444 & 25.79 & 4.00 & +0.0031 [+0.0027, +0.0035] \\
16 & teacher $\hat{x}_0$ (the teacher finish) & 32 & 0.054 $\pm$ 0.002 & -- & -- & 0.2498 & 25.85 & 4.48 & -- \\
 & teacher, 4 guided sub-steps & 38 & 0.022 $\pm$ 0.001 & 0.61 $\pm$ 0.01 & 0.13 $\pm$ 0.01 & 0.2513 & 25.79 & 3.83 & +0.0015 [+0.0012, +0.0018] \\
 & teacher, 8 guided sub-steps & 46 & 0.012 $\pm$ 0.001 & 0.80 $\pm$ 0.01 & 0.09 $\pm$ 0.01 & 0.2516 & 25.75 & 3.68 & +0.0018 [+0.0015, +0.0022] \\
 & teacher, 16 guided sub-steps & 62 & 0.005 $\pm$ 0.000 & 0.93 $\pm$ 0.00 & 0.05 $\pm$ 0.00 & 0.2517 & 25.75 & 3.54 & +0.0019 [+0.0015, +0.0023] \\
 & teacher, 32 guided sub-steps & 94 & 0.000 $\pm$ 0.000 & 1.00 $\pm$ 0.00 & 0.00 $\pm$ 0.00 & 0.2517 & 25.74 & 3.53 & +0.0020 [+0.0015, +0.0024] \\
 & Hyper-SD finish & 31 & 0.047 $\pm$ 0.006 & 1.48 $\pm$ 0.18 & 0.71 $\pm$ 0.11 & 0.2526 & 25.66 & 3.27 & +0.0029 [+0.0022, +0.0035] \\
 & LCM finish & 31 & 0.035 $\pm$ 0.003 & 0.60 $\pm$ 0.07 & 0.50 $\pm$ 0.03 & 0.2534 & 25.72 & 3.92 & +0.0036 [+0.0033, +0.0039] \\
 & TCD finish & 31 & 0.038 $\pm$ 0.002 & 0.36 $\pm$ 0.03 & 0.32 $\pm$ 0.05 & 0.2505 & 25.79 & 3.98 & +0.0008 [+0.0006, +0.0010] \\
\midrule
\multicolumn{10}{@{}l}{\textit{SDXL, DPM-Solver++, CFG 5, development COCO 300}} \\
4 & teacher $\hat{x}_0$ (the teacher finish) & 8 & \textbf{0.187} $\pm$ 0.010 & -- & -- & 0.2193 & 25.87 & 8.69 & -- \\
 & teacher, 4 guided sub-steps & 14 & 0.090 $\pm$ 0.003 & 0.61 $\pm$ 0.03 & 0.28 $\pm$ 0.01 & 0.2309 & 25.60 & 7.49 & +0.0117 [+0.0108, +0.0125] \\
 & teacher, 8 guided sub-steps & 22 & 0.051 $\pm$ 0.002 & 0.83 $\pm$ 0.02 & 0.21 $\pm$ 0.01 & 0.2311 & 25.44 & 7.53 & +0.0119 [+0.0109, +0.0129] \\
 & teacher, 16 guided sub-steps & 38 & 0.022 $\pm$ 0.002 & 0.95 $\pm$ 0.01 & 0.11 $\pm$ 0.01 & 0.2324 & 25.56 & 7.66 & +0.0131 [+0.0121, +0.0142] \\
 & teacher, 32 guided sub-steps & 70 & 0.000 $\pm$ 0.000 & 1.00 $\pm$ 0.00 & 0.00 $\pm$ 0.00 & 0.2329 & 25.55 & 7.48 & +0.0137 [+0.0126, +0.0148] \\
 & DMD2 finish & 7 & \textbf{0.229} $\pm$ 0.024 & 0.76 $\pm$ 0.13 & 1.20 $\pm$ 0.11 & 0.2526 & 25.77 & 4.32 & \textbf{+0.0333} [+0.0318, +0.0349] \\
 & Hyper-SDXL finish & 7 & 0.117 $\pm$ 0.008 & 0.76 $\pm$ 0.04 & 0.57 $\pm$ 0.03 & 0.2445 & 25.55 & 5.74 & +0.0252 [+0.0240, +0.0265] \\
 & SDXL-Lightning finish & 7 & 0.164 $\pm$ 0.012 & 0.80 $\pm$ 0.04 & 0.86 $\pm$ 0.06 & 0.2308 & 25.29 & 9.54 & +0.0116 [+0.0103, +0.0128] \\
8 & teacher $\hat{x}_0$ (the teacher finish) & 16 & 0.122 $\pm$ 0.004 & -- & -- & 0.2647 & 26.52 & 4.29 & -- \\
 & teacher, 4 guided sub-steps & 22 & 0.050 $\pm$ 0.003 & 0.71 $\pm$ 0.03 & 0.29 $\pm$ 0.00 & 0.2660 & 26.14 & 4.69 & +0.0013 [+0.0007, +0.0019] \\
 & teacher, 8 guided sub-steps & 30 & 0.026 $\pm$ 0.002 & 0.90 $\pm$ 0.01 & 0.19 $\pm$ 0.01 & 0.2663 & 26.17 & 4.86 & +0.0015 [+0.0009, +0.0022] \\
 & teacher, 16 guided sub-steps & 46 & 0.011 $\pm$ 0.000 & 0.97 $\pm$ 0.01 & 0.08 $\pm$ 0.01 & 0.2663 & 26.11 & 4.73 & +0.0016 [+0.0009, +0.0022] \\
 & teacher, 32 guided sub-steps & 78 & 0.000 $\pm$ 0.000 & 1.00 $\pm$ 0.00 & 0.00 $\pm$ 0.00 & 0.2661 & 26.03 & 4.58 & +0.0013 [+0.0006, +0.0020] \\
 & DMD2 finish & 15 & 0.134 $\pm$ 0.011 & 0.67 $\pm$ 0.11 & 1.05 $\pm$ 0.08 & 0.2739 & 25.99 & 3.86 & +0.0092 [+0.0084, +0.0099] \\
 & Hyper-SDXL finish & 15 & 0.085 $\pm$ 0.003 & 0.78 $\pm$ 0.04 & 0.66 $\pm$ 0.03 & 0.2712 & 26.07 & 3.60 & +0.0064 [+0.0057, +0.0071] \\
 & SDXL-Lightning finish & 15 & 0.126 $\pm$ 0.007 & 0.69 $\pm$ 0.03 & 0.99 $\pm$ 0.05 & 0.2612 & 26.01 & 5.43 & -0.0035 [-0.0044, -0.0027] \\
\bottomrule
\end{tabular}

%% file: supplement/tab/oracle_full_b.tex
\begin{tabular}{@{}rlrrrrrrrr@{}}
\toprule
$N$ & Last update & NFE & RMS to $x^\star$ & along $u$ & orthogonal & HPS & CLIP & KID$\times10^3$ & $\Delta$HPS [95\% CI] \\
\midrule
\multicolumn{10}{@{}l}{\textit{SD3-medium, flow-Euler, CFG 5, development COCO 300}} \\
4 & teacher $\hat{x}_0$ (the teacher finish) & 8 & \textbf{0.166} $\pm$ 0.020 & -- & -- & 0.2066 & 25.10 & 12.83 & -- \\
 & teacher, 4 guided sub-steps & 14 & 0.071 $\pm$ 0.006 & 0.67 $\pm$ 0.04 & 0.27 $\pm$ 0.05 & 0.2169 & 25.26 & 9.95 & +0.0103 [+0.0094, +0.0112] \\
 & teacher, 8 guided sub-steps & 22 & 0.040 $\pm$ 0.003 & 0.84 $\pm$ 0.02 & 0.18 $\pm$ 0.02 & 0.2190 & 25.18 & 9.62 & +0.0124 [+0.0113, +0.0131] \\
 & teacher, 16 guided sub-steps & 38 & 0.022 $\pm$ 0.003 & 0.94 $\pm$ 0.01 & 0.12 $\pm$ 0.03 & 0.2199 & 25.12 & 9.41 & +0.0133 [+0.0121, +0.0144] \\
 & teacher, 32 guided sub-steps & 70 & 0.000 $\pm$ 0.000 & 1.00 $\pm$ 0.00 & 0.00 $\pm$ 0.00 & 0.2201 & 25.08 & 9.57 & +0.0135 [+0.0123, +0.0147] \\
 & Hyper-SD3 finish & 8 & \textbf{0.110} $\pm$ 0.011 & 0.53 $\pm$ 0.06 & 0.46 $\pm$ 0.08 & 0.2150 & 24.95 & 10.35 & \textbf{+0.0084} [+0.0073, +0.0093] \\
8 & teacher $\hat{x}_0$ (the teacher finish) & 16 & 0.159 $\pm$ 0.028 & -- & -- & 0.2572 & 26.57 & 8.28 & -- \\
 & teacher, 4 guided sub-steps & 22 & 0.042 $\pm$ 0.002 & 0.85 $\pm$ 0.05 & 0.23 $\pm$ 0.03 & 0.2617 & 26.37 & 6.73 & +0.0045 [+0.0035, +0.0053] \\
 & teacher, 8 guided sub-steps & 30 & 0.026 $\pm$ 0.002 & 0.93 $\pm$ 0.02 & 0.15 $\pm$ 0.02 & 0.2619 & 26.33 & 6.43 & +0.0047 [+0.0038, +0.0057] \\
 & teacher, 16 guided sub-steps & 46 & 0.019 $\pm$ 0.002 & 0.97 $\pm$ 0.01 & 0.12 $\pm$ 0.02 & 0.2618 & 26.33 & 6.61 & +0.0046 [+0.0036, +0.0056] \\
 & teacher, 32 guided sub-steps & 78 & 0.000 $\pm$ 0.000 & 1.00 $\pm$ 0.00 & 0.00 $\pm$ 0.00 & 0.2616 & 26.30 & 6.38 & +0.0044 [+0.0034, +0.0053] \\
 & Hyper-SD3 finish & 16 & 0.053 $\pm$ 0.004 & 0.85 $\pm$ 0.05 & 0.30 $\pm$ 0.04 & 0.2621 & 26.37 & 6.69 & +0.0049 [+0.0039, +0.0058] \\
14 & teacher $\hat{x}_0$ (the teacher finish) & 28 & 0.176 $\pm$ 0.057 & -- & -- & 0.2781 & 26.58 & 9.15 & -- \\
 & teacher, 4 guided sub-steps & 34 & 0.032 $\pm$ 0.002 & 0.93 $\pm$ 0.04 & 0.19 $\pm$ 0.05 & 0.2783 & 26.39 & 7.95 & +0.0002 [-0.0007, +0.0012] \\
 & teacher, 8 guided sub-steps & 42 & 0.026 $\pm$ 0.003 & 0.96 $\pm$ 0.03 & 0.15 $\pm$ 0.04 & 0.2783 & 26.39 & 8.15 & +0.0003 [-0.0007, +0.0013] \\
 & teacher, 16 guided sub-steps & 58 & 0.022 $\pm$ 0.003 & 0.97 $\pm$ 0.02 & 0.13 $\pm$ 0.04 & 0.2783 & 26.38 & 7.94 & +0.0002 [-0.0007, +0.0012] \\
 & teacher, 32 guided sub-steps & 90 & 0.000 $\pm$ 0.000 & 1.00 $\pm$ 0.00 & 0.00 $\pm$ 0.00 & 0.2778 & 26.42 & 7.86 & -0.0002 [-0.0012, +0.0008] \\
 & Hyper-SD3 finish & 28 & 0.038 $\pm$ 0.003 & 0.94 $\pm$ 0.04 & 0.23 $\pm$ 0.06 & 0.2785 & 26.40 & 8.00 & +0.0005 [-0.0005, +0.0014] \\
\midrule
\multicolumn{10}{@{}l}{\textit{FLUX.1-dev, flow-Euler, embedded guidance 3.5 (one evaluation per step), development COCO 300}} \\
4 & teacher $\hat{x}_0$ (the teacher finish) & 4 & \textbf{0.202} $\pm$ 0.018 & -- & -- & 0.2181 & 24.83 & 20.56 & -- \\
 & teacher, 4 guided sub-steps & 7 & 0.087 $\pm$ 0.008 & 0.67 $\pm$ 0.04 & 0.28 $\pm$ 0.03 & 0.2274 & 24.67 & 14.86 & +0.0092 [+0.0082, +0.0103] \\
 & teacher, 8 guided sub-steps & 11 & 0.054 $\pm$ 0.007 & 0.85 $\pm$ 0.02 & 0.22 $\pm$ 0.03 & 0.2288 & 24.59 & 13.65 & +0.0107 [+0.0094, +0.0119] \\
 & teacher, 16 guided sub-steps & 19 & 0.030 $\pm$ 0.005 & 0.95 $\pm$ 0.01 & 0.14 $\pm$ 0.03 & 0.2297 & 24.53 & 12.82 & +0.0116 [+0.0102, +0.0130] \\
 & teacher, 32 guided sub-steps & 35 & 0.000 $\pm$ 0.000 & 1.00 $\pm$ 0.00 & 0.00 $\pm$ 0.00 & 0.2302 & 24.51 & 12.39 & +0.0121 [+0.0106, +0.0136] \\
 & Hyper-FLUX (16-step) finish & 4 & 0.200 $\pm$ 0.017 & 0.10 $\pm$ 0.03 & 0.40 $\pm$ 0.08 & 0.2259 & 24.92 & 15.06 & +0.0078 [+0.0069, +0.0086] \\
 & Hyper-FLUX (8-step) finish & 4 & \textbf{0.282} $\pm$ 0.035 & 0.16 $\pm$ 0.06 & 1.11 $\pm$ 0.14 & 0.2344 & 25.17 & 10.84 & \textbf{+0.0162} [+0.0147, +0.0176] \\
8 & teacher $\hat{x}_0$ (the teacher finish) & 8 & 0.115 $\pm$ 0.006 & -- & -- & 0.2804 & 25.99 & 7.48 & -- \\
 & teacher, 4 guided sub-steps & 11 & 0.038 $\pm$ 0.002 & 0.79 $\pm$ 0.02 & 0.26 $\pm$ 0.03 & 0.2802 & 25.76 & 7.41 & -0.0003 [-0.0008, +0.0002] \\
 & teacher, 8 guided sub-steps & 15 & 0.023 $\pm$ 0.002 & 0.91 $\pm$ 0.01 & 0.18 $\pm$ 0.03 & 0.2804 & 25.71 & 7.27 & -0.0000 [-0.0006, +0.0005] \\
 & teacher, 16 guided sub-steps & 23 & 0.012 $\pm$ 0.002 & 0.97 $\pm$ 0.00 & 0.10 $\pm$ 0.02 & 0.2805 & 25.68 & 7.18 & +0.0001 [-0.0005, +0.0006] \\
 & teacher, 32 guided sub-steps & 39 & 0.000 $\pm$ 0.000 & 1.00 $\pm$ 0.00 & 0.00 $\pm$ 0.00 & 0.2805 & 25.64 & 7.00 & +0.0001 [-0.0005, +0.0006] \\
 & Hyper-FLUX (16-step) finish & 8 & 0.115 $\pm$ 0.007 & 0.19 $\pm$ 0.02 & 0.58 $\pm$ 0.07 & 0.2815 & 25.89 & 7.12 & +0.0010 [+0.0007, +0.0013] \\
 & Hyper-FLUX (8-step) finish & 8 & 0.168 $\pm$ 0.014 & 0.21 $\pm$ 0.05 & 1.23 $\pm$ 0.09 & 0.2815 & 25.82 & 6.51 & +0.0011 [+0.0007, +0.0016] \\
\bottomrule
\end{tabular}

%% file: supplement/tab/sample_vs_mean_w5.tex
\begin{tabular}{@{}llllrrlrr@{}}
\toprule
 & \multicolumn{2}{c}{Latent: distance to the mean of the completions} & \multicolumn{3}{c}{DreamSim: nearest completion} & \multicolumn{3}{c}{LPIPS: nearest completion} \\
Estimate from $x_{t_N}$ & in units of $s/\sqrt{K}$ & in units of $s$ & / cloud's own & outside & inside & / cloud's own & outside & inside \\
\midrule
\multicolumn{9}{@{}l}{\textit{$N{=}4$ ($t_N=250$); spread $s=0.296$ per latent element}} \\
Teacher's last update ($\hat{x}_0$) & \textbf{1.26}\,{\tiny[1.25, 1.28]} & 0.32\,{\tiny[0.31, 0.32]} & 1.32\,{\tiny[1.28, 1.37]} & \textbf{60\%} & 3\% & 1.02\,{\tiny[1.00, 1.05]} & 30\% & 34\% \\
Teacher sampler's output & 1.26\,{\tiny[1.25, 1.28]} & 0.32\,{\tiny[0.31, 0.32]} & 1.32\,{\tiny[1.28, 1.37]} & 60\% & 2\% & 1.02\,{\tiny[1.00, 1.05]} & 30\% & 34\% \\
$x^\star$ (32 guided sub-steps) & 2.40\,{\tiny[2.38, 2.41]} & 0.60\,{\tiny[0.60, 0.60]} & 0.76\,{\tiny[0.75, 0.77]} & 0\% & 90\% & 0.77\,{\tiny[0.76, 0.77]} & 0\% & 98\% \\
LCM finish & 2.35\,{\tiny[2.32, 2.37]} & 0.59\,{\tiny[0.58, 0.59]} & 0.83\,{\tiny[0.81, 0.85]} & 2\% & 72\% & 0.78\,{\tiny[0.77, 0.79]} & 0\% & 94\% \\
TCD finish & 1.69\,{\tiny[1.68, 1.70]} & 0.42\,{\tiny[0.42, 0.43]} & 0.91\,{\tiny[0.88, 0.93]} & 6\% & 45\% & 0.80\,{\tiny[0.79, 0.81]} & 0\% & 95\% \\
Hyper-SD finish & 3.06\,{\tiny[3.03, 3.08]} & 0.76\,{\tiny[0.76, 0.77]} & 1.09\,{\tiny[1.07, 1.12]} & 28\% & 10\% & 0.94\,{\tiny[0.93, 0.95]} & 7\% & 62\% \\
\midrule
\multicolumn{9}{@{}l}{\textit{$N{=}8$ ($t_N=125$); spread $s=0.210$ per latent element}} \\
Teacher's last update ($\hat{x}_0$) & \textbf{1.13}\,{\tiny[1.12, 1.13]} & 0.28\,{\tiny[0.28, 0.28]} & 1.03\,{\tiny[1.00, 1.06]} & \textbf{18\%} & 24\% & 0.86\,{\tiny[0.84, 0.88]} & 7\% & 78\% \\
Teacher sampler's output & 1.13\,{\tiny[1.12, 1.13]} & 0.28\,{\tiny[0.28, 0.28]} & 1.03\,{\tiny[1.00, 1.06]} & 18\% & 24\% & 0.86\,{\tiny[0.84, 0.88]} & 6\% & 78\% \\
$x^\star$ (32 guided sub-steps) & 2.02\,{\tiny[2.00, 2.03]} & 0.50\,{\tiny[0.50, 0.51]} & 0.69\,{\tiny[0.69, 0.70]} & 0\% & 100\% & 0.71\,{\tiny[0.71, 0.72]} & 0\% & 100\% \\
LCM finish & 1.85\,{\tiny[1.83, 1.87]} & 0.46\,{\tiny[0.46, 0.47]} & 0.73\,{\tiny[0.72, 0.74]} & 0\% & 98\% & 0.70\,{\tiny[0.70, 0.71]} & 0\% & 100\% \\
TCD finish & 1.42\,{\tiny[1.41, 1.43]} & 0.36\,{\tiny[0.35, 0.36]} & 0.78\,{\tiny[0.77, 0.80]} & 1\% & 86\% & 0.73\,{\tiny[0.72, 0.74]} & 0\% & 100\% \\
Hyper-SD finish & 2.52\,{\tiny[2.49, 2.56]} & 0.63\,{\tiny[0.62, 0.64]} & 1.03\,{\tiny[1.00, 1.06]} & 18\% & 20\% & 0.89\,{\tiny[0.87, 0.92]} & 8\% & 79\% \\
\bottomrule
\end{tabular}

%% file: supplement/tab/sample_vs_mean_w1.tex
\begin{tabular}{@{}llllrrlrr@{}}
\toprule
 & \multicolumn{2}{c}{Latent: distance to the mean of the completions} & \multicolumn{3}{c}{DreamSim: nearest completion} & \multicolumn{3}{c}{LPIPS: nearest completion} \\
Estimate from $x_{t_N}$ & in units of $s/\sqrt{K}$ & in units of $s$ & / cloud's own & outside & inside & / cloud's own & outside & inside \\
\midrule
\multicolumn{9}{@{}l}{\textit{$N{=}4$ ($t_N=250$); spread $s=0.324$ per latent element}} \\
Teacher's last update ($\hat{x}_0$) & \textbf{1.08}\,{\tiny[1.07, 1.08]} & 0.27\,{\tiny[0.27, 0.27]} & 1.31\,{\tiny[1.24, 1.38]} & \textbf{52\%} & 0\% & 1.09\,{\tiny[1.06, 1.12]} & 50\% & 6\% \\
Teacher sampler's output & 1.08\,{\tiny[1.07, 1.08]} & 0.27\,{\tiny[0.27, 0.27]} & 1.31\,{\tiny[1.24, 1.38]} & 52\% & 0\% & 1.09\,{\tiny[1.06, 1.12]} & 50\% & 6\% \\
$x^\star$ (32 guided sub-steps) & 2.44\,{\tiny[2.42, 2.46]} & 0.61\,{\tiny[0.61, 0.62]} & 0.80\,{\tiny[0.77, 0.84]} & 2\% & 78\% & 0.82\,{\tiny[0.81, 0.83]} & 0\% & 98\% \\
LCM finish & 2.42\,{\tiny[2.39, 2.45]} & 0.61\,{\tiny[0.60, 0.61]} & 0.90\,{\tiny[0.87, 0.94]} & 0\% & 42\% & 0.82\,{\tiny[0.81, 0.83]} & 0\% & 96\% \\
TCD finish & 1.68\,{\tiny[1.66, 1.69]} & 0.42\,{\tiny[0.42, 0.42]} & 0.91\,{\tiny[0.88, 0.94]} & 0\% & 34\% & 0.84\,{\tiny[0.83, 0.86]} & 0\% & 96\% \\
Hyper-SD finish & 3.14\,{\tiny[3.10, 3.18]} & 0.79\,{\tiny[0.78, 0.79]} & 1.37\,{\tiny[1.29, 1.45]} & 66\% & 0\% & 0.96\,{\tiny[0.94, 0.98]} & 10\% & 44\% \\
\midrule
\multicolumn{9}{@{}l}{\textit{$N{=}8$ ($t_N=125$); spread $s=0.237$ per latent element}} \\
Teacher's last update ($\hat{x}_0$) & \textbf{1.07}\,{\tiny[1.07, 1.08]} & 0.27\,{\tiny[0.27, 0.27]} & 1.00\,{\tiny[0.97, 1.04]} & \textbf{12\%} & 22\% & 0.84\,{\tiny[0.82, 0.86]} & 2\% & 98\% \\
Teacher sampler's output & 1.07\,{\tiny[1.07, 1.08]} & 0.27\,{\tiny[0.27, 0.27]} & 1.00\,{\tiny[0.97, 1.04]} & 12\% & 24\% & 0.84\,{\tiny[0.82, 0.86]} & 2\% & 98\% \\
$x^\star$ (32 guided sub-steps) & 1.93\,{\tiny[1.90, 1.95]} & 0.48\,{\tiny[0.48, 0.49]} & 0.72\,{\tiny[0.70, 0.74]} & 0\% & 96\% & 0.73\,{\tiny[0.72, 0.74]} & 0\% & 100\% \\
LCM finish & 1.80\,{\tiny[1.78, 1.82]} & 0.45\,{\tiny[0.44, 0.45]} & 0.75\,{\tiny[0.73, 0.76]} & 0\% & 98\% & 0.71\,{\tiny[0.70, 0.72]} & 0\% & 100\% \\
TCD finish & 1.35\,{\tiny[1.34, 1.37]} & 0.34\,{\tiny[0.34, 0.34]} & 0.78\,{\tiny[0.76, 0.80]} & 0\% & 88\% & 0.73\,{\tiny[0.72, 0.74]} & 0\% & 100\% \\
Hyper-SD finish & 2.39\,{\tiny[2.35, 2.43]} & 0.60\,{\tiny[0.59, 0.61]} & 1.00\,{\tiny[0.96, 1.04]} & 10\% & 16\% & 0.85\,{\tiny[0.83, 0.87]} & 0\% & 88\% \\
\bottomrule
\end{tabular}

%% file: supplement/tab/terminal.tex
\begin{tabular}{@{}llrrrr@{}}
\toprule
Setting & Last step from the same $x_{t_N}$ & $\Delta$NFE & $\Delta$HPSv2.1 [95\% CI] & $\Delta$HF ratio & $\Delta$CLIP \\
\midrule
SD1.5, DPM-Solver++ $N{=}4$ & teacher $\hat{x}_0$, no CFG & -1 & -0.0080 [-0.0085, -0.0075] & -0.002 & -0.58 \\
 & teacher, 4 small steps (CFG) & +6 & +0.0162 [+0.0156, +0.0168] & +0.020 & +0.47 \\
 & Hyper-SD finish & -1 & +0.0380 [+0.0370, +0.0390] & +0.033 & +0.45 \\
 & TCD finish & -1 & +0.0128 [+0.0121, +0.0134] & +0.014 & +0.11 \\
 & LCM finish & -1 & +0.0243 [+0.0235, +0.0251] & +0.037 & +0.11 \\
\midrule
SD3, flow-Euler $N{=}4$ & teacher $\hat{x}_0$, no CFG & -1 & -0.0085 [-0.0097, -0.0074] & -0.005 & -0.57 \\
 & teacher, 4 small steps (CFG) & +6 & +0.0103 [+0.0094, +0.0112] & +0.006 & +0.15 \\
 & Hyper-SD3 finish, CFG 3 & +0 & +0.0084 [+0.0073, +0.0093] & +0.004 & -0.15 \\
 & Hyper-SD3 finish, CFG 1 & -1 & -0.0009 [-0.0022, +0.0002] & +0.000 & -0.51 \\
 & Hyper-SD3 finish, CFG 5 & +0 & +0.0119 [+0.0108, +0.0131] & +0.010 & -0.09 \\
\bottomrule
\end{tabular}

%% file: supplement/tab/sharpen_full.tex
\begin{tabular}{@{}lrrrrrrrr@{}}
\toprule
Arm & NFE & HF ratio & HPSv2.1 & PickScore & CLIP & $\Delta$HPSv2.1 [95\% CI] & $\Delta$PickScore [95\% CI] & $\Delta$CLIP [95\% CI] \\
\midrule
teacher, $N{=}4$ & 8 & 0.052 & 0.2072 & 20.439 & 24.93 & -- & -- & -- \\
\quad unsharp mask (1.5, 120\%) & 8 & 0.093 & 0.2125 & 20.496 & 24.89 & +0.0053 [+0.0048, +0.0058] & +0.057 [+0.044, +0.070] & -0.04 [-0.13, +0.06] \\
\quad unsharp mask (2, 200\%) & 8 & \textbf{0.144} & 0.2177 & 20.483 & 25.13 & \textbf{+0.0105} [+0.0098, +0.0112] & +0.044 [+0.025, +0.064] & +0.21 [+0.08, +0.34] \\
\quad teacher $N{=}3$ + Hyper-SD finish & 7 & \textbf{0.084} & 0.2388 & 21.170 & 25.68 & \textbf{+0.0315} [+0.0295, +0.0337] & +0.731 [+0.668, +0.797] & +0.75 [+0.48, +1.03] \\
\midrule
teacher, $N{=}8$ & 16 & 0.091 & 0.2357 & 20.963 & 25.88 & -- & -- & -- \\
\quad unsharp mask (1.5, 120\%) & 16 & 0.159 & 0.2396 & 20.990 & 25.80 & +0.0039 [+0.0034, +0.0044] & +0.027 [+0.014, +0.041] & -0.08 [-0.16, +0.00] \\
\quad unsharp mask (2, 200\%) & 16 & \textbf{0.225} & 0.2425 & 20.911 & 26.01 & \textbf{+0.0068} [+0.0062, +0.0075] & -0.051 [-0.071, -0.032] & +0.13 [+0.01, +0.25] \\
\quad teacher $N{=}7$ + Hyper-SD finish & 15 & \textbf{0.109} & 0.2450 & 21.208 & 25.95 & \textbf{+0.0094} [+0.0082, +0.0105] & +0.245 [+0.214, +0.277] & +0.07 [-0.07, +0.21] \\
\bottomrule
\end{tabular}

%% file: supplement/tab/effects.tex
\begin{tabular}{@{}llccllll@{}}
\toprule
Finisher & $N$ & NFE & wins & $\Delta$HPSv2.1 [95\% CI] & $\Delta$PickScore [95\% CI] & $\Delta$CLIP [95\% CI] & KID$\times10^3$ \\
\midrule
\multicolumn{8}{@{}l}{\emph{SD1.5, held-out PartiPrompts (300)}} \\
Hyper-SD$^{\dagger}$ & 4 & $8\to7$ & 98\% & \textbf{+0.0315} [+0.0295, +0.0337] & +0.731 [+0.668, +0.797] & +0.75 [+0.48, +1.03] & -- \\
Hyper-SD$^{\dagger}$ & 8 & $16\to15$ & 85\% & +0.0094 [+0.0082, +0.0105] & +0.245 [+0.214, +0.277] & +0.07 [-0.07, +0.21] & -- \\
LCM$^{\dagger}$ & 4 & $8\to7$ & 96\% & \textbf{+0.0188} [+0.0173, +0.0206] & +0.327 [+0.286, +0.368] & +0.24 [+0.05, +0.44] & -- \\
TCD$^{\dagger}$ & 4 & $8\to7$ & 87\% & \textbf{+0.0088} [+0.0078, +0.0099] & +0.176 [+0.147, +0.207] & +0.11 [-0.05, +0.26] & -- \\
\midrule
\multicolumn{8}{@{}l}{\emph{SD1.5, held-out COCO (2000)}} \\
Hyper-SD & 4 & $8\to7$ & 100\% & \textbf{+0.0383} [+0.0376, +0.0390] & +0.904 [+0.880, +0.926] & +0.48 [+0.38, +0.57] & $\mathbf{8.15}\to\mathbf{3.47}$ {\tiny($\pm$0.28)} \\
Hyper-SD & 8 & $16\to15$ & 92\% & +0.0109 [+0.0106, +0.0113] & +0.311 [+0.299, +0.323] & -0.19 [-0.24, -0.13] & $4.47\to3.10$ {\tiny($\pm$0.14)} \\
\midrule
\multicolumn{8}{@{}l}{\emph{SD3, held-out COCO (600)}} \\
Hyper-SD3$^{\dagger}$ & 4 & $8\to8$ & 82\% & \textbf{+0.0083} [+0.0075, +0.0091] & +0.154 [+0.127, +0.182] & +0.05 [-0.08, +0.17] & $\mathbf{12.84}\to\mathbf{10.25}$ {\tiny($\pm$0.22)} \\
Hyper-SD3$^{\dagger}$ & 8 & $16\to16$ & 70\% & +0.0037 [+0.0031, +0.0043] & +0.095 [+0.072, +0.118] & \textbf{-0.25} [-0.35, -0.15] & $8.62\to7.59$ {\tiny($\pm$0.36)} \\
\midrule
\multicolumn{8}{@{}l}{\emph{SDXL, development COCO (300)}} \\
DMD2 & 4 & $8\to7$ & 99\% & \textbf{+0.0333} [+0.0318, +0.0349] & +0.749 [+0.694, +0.804] & -0.10 [-0.32, +0.11] & $\mathbf{8.68}\to\mathbf{4.30}$ \\
DMD2 & 8 & $16\to15$ & 92\% & +0.0092 [+0.0084, +0.0099] & +0.306 [+0.278, +0.333] & -0.53 [-0.66, -0.39] & $4.36\to3.81$ \\
Lightning & 4 & $8\to7$ & 86\% & \textbf{+0.0116} [+0.0103, +0.0128] & +0.249 [+0.208, +0.289] & -0.58 [-0.77, -0.41] & $\mathbf{8.68}\to\mathbf{9.64}$ \\
Lightning & 8 & $16\to15$ & 31\% & -0.0035 [-0.0044, -0.0027] & -0.037 [-0.068, -0.002] & -0.51 [-0.67, -0.36] & $4.36\to5.38$ \\
\midrule
\multicolumn{8}{@{}l}{\emph{FLUX.1-dev, development COCO (300)}} \\
Hyper-FLUX & 4 & $4\to4$ & 91\% & \textbf{+0.0162} [+0.0147, +0.0176] & +0.220 [+0.188, +0.255] & +0.34 [+0.17, +0.52] & $\mathbf{20.56}\to\mathbf{10.84}$ \\
Hyper-FLUX & 8 & $8\to8$ & 59\% & +0.0011 [+0.0007, +0.0016] & +0.048 [+0.035, +0.061] & -0.17 [-0.24, -0.11] & $7.48\to6.51$ \\
\bottomrule
\end{tabular}

%% file: supplement/tab/heldout_second.tex
\begin{tabular}{lllrrrrrr}
\toprule
Model & Steps & Update & NFE & HPSv2.1 & PickScore & CLIP & FID & KID $\times10^3$ \\
\midrule
SDXL & 4 & Teacher & 8 & \textbf{0.2216} & 21.16 & 26.35 & 86.99 & \textbf{9.09} \\
SDXL & 4 & DMD2 & 7 & \textbf{0.2559} & 21.92 & 26.23 & 78.21 & \textbf{4.34} \\
SDXL & 4 & Hyper-SDXL & 7 & 0.2470 & 21.72 & 26.13 & 81.34 & 6.25 \\
SDXL & 4 & SDXL-Lightning & 7 & 0.2341 & 21.44 & 25.85 & 86.53 & 9.46 \\
SDXL & 8 & Teacher & 16 & 0.2666 & 22.10 & 26.76 & 77.66 & 4.86 \\
SDXL & 8 & DMD2 & 15 & 0.2753 & 22.40 & 26.28 & 75.61 & 4.03 \\
SDXL & 8 & Hyper-SDXL & 15 & 0.2732 & 22.34 & 26.42 & 76.37 & 4.18 \\
SDXL & 8 & SDXL-Lightning & 15 & \textbf{0.2637} & 22.08 & 26.36 & 78.54 & \textbf{5.67} \\
FLUX.1-dev & 4 & Teacher & 4 & \textbf{0.2219} & 21.33 & 25.15 & 105.50 & \textbf{18.04} \\
FLUX.1-dev & 4 & Hyper-FLUX (8-step) & 4 & \textbf{0.2392} & 21.56 & 25.48 & 94.17 & \textbf{10.84} \\
FLUX.1-dev & 4 & Hyper-FLUX (16-step) & 4 & \textbf{0.2303} & 21.45 & 25.27 & 99.34 & \textbf{14.27} \\
FLUX.1-dev & 8 & Teacher & 8 & 0.2841 & 22.64 & 26.19 & 81.38 & 8.70 \\
FLUX.1-dev & 8 & Hyper-FLUX (8-step) & 8 & 0.2854 & 22.69 & 26.01 & 79.80 & 8.29 \\
FLUX.1-dev & 8 & Hyper-FLUX (16-step) & 8 & 0.2853 & 22.67 & 26.09 & 80.54 & 8.47 \\
\bottomrule
\end{tabular}

%% file: supplement/tab/e1_full_development.tex
\begin{tabular}{@{}lrrrrrrrrrr@{}}
\toprule
Arm & NFE & HPS & PickScore & CLIP & HF & KID$\times10^3$ & $\Delta$HPS [95\% CI] & $\Delta$PickScore & $\Delta$CLIP [95\% CI] & Win \\
\midrule
\multicolumn{11}{@{}l}{\textit{SD1.5, DPM-Solver++, development COCO 300}} \\
Teacher, $N{=}4$ & 8 & 0.2068 & 20.386 & 25.16 & 0.048 & 7.90 & -- & -- & -- & -- \\
\quad $N-1$ + Hyper-SD finish & 7 & 0.2448 & 21.290 & 25.61 & 0.081 & 3.71 & +0.0380 [+0.0370, +0.0390] & +0.904 & +0.45 [+0.31, +0.58] & 100\% \\
\quad $N-1$ + LCM finish & 7 & 0.2311 & 20.820 & 25.27 & 0.085 & 3.23 & +0.0243 [+0.0235, +0.0251] & +0.434 & +0.11 [+0.01, +0.22] & 99\% \\
\quad $N-1$ + TCD finish & 7 & 0.2195 & 20.619 & 25.26 & 0.062 & 4.37 & +0.0128 [+0.0121, +0.0134] & +0.233 & +0.11 [+0.02, +0.19] & 93\% \\
Teacher, $N{=}8$ & 16 & 0.2413 & 21.095 & 26.02 & 0.080 & 3.90 & -- & -- & -- & -- \\
\quad $N-1$ + Hyper-SD finish & 15 & 0.2520 & 21.379 & 25.79 & 0.099 & 2.98 & +0.0107 [+0.0102, +0.0112] & +0.284 & -0.23 [-0.30, -0.16] & 93\% \\
\quad $N-1$ + LCM finish & 15 & 0.2494 & 21.240 & 25.84 & 0.102 & 3.10 & +0.0080 [+0.0077, +0.0084] & +0.145 & -0.18 [-0.23, -0.13] & 96\% \\
\quad $N-1$ + TCD finish & 15 & 0.2443 & 21.158 & 25.91 & 0.087 & 3.28 & +0.0030 [+0.0028, +0.0032] & +0.063 & -0.11 [-0.15, -0.08] & 84\% \\
Teacher, $N{=}16$ & 32 & 0.2497 & 21.281 & 26.00 & 0.094 & 3.57 & -- & -- & -- & -- \\
\quad $N-1$ + Hyper-SD finish & 31 & 0.2527 & 21.327 & 25.83 & 0.109 & 2.65 & +0.0029 [+0.0025, +0.0033] & +0.045 & -0.18 [-0.24, -0.11] & 68\% \\
\quad $N-1$ + LCM finish & 31 & 0.2534 & 21.339 & 25.87 & 0.105 & 3.19 & +0.0037 [+0.0035, +0.0039] & +0.058 & -0.14 [-0.17, -0.11] & 89\% \\
\quad $N-1$ + TCD finish & 31 & 0.2506 & 21.297 & 25.93 & 0.097 & 3.22 & +0.0008 [+0.0007, +0.0009] & +0.016 & -0.07 [-0.10, -0.06] & 68\% \\
Teacher, $N{=}25$ & 50 & 0.2515 & 21.311 & 25.97 & 0.097 & 3.50 & -- & -- & -- & -- \\
\quad $N-1$ + Hyper-SD finish & 49 & 0.2517 & 21.267 & 25.82 & 0.111 & 2.68 & +0.0002 [-0.0001, +0.0006] & -0.044 & -0.14 [-0.20, -0.09] & 52\% \\
\quad $N-1$ + LCM finish & 49 & 0.2539 & 21.341 & 25.88 & 0.105 & 3.18 & +0.0024 [+0.0023, +0.0026] & +0.030 & -0.09 [-0.11, -0.07] & 87\% \\
\quad $N-1$ + TCD finish & 49 & 0.2517 & 21.312 & 25.92 & 0.099 & 3.22 & +0.0002 [+0.0002, +0.0003] & +0.000 & -0.05 [-0.07, -0.03] & 58\% \\
\midrule
\multicolumn{11}{@{}l}{\textit{SD3-medium, flow-Euler, development COCO 300}} \\
Teacher, $N{=}4$ & 8 & 0.2066 & 20.632 & 25.10 & 0.028 & 12.83 & -- & -- & -- & -- \\
\quad $N-1$ + Hyper-SD3 (CFG 3) finish & 8 & 0.2150 & 20.794 & 24.95 & 0.031 & 10.31 & +0.0084 [+0.0073, +0.0093] & +0.162 & -0.15 [-0.34, +0.02] & 83\% \\
Teacher, $N{=}8$ & 16 & 0.2572 & 21.785 & 26.57 & 0.048 & 8.01 & -- & -- & -- & -- \\
\quad $N-1$ + Hyper-SD3 (CFG 3) finish & 16 & 0.2621 & 21.916 & 26.37 & 0.052 & 6.86 & +0.0049 [+0.0039, +0.0058] & +0.131 & -0.21 [-0.35, -0.05] & 76\% \\
Teacher, $N{=}14$ & 28 & 0.2781 & 22.282 & 26.58 & 0.059 & 9.11 & -- & -- & -- & -- \\
\quad $N-1$ + Hyper-SD3 (CFG 3) finish & 28 & 0.2785 & 22.317 & 26.40 & 0.062 & 7.92 & +0.0005 [-0.0005, +0.0014] & +0.035 & -0.18 [-0.30, -0.06] & 53\% \\
Teacher, $N{=}28$ & 56 & 0.2865 & 22.500 & 26.26 & 0.067 & 9.89 & -- & -- & -- & -- \\
\quad $N-1$ + Hyper-SD3 (CFG 3) finish & 56 & 0.2872 & 22.557 & 26.26 & 0.069 & 9.58 & +0.0007 [-0.0001, +0.0015] & +0.056 & +0.01 [-0.09, +0.11] & 58\% \\
\midrule
\multicolumn{11}{@{}l}{\textit{SDXL, DPM-Solver++, development COCO 300}} \\
Teacher, $N{=}4$ & 8 & 0.2193 & 21.095 & 25.87 & 0.041 & 8.68 & -- & -- & -- & -- \\
\quad $N-1$ + DMD2 finish & 7 & 0.2526 & 21.844 & 25.77 & 0.071 & 4.30 & +0.0333 [+0.0318, +0.0349] & +0.749 & -0.10 [-0.32, +0.11] & 99\% \\
\quad $N-1$ + Hyper-SDXL finish & 7 & 0.2445 & 21.649 & 25.55 & 0.056 & 5.75 & +0.0252 [+0.0240, +0.0265] & +0.555 & -0.31 [-0.50, -0.14] & 99\% \\
\quad $N-1$ + SDXL-Lightning finish & 7 & 0.2308 & 21.344 & 25.29 & 0.054 & 9.64 & +0.0116 [+0.0103, +0.0128] & +0.249 & -0.58 [-0.77, -0.41] & 86\% \\
Teacher, $N{=}8$ & 16 & 0.2647 & 22.054 & 26.52 & 0.070 & 4.36 & -- & -- & -- & -- \\
\quad $N-1$ + DMD2 finish & 15 & 0.2739 & 22.359 & 25.99 & 0.088 & 3.81 & +0.0092 [+0.0084, +0.0099] & +0.306 & -0.53 [-0.66, -0.39] & 92\% \\
\quad $N-1$ + Hyper-SDXL finish & 15 & 0.2712 & 22.283 & 26.07 & 0.078 & 3.55 & +0.0064 [+0.0057, +0.0071] & +0.230 & -0.44 [-0.56, -0.32] & 85\% \\
\quad $N-1$ + SDXL-Lightning finish & 15 & 0.2612 & 22.017 & 26.01 & 0.076 & 5.38 & -0.0035 [-0.0044, -0.0027] & -0.037 & -0.51 [-0.67, -0.36] & 31\% \\
Teacher, $N{=}16$ & 32 & 0.2769 & 22.394 & 26.24 & 0.080 & 4.23 & -- & -- & -- & -- \\
\quad $N-1$ + DMD2 finish & 31 & 0.2791 & 22.535 & 25.90 & 0.092 & 3.89 & +0.0022 [+0.0017, +0.0027] & +0.141 & -0.34 [-0.44, -0.25] & 71\% \\
\quad $N-1$ + Hyper-SDXL finish & 31 & 0.2776 & 22.486 & 25.92 & 0.086 & 3.58 & +0.0007 [+0.0003, +0.0011] & +0.093 & -0.32 [-0.40, -0.25] & 58\% \\
\quad $N-1$ + SDXL-Lightning finish & 31 & 0.2708 & 22.308 & 25.98 & 0.086 & 4.56 & -0.0061 [-0.0069, -0.0055] & -0.086 & -0.26 [-0.35, -0.17] & 12\% \\

\bottomrule
\end{tabular}

%% file: supplement/tab/e1_full_heldout.tex
\begin{tabular}{@{}lrrrrrrrrrr@{}}
\toprule
Arm & NFE & HPS & PickScore & CLIP & HF & KID$\times10^3$ & $\Delta$HPS [95\% CI] & $\Delta$PickScore & $\Delta$CLIP [95\% CI] & Win \\
\midrule
\multicolumn{11}{@{}l}{\textit{SD1.5, held-out PartiPrompts 300}} \\
Teacher, $N{=}4$ & 8 & 0.2072 & 20.439 & 24.93 & 0.052 & -- & -- & -- & -- & -- \\
\quad $N-1$ + Hyper-SD finish & 7 & 0.2388 & 21.170 & 25.68 & 0.084 & -- & +0.0315 [+0.0295, +0.0337] & +0.731 & +0.75 [+0.48, +1.03] & 98\% \\
\quad $N-1$ + LCM finish & 7 & 0.2261 & 20.766 & 25.17 & 0.090 & -- & +0.0188 [+0.0173, +0.0206] & +0.327 & +0.24 [+0.05, +0.44] & 96\% \\
\quad $N-1$ + TCD finish & 7 & 0.2161 & 20.615 & 25.03 & 0.065 & -- & +0.0088 [+0.0078, +0.0099] & +0.176 & +0.11 [-0.05, +0.26] & 87\% \\
Teacher, $N{=}8$ & 16 & 0.2357 & 20.963 & 25.88 & 0.091 & -- & -- & -- & -- & -- \\
\quad $N-1$ + Hyper-SD finish & 15 & 0.2450 & 21.208 & 25.95 & 0.109 & -- & +0.0094 [+0.0082, +0.0105] & +0.245 & +0.07 [-0.07, +0.21] & 85\% \\
\quad $N-1$ + LCM finish & 15 & 0.2425 & 21.082 & 25.78 & 0.113 & -- & +0.0069 [+0.0062, +0.0076] & +0.120 & -0.10 [-0.19, +0.00] & 89\% \\
\quad $N-1$ + TCD finish & 15 & 0.2383 & 21.024 & 25.77 & 0.098 & -- & +0.0026 [+0.0022, +0.0031] & +0.061 & -0.11 [-0.18, -0.04] & 75\% \\
Teacher, $N{=}25$ & 50 & 0.2445 & 21.124 & 25.80 & 0.111 & -- & -- & -- & -- & -- \\
\quad $N-1$ + Hyper-SD finish & 49 & 0.2451 & 21.109 & 25.97 & 0.124 & -- & +0.0007 [-0.0000, +0.0014] & -0.016 & +0.17 [+0.05, +0.29] & 54\% \\
\quad $N-1$ + LCM finish & 49 & 0.2465 & 21.146 & 25.79 & 0.118 & -- & +0.0020 [+0.0017, +0.0023] & +0.022 & -0.01 [-0.05, +0.03] & 79\% \\
\quad $N-1$ + TCD finish & 49 & 0.2448 & 21.130 & 25.79 & 0.112 & -- & +0.0003 [+0.0001, +0.0005] & +0.006 & -0.02 [-0.05, +0.02] & 57\% \\
\midrule
\multicolumn{11}{@{}l}{\textit{SD1.5, held-out COCO 2000}} \\
Teacher, $N{=}4$ & 8 & 0.2088 & 20.458 & 25.38 & 0.049 & 8.15 & -- & -- & -- & -- \\
\quad $N-1$ + Hyper-SD finish & 7 & 0.2471 & 21.362 & 25.86 & 0.080 & 3.47 & +0.0383 [+0.0376, +0.0390] & +0.904 & +0.48 [+0.38, +0.57] & 100\% \\
Teacher, $N{=}8$ & 16 & 0.2431 & 21.142 & 26.14 & 0.080 & 4.47 & -- & -- & -- & -- \\
\quad $N-1$ + Hyper-SD finish & 15 & 0.2540 & 21.453 & 25.95 & 0.098 & 3.10 & +0.0109 [+0.0106, +0.0113] & +0.311 & -0.19 [-0.24, -0.13] & 92\% \\
\midrule
\multicolumn{11}{@{}l}{\textit{SD3-medium, held-out COCO 600}} \\
Teacher, $N{=}4$ & 8 & 0.2062 & 20.579 & 25.31 & 0.029 & 12.84 & -- & -- & -- & -- \\
\quad $N-1$ + Hyper-SD3 (CFG 3) finish & 8 & 0.2145 & 20.733 & 25.36 & 0.033 & 10.25 & +0.0083 [+0.0075, +0.0091] & +0.154 & +0.05 [-0.08, +0.17] & 82\% \\
\quad $N-1$ + Hyper-SD3 (CFG 5) finish & 8 & 0.2185 & 20.768 & 25.44 & 0.040 & 9.93 & +0.0123 [+0.0115, +0.0131] & +0.189 & +0.13 [-0.01, +0.27] & 90\% \\
Teacher, $N{=}8$ & 16 & 0.2623 & 21.850 & 26.77 & 0.052 & 8.62 & -- & -- & -- & -- \\
\quad $N-1$ + Hyper-SD3 (CFG 3) finish & 16 & 0.2660 & 21.945 & 26.52 & 0.057 & 7.59 & +0.0037 [+0.0031, +0.0043] & +0.095 & -0.25 [-0.35, -0.15] & 70\% \\
\quad $N-1$ + Hyper-SD3 (CFG 5) finish & 16 & 0.2659 & 21.958 & 26.51 & 0.059 & 7.79 & +0.0036 [+0.0030, +0.0043] & +0.108 & -0.26 [-0.36, -0.15] & 70\% \\
Teacher, $N{=}28$ & 56 & 0.2895 & 22.527 & 26.44 & 0.070 & 9.65 & -- & -- & -- & -- \\
\quad $N-1$ + Hyper-SD3 (CFG 3) finish & 56 & 0.2905 & 22.545 & 26.42 & 0.072 & 9.50 & +0.0010 [+0.0004, +0.0015] & +0.017 & -0.03 [-0.10, +0.05] & 53\% \\
\quad $N-1$ + Hyper-SD3 (CFG 5) finish & 56 & 0.2901 & 22.536 & 26.40 & 0.072 & 9.36 & +0.0006 [+0.0000, +0.0011] & +0.009 & -0.05 [-0.12, +0.03] & 50\% \\
\bottomrule
\end{tabular}

%% file: supplement/tab/latency.tex
\begin{tabular}{@{}lrrrr@{}}
\toprule
Sampler & NFE & batch & ms / image & peak VRAM (GB) \\
\midrule
\multicolumn{5}{@{}l}{\textit{SD1.5, $512^2$, DPM-Solver++, held-out PartiPrompts (RTX 5090)}} \\
Student only: Hyper-SD LoRA, 4 steps & 4 & 32 & 624 & 27.9 \\
Teacher, $N{=}4$ & 8 & 32 & 884 & 30.9 \\
\quad $N-1$ + Hyper-SD finish & 7 & 32 & 873 & 30.9 \\
Teacher, $N{=}8$ & 16 & 32 & 1007 & 30.9 \\
\quad $N-1$ + Hyper-SD finish & 15 & 32 & 998 & 30.9 \\
Teacher, $N{=}25$ & 50 & 32 & 1538 & 30.9 \\
\quad $N-1$ + Hyper-SD finish & 49 & 32 & 1517 & 30.9 \\
\midrule
\multicolumn{5}{@{}l}{\textit{SD3-medium, $1024^2$, flow-Euler, held-out COCO (H200)}} \\
Student only: Hyper-SD3, 4 steps (CFG 3) & 8 & 8 & 393 & 31.4 \\
Teacher, $N{=}4$ & 8 & 8 & 353 & 35.0 \\
\quad $N-1$ + Hyper-SD3 finish & 8 & 8 & 354 & 35.1 \\
Teacher, $N{=}8$ & 16 & 8 & 608 & 35.1 \\
\quad $N-1$ + Hyper-SD3 finish & 16 & 8 & 613 & 35.1 \\
Teacher, $N{=}28$ & 56 & 8 & 1896 & 35.1 \\
\quad $N-1$ + Hyper-SD3 finish & 56 & 8 & 1898 & 35.1 \\
\midrule
\multicolumn{5}{@{}l}{\textit{SDXL, $1024^2$, DPM-Solver++, development COCO (H200)}} \\
Student only: DMD2, 4 steps & 4 & 8 & 278 & 32.9 \\
Teacher, $N{=}4$ & 8 & 8 & 463 & 36.7 \\
\quad $N-1$ + DMD2 finish & 7 & 8 & 421 & 36.7 \\
Teacher, $N{=}8$ & 16 & 8 & 818 & 36.7 \\
\quad $N-1$ + DMD2 finish & 15 & 8 & 774 & 36.7 \\
Teacher, $N{=}16$ & 32 & 8 & 1524 & 36.7 \\
\quad $N-1$ + DMD2 finish & 31 & 8 & 1481 & 36.7 \\
\bottomrule
\end{tabular}

%% file: supplement/tab/grids_full.tex
\begin{tabular}{@{}llrrrrrrrrr@{}}
\toprule
$N$ & grid & $t_N$ & arm & NFE & HPSv2.1 & PickScore & CLIP & KID$\times10^3$ & $\Delta$HPSv2.1 [95\% CI] & $\Delta$CLIP [95\% CI] \\
\midrule
4 & trailing (ours) & 250 & teacher, $N$ nodes & 8 & 0.2073 & 20.422 & 25.10 & 9.08 & -- & -- \\
 & & & \quad $N-1$ nodes + finish & 7 & 0.2453 & 21.297 & 25.52 & 4.80 & +0.0380 [+0.0362, +0.0399] & +0.42 [+0.18, +0.65] \\
4 & diffusers leading & 201 & teacher, $N$ nodes & 8 & 0.2024 & 20.240 & 24.48 & 8.24 & -- & -- \\
 & & & \quad $N-1$ nodes + finish & 7 & 0.2292 & 20.869 & 24.94 & 3.76 & +0.0268 [+0.0253, +0.0282] & +0.45 [+0.24, +0.67] \\
 & & & \quad trailing $N-1$ + finish, vs.\ this teacher & 7 & 0.2453 & 21.297 & 25.52 & 4.80 & +0.0428 [+0.0391, +0.0469] & +1.03 [+0.69, +1.38] \\
4 & Karras $\rho{=}7$ & 1 & teacher, $N$ nodes & 8 & 0.1831 & 19.809 & 23.26 & 21.43 & -- & -- \\
 & & & \quad $N-1$ nodes + finish & 7 & 0.1831 & 19.808 & 23.23 & 21.38 & -0.0001 [-0.0002, +0.0001] & -0.03 [-0.06, +0.01] \\
 & & & \quad trailing $N-1$ + finish, vs.\ this teacher & 7 & 0.2453 & 21.297 & 25.52 & 4.80 & +0.0621 [+0.0594, +0.0649] & +2.25 [+1.93, +2.57] \\
4 & exponential & 1 & teacher, $N$ nodes & 8 & 0.1754 & 19.636 & 22.70 & 19.25 & -- & -- \\
 & & & \quad $N-1$ nodes + finish & 7 & 0.1753 & 19.636 & 22.69 & 19.86 & -0.0001 [-0.0003, +0.0000] & -0.01 [-0.05, +0.04] \\
 & & & \quad trailing $N-1$ + finish, vs.\ this teacher & 7 & 0.2453 & 21.297 & 25.52 & 4.80 & +0.0699 [+0.0669, +0.0728] & +2.81 [+2.43, +3.18] \\
4 & AYS & 24 & teacher, $N$ nodes & 8 & 0.2045 & 20.173 & 24.53 & 7.18 & -- & -- \\
 & & & \quad $N-1$ nodes + finish & 7 & 0.2057 & 20.122 & 24.32 & 9.25 & +0.0012 [+0.0004, +0.0020] & -0.22 [-0.35, -0.08] \\
 & & & \quad trailing $N-1$ + finish, vs.\ this teacher & 7 & 0.2453 & 21.297 & 25.52 & 4.80 & +0.0408 [+0.0383, +0.0433] & +0.98 [+0.71, +1.27] \\
\midrule
8 & trailing (ours) & 125 & teacher, $N$ nodes & 16 & 0.2412 & 21.117 & 25.89 & 4.89 & -- & -- \\
 & & & \quad $N-1$ nodes + finish & 15 & 0.2522 & 21.410 & 25.66 & 3.05 & +0.0110 [+0.0101, +0.0119] & -0.22 [-0.36, -0.09] \\
8 & diffusers leading & 112 & teacher, $N$ nodes & 16 & 0.2339 & 20.945 & 25.59 & 3.76 & -- & -- \\
 & & & \quad $N-1$ nodes + finish & 15 & 0.2425 & 21.176 & 25.47 & 2.78 & +0.0085 [+0.0077, +0.0094] & -0.12 [-0.26, +0.03] \\
 & & & \quad trailing $N-1$ + finish, vs.\ this teacher & 15 & 0.2522 & 21.410 & 25.66 & 3.05 & +0.0183 [+0.0152, +0.0215] & +0.08 [-0.23, +0.36] \\
8 & Karras $\rho{=}7$ & 1 & teacher, $N$ nodes & 16 & 0.2442 & 21.026 & 25.41 & 2.97 & -- & -- \\
 & & & \quad $N-1$ nodes + finish & 15 & 0.2438 & 21.011 & 25.38 & 2.75 & -0.0003 [-0.0005, -0.0002] & -0.03 [-0.06, -0.00] \\
 & & & \quad trailing $N-1$ + finish, vs.\ this teacher & 15 & 0.2522 & 21.410 & 25.66 & 3.05 & +0.0081 [+0.0068, +0.0095] & +0.25 [+0.05, +0.43] \\
8 & exponential & 1 & teacher, $N$ nodes & 16 & 0.2393 & 20.919 & 25.50 & 3.32 & -- & -- \\
 & & & \quad $N-1$ nodes + finish & 15 & 0.2388 & 20.901 & 25.44 & 3.04 & -0.0005 [-0.0007, -0.0004] & -0.05 [-0.09, -0.02] \\
 & & & \quad trailing $N-1$ + finish, vs.\ this teacher & 15 & 0.2522 & 21.410 & 25.66 & 3.05 & +0.0129 [+0.0112, +0.0146] & +0.17 [-0.06, +0.41] \\
8 & AYS & 24 & teacher, $N$ nodes & 16 & 0.2471 & 21.177 & 25.75 & 3.62 & -- & -- \\
 & & & \quad $N-1$ nodes + finish & 15 & 0.2465 & 21.117 & 25.64 & 2.48 & -0.0006 [-0.0013, +0.0000] & -0.12 [-0.22, -0.02] \\
 & & & \quad trailing $N-1$ + finish, vs.\ this teacher & 15 & 0.2522 & 21.410 & 25.66 & 3.05 & +0.0051 [+0.0033, +0.0070] & -0.09 [-0.32, +0.11] \\
\midrule
16 & trailing (ours) & 62 & teacher, $N$ nodes & 32 & 0.2498 & 21.339 & 25.85 & 4.38 & -- & -- \\
 & & & \quad $N-1$ nodes + finish & 31 & 0.2526 & 21.368 & 25.66 & 3.29 & +0.0029 [+0.0022, +0.0035] & -0.20 [-0.31, -0.09] \\
16 & diffusers leading & 59 & teacher, $N$ nodes & 32 & 0.2455 & 21.194 & 25.74 & 3.49 & -- & -- \\
 & & & \quad $N-1$ nodes + finish & 31 & 0.2477 & 21.195 & 25.65 & 2.86 & +0.0022 [+0.0014, +0.0029] & -0.10 [-0.21, +0.02] \\
 & & & \quad trailing $N-1$ + finish, vs.\ this teacher & 31 & 0.2526 & 21.368 & 25.66 & 3.29 & +0.0071 [+0.0044, +0.0099] & -0.09 [-0.33, +0.13] \\
16 & Karras $\rho{=}7$ & 1 & teacher, $N$ nodes & 32 & 0.2515 & 21.308 & 25.72 & 3.48 & -- & -- \\
 & & & \quad $N-1$ nodes + finish & 31 & 0.2510 & 21.289 & 25.68 & 3.27 & -0.0006 [-0.0007, -0.0004] & -0.03 [-0.07, -0.00] \\
 & & & \quad trailing $N-1$ + finish, vs.\ this teacher & 31 & 0.2526 & 21.368 & 25.66 & 3.29 & +0.0011 [-0.0002, +0.0023] & -0.06 [-0.22, +0.08] \\
16 & exponential & 1 & teacher, $N$ nodes & 32 & 0.2500 & 21.254 & 25.74 & 3.45 & -- & -- \\
 & & & \quad $N-1$ nodes + finish & 31 & 0.2494 & 21.235 & 25.71 & 3.30 & -0.0006 [-0.0008, -0.0005] & -0.03 [-0.06, -0.00] \\
 & & & \quad trailing $N-1$ + finish, vs.\ this teacher & 31 & 0.2526 & 21.368 & 25.66 & 3.29 & +0.0026 [+0.0012, +0.0040] & -0.08 [-0.25, +0.08] \\
16 & AYS & 24 & teacher, $N$ nodes & 32 & 0.2516 & 21.346 & 25.87 & 4.03 & -- & -- \\
 & & & \quad $N-1$ nodes + finish & 31 & 0.2505 & 21.258 & 25.80 & 3.09 & -0.0011 [-0.0017, -0.0004] & -0.07 [-0.17, +0.02] \\
 & & & \quad trailing $N-1$ + finish, vs.\ this teacher & 31 & 0.2526 & 21.368 & 25.66 & 3.29 & +0.0010 [-0.0004, +0.0024] & -0.22 [-0.39, -0.05] \\
\bottomrule
\end{tabular}

%% file: supplement/tab/grids_flow.tex
\begin{tabular}{@{}llrrrrrrll@{}}
\toprule
 & $N$ & shift & $\sigma_N$ & \multicolumn{2}{c}{HPSv2.1$\uparrow$} & \multicolumn{2}{c}{KID$\times10^3\downarrow$} & $\Delta$HPSv2.1 [95\% CI] & $\Delta$KID \\
 & & & & teacher & finish & teacher & finish & & \\
\midrule
SD3 & 4 & 1 & 0.25 & 0.1596 & 0.1600 & 30.74\,{\tiny$\pm$1.95} & 33.62\,{\tiny$\pm$2.19} & +0.0004 [-0.0003, +0.0011] & $+2.88\pm0.75$$^{*}$ \\
 & 4 & 2 & 0.40 & 0.1933 & 0.1967 & 15.47\,{\tiny$\pm$0.89} & 14.18\,{\tiny$\pm$0.87} & +0.0034 [+0.0025, +0.0043] & $-1.30\pm0.36$$^{*}$ \\
 & 4 & 3$^{\dagger}$ & 0.50 & 0.2066 & 0.2150 & 12.78\,{\tiny$\pm$0.61} & 10.30\,{\tiny$\pm$0.54} & +0.0084 [+0.0073, +0.0093] & $-2.48\pm0.33$$^{*}$ \\
 & 4 & 4.5 & 0.60 & 0.2156 & 0.2306 & 11.67\,{\tiny$\pm$0.53} & 8.03\,{\tiny$\pm$0.47} & +0.0150 [+0.0139, +0.0162] & $-3.64\pm0.45$$^{*}$ \\
 & 4 & 6 & 0.67 & 0.2182 & 0.2388 & 11.89\,{\tiny$\pm$0.60} & 7.92\,{\tiny$\pm$0.66} & +0.0206 [+0.0192, +0.0220] & $-3.97\pm0.56$$^{*}$ \\
 & 8 & 1 & 0.12 & 0.2181 & 0.2189 & 9.75\,{\tiny$\pm$0.55} & 9.86\,{\tiny$\pm$0.55} & +0.0007 [+0.0004, +0.0011] & $+0.11\pm0.16$ \\
 & 8 & 2 & 0.22 & 0.2473 & 0.2502 & 7.54\,{\tiny$\pm$0.72} & 6.64\,{\tiny$\pm$0.75} & +0.0029 [+0.0019, +0.0039] & $-0.90\pm0.37$$^{*}$ \\
 & 8 & 3$^{\dagger}$ & 0.30 & 0.2572 & 0.2621 & 8.07\,{\tiny$\pm$0.90} & 6.77\,{\tiny$\pm$0.95} & +0.0049 [+0.0039, +0.0058] & $-1.30\pm0.41$$^{*}$ \\
 & 8 & 4.5 & 0.39 & 0.2648 & 0.2699 & 8.60\,{\tiny$\pm$1.05} & 8.25\,{\tiny$\pm$1.12} & +0.0051 [+0.0042, +0.0061] & $-0.35\pm0.50$ \\
 & 8 & 6 & 0.46 & 0.2665 & 0.2738 & 9.52\,{\tiny$\pm$1.10} & 9.75\,{\tiny$\pm$1.27} & +0.0072 [+0.0063, +0.0082] & $+0.23\pm0.55$ \\
\midrule
FLUX.1-dev & 4 & 1 & 0.25 & 0.1433 & 0.1454 & 55.22\,{\tiny$\pm$3.01} & 46.54\,{\tiny$\pm$2.64} & +0.0021 [+0.0009, +0.0032] & $-8.68\pm0.98$$^{*}$ \\
 & 4 & 2 & 0.40 & 0.1836 & 0.1968 & 107.64\,{\tiny$\pm$5.88} & 67.55\,{\tiny$\pm$3.83} & +0.0132 [+0.0118, +0.0145] & $-40.09\pm3.13$$^{*}$ \\
 & 4 & 3.16$^{\dagger}$ & 0.51 & 0.2181 & 0.2344 & 20.52\,{\tiny$\pm$1.39} & 10.83\,{\tiny$\pm$0.82} & +0.0162 [+0.0147, +0.0176] & $-9.69\pm0.73$$^{*}$ \\
 & 4 & 4.5 & 0.60 & 0.2373 & 0.2554 & 11.53\,{\tiny$\pm$0.69} & 7.58\,{\tiny$\pm$0.56} & +0.0181 [+0.0168, +0.0193] & $-3.96\pm0.36$$^{*}$ \\
 & 4 & 6 & 0.67 & 0.2385 & 0.2604 & 43.04\,{\tiny$\pm$2.97} & 17.28\,{\tiny$\pm$1.25} & +0.0219 [+0.0207, +0.0231] & $-25.76\pm2.13$$^{*}$ \\
 & 8 & 1 & 0.12 & 0.2199 & 0.2204 & 19.86\,{\tiny$\pm$1.63} & 18.42\,{\tiny$\pm$1.49} & +0.0004 [+0.0002, +0.0007] & $-1.44\pm0.20$$^{*}$ \\
 & 8 & 2 & 0.22 & 0.2665 & 0.2671 & 8.05\,{\tiny$\pm$0.62} & 7.17\,{\tiny$\pm$0.63} & +0.0006 [+0.0003, +0.0010] & $-0.89\pm0.18$$^{*}$ \\
 & 8 & 3.16$^{\dagger}$ & 0.31 & 0.2804 & 0.2815 & 7.55\,{\tiny$\pm$0.67} & 6.38\,{\tiny$\pm$0.77} & +0.0011 [+0.0007, +0.0016] & $-1.17\pm0.24$$^{*}$ \\
 & 8 & 4.5 & 0.39 & 0.2875 & 0.2905 & 7.82\,{\tiny$\pm$0.65} & 6.55\,{\tiny$\pm$0.74} & +0.0030 [+0.0026, +0.0036] & $-1.27\pm0.28$$^{*}$ \\
 & 8 & 6 & 0.46 & 0.2889 & 0.2939 & 8.84\,{\tiny$\pm$0.69} & 6.99\,{\tiny$\pm$0.75} & +0.0049 [+0.0044, +0.0055] & $-1.86\pm0.26$$^{*}$ \\
\bottomrule
\end{tabular}

%% file: supplement/tab/handoff_full.tex
\begin{tabular}{@{}rrrrrrrr@{}}
\toprule
$t_N$ & NFE teacher / finish & KID$\times10^3$ teacher / finish & HPSv2.1 teacher / finish & $\Delta$HPSv2.1 [95\% CI] & $\Delta$PickScore [95\% CI] & $\Delta$CLIP [95\% CI] & $\Delta$HF ratio [95\% CI] \\
\midrule
62 & 16 / 15 & 4.03 / 2.69 & 0.2443 / 0.2477 & \textbf{+0.0034} [+0.0027, +0.0041] & +0.048 [+0.026, +0.071] & -0.22 [-0.33, -0.11] & +0.016 [+0.015, +0.018] \\
125 & 16 / 15 & 4.83 / 3.08 & 0.2412 / 0.2522 & \textbf{+0.0110} [+0.0101, +0.0119] & +0.292 [+0.267, +0.318] & -0.22 [-0.36, -0.09] & +0.020 [+0.018, +0.021] \\
250 & 16 / 15 & 7.26 / 4.47 & 0.2324 / 0.2574 & +0.0250 [+0.0237, +0.0264] & +0.675 [+0.630, +0.720] & -0.17 [-0.35, +0.01] & +0.030 [+0.027, +0.033] \\
375 & 16 / 15 & 10.87 / 5.20 & 0.2191 / 0.2629 & +0.0438 [+0.0418, +0.0459] & +1.071 [+1.006, +1.140] & -0.04 [-0.25, +0.19] & +0.044 [+0.040, +0.048] \\
500 & 16 / 15 & 17.15 / 6.56 & 0.2030 / 0.2669 & \textbf{+0.0639} [+0.0613, +0.0665] & +1.441 [+1.356, +1.529] & +0.50 [+0.22, +0.78] & +0.053 [+0.048, +0.058] \\
\bottomrule
\end{tabular}

%% file: supplement/tab/family_full.tex
\begin{tabular}{@{}llrrrrrrr@{}}
\toprule
student & node $k$ & NFE & KID$\times10^3$ & $\Delta$HPSv2.1 [95\% CI] & $\Delta$PickScore [95\% CI] & $\Delta$CLIP [95\% CI] & LPIPS to teacher sample & LPIPS to pure student \\
\midrule
teacher, all 8 nodes & -- & 16 & 5.88 & -- & -- & -- & 0 & -- \\
\midrule
Hyper-SD & 1 & 15 & 8.26 & +0.0257 [+0.0228, +0.0286] & +0.356 [+0.275, +0.437] & -0.04 [-0.31, +0.22] & 0.443 & 0.671 \\
 & 2 & 15 & 7.04 & +0.0294 [+0.0265, +0.0322] & +0.418 [+0.340, +0.501] & -0.04 [-0.28, +0.21] & 0.369 & 0.668 \\
 & 4 & 15 & 6.14 & +0.0264 [+0.0245, +0.0283] & +0.504 [+0.449, +0.558] & +0.09 [-0.09, +0.28] & 0.226 & 0.669 \\
 & 6 & 15 & 5.11 & +0.0194 [+0.0182, +0.0207] & +0.465 [+0.429, +0.503] & +0.05 [-0.12, +0.21] & 0.107 & 0.674 \\
 & 7 & 15 & 5.12 & +0.0153 [+0.0143, +0.0163] & +0.383 [+0.352, +0.414] & +0.03 [-0.10, +0.16] & 0.066 & 0.676 \\
 & 8 (finish) & 15 & 4.52 & +0.0158 [+0.0147, +0.0169] & +0.398 [+0.363, +0.434] & -0.16 [-0.30, -0.02] & 0.095 & 0.671 \\
 & pure student, 4 steps & 4 & 9.59 & +0.0598 [+0.0560, +0.0635] & +1.226 [+1.118, +1.334] & -0.31 [-0.65, +0.03] & 0.693 & 0 \\
\midrule
LCM & 1 & 15 & 6.10 & +0.0113 [+0.0089, +0.0136] & +0.095 [+0.033, +0.163] & +0.03 [-0.22, +0.29] & 0.331 & 0.692 \\
 & 2 & 15 & 6.32 & +0.0130 [+0.0107, +0.0153] & +0.115 [+0.058, +0.178] & -0.06 [-0.27, +0.16] & 0.278 & 0.689 \\
 & 4 & 15 & 5.19 & +0.0149 [+0.0135, +0.0164] & +0.224 [+0.182, +0.267] & -0.24 [-0.41, -0.06] & 0.184 & 0.690 \\
 & 6 & 15 & 4.89 & +0.0128 [+0.0118, +0.0137] & +0.236 [+0.208, +0.263] & -0.14 [-0.25, -0.01] & 0.080 & 0.690 \\
 & 7 & 15 & 4.92 & +0.0106 [+0.0099, +0.0114] & +0.209 [+0.188, +0.232] & -0.06 [-0.16, +0.05] & 0.047 & 0.691 \\
 & 8 (finish) & 15 & 4.56 & +0.0118 [+0.0110, +0.0126] & +0.234 [+0.212, +0.258] & -0.13 [-0.24, -0.03] & 0.050 & 0.689 \\
 & pure student, 4 steps & 4 & 11.16 & +0.0132 [+0.0091, +0.0172] & +0.131 [+0.024, +0.233] & -1.19 [-1.56, -0.83] & 0.700 & 0 \\
\midrule
TCD & 1 & 15 & 6.70 & +0.0106 [+0.0082, +0.0130] & +0.125 [+0.057, +0.190] & +0.13 [-0.15, +0.39] & 0.334 & 0.692 \\
 & 2 & 15 & 6.25 & +0.0117 [+0.0097, +0.0138] & +0.134 [+0.076, +0.194] & -0.09 [-0.33, +0.15] & 0.261 & 0.690 \\
 & 4 & 15 & 5.59 & +0.0117 [+0.0104, +0.0130] & +0.167 [+0.128, +0.207] & -0.15 [-0.31, +0.01] & 0.128 & 0.684 \\
 & 6 & 15 & 4.93 & +0.0084 [+0.0076, +0.0092] & +0.144 [+0.121, +0.167] & -0.08 [-0.18, +0.02] & 0.043 & 0.688 \\
 & 7 & 15 & 4.98 & +0.0058 [+0.0053, +0.0064] & +0.110 [+0.094, +0.127] & -0.03 [-0.11, +0.06] & 0.020 & 0.690 \\
 & 8 (finish) & 15 & 4.97 & +0.0045 [+0.0040, +0.0050] & +0.098 [+0.083, +0.114] & -0.03 [-0.10, +0.05] & 0.016 & 0.691 \\
 & pure student, 4 steps & 4 & 7.79 & +0.0226 [+0.0185, +0.0266] & +0.251 [+0.148, +0.353] & -0.86 [-1.22, -0.52] & 0.699 & 0 \\
\bottomrule
\end{tabular}

%% file: supplement/tab/placement_sd3_full.tex
\begin{tabular}{@{}lrrrrrrrrr@{}}
\toprule
Arm & NFE & KID$\times10^3$ & HPSv2.1 & PickScore & CLIP & HF ratio & $\Delta$HPSv2.1 [95\% CI] & $\Delta$PickScore [95\% CI] & $\Delta$CLIP [95\% CI] \\
\midrule
teacher, all 8 nodes & 16 & \textbf{8.03} & 0.2572 & 21.785 & 26.57 & 0.048 & -- & -- & -- \\
student at node 1 & 16 & \textbf{10.22} & 0.2803 & 22.282 & 26.43 & 0.054 & \textbf{+0.0230} [+0.0202, +0.0259] & +0.497 [+0.412, +0.582] & -0.14 [-0.38, +0.09] \\
student at node 4 & 16 & 8.58 & 0.2637 & 21.914 & 26.43 & 0.053 & +0.0065 [+0.0053, +0.0076] & +0.129 [+0.089, +0.169] & -0.14 [-0.29, +0.00] \\
student at node 7 & 16 & 7.11 & 0.2619 & 21.922 & 26.41 & 0.053 & +0.0047 [+0.0038, +0.0056] & +0.137 [+0.103, +0.170] & -0.17 [-0.30, -0.03] \\
student at node 8 (student finish) & 16 & 6.74 & 0.2621 & 21.916 & 26.37 & 0.052 & +0.0049 [+0.0039, +0.0058] & +0.131 [+0.099, +0.163] & -0.21 [-0.35, -0.05] \\
student at nodes 7, 8 & 16 & 5.73 & 0.2642 & 21.987 & 26.24 & 0.059 & +0.0070 [+0.0059, +0.0081] & +0.202 [+0.165, +0.237] & -0.34 [-0.51, -0.16] \\
\bottomrule
\end{tabular}

%% file: supplement/tab/tail_caption.tex
\def\tailcaption{\textbf{Effect of the number of student updates.}
  Results use 100 development prompts with four seeds each.
  In the SD1.5 blocks, the teacher takes the earlier updates and
  the student takes the final updates. In the eight-step SD1.5
  comparison with the four-step Hyper-SD adapter, one student
  update lowers KID from \textbf{7.27} to \textbf{4.64}.
  Giving the student all eight updates raises HPSv2.1 further,
  with higher KID (\textbf{10.44}) and lower DreamSim diversity
  (\textbf{0.346} versus \textbf{0.401} with one student update).
  Differences are paired by prompt and seed against the teacher
  for SD1.5 and against stock DMD2 sampling for SDXL.}%

%% file: supplement/tab/tail.tex
\begin{tabular}{@{}llrrrrrrrll@{}}
\toprule
steps by the student & $w$ & NFE & HPSv2.1 & PickScore & CLIP & KID$\times10^3$ & LPIPS div. & DreamSim div. & $\Delta$HPSv2.1 [95\% CI] & $\Delta$DreamSim div. [95\% CI] \\
\midrule
\multicolumn{11}{@{}l}{\textit{SD1.5, DDIM, $N{=}4$, Hyper-SD 4-step LoRA; differences against the teacher}} \\
none (the teacher) & 5 & 8 & \textbf{0.1962} & 20.37 & 24.87 & \textbf{12.92} & 0.649 & \textbf{0.407} & -- & -- \\
the last (student finish) & 5 & 7 & \textbf{0.2385} & 21.28 & 26.04 & \textbf{5.72} & 0.643 & \textbf{0.397} & +0.0423 [+0.0406, +0.0439] & -0.010 [-0.015, -0.005] \\
the last 2 & 5 & 6 & 0.2680 & 21.80 & 26.03 & 6.00 & 0.653 & 0.377 & +0.0718 [+0.0696, +0.0742] & -0.030 [-0.038, -0.022] \\
all but the first (diversity distillation) & 5 & 5 & 0.2802 & 21.90 & 25.72 & 8.25 & 0.665 & 0.360 & +0.0840 [+0.0814, +0.0867] & -0.047 [-0.057, -0.037] \\
all but the first (diversity distillation) & 1 & 4 & 0.2739 & 21.64 & 25.53 & 7.57 & 0.679 & 0.396 & +0.0777 [+0.0746, +0.0811] & -0.011 [-0.025, +0.003] \\
all & 5 & 4 & 0.2833 & 21.78 & 25.59 & 10.49 & 0.680 & 0.340 & +0.0870 [+0.0840, +0.0902] & -0.067 [-0.081, -0.052] \\
all, stock pipeline & -- & 4 & 0.2831 & 21.80 & 25.54 & 10.42 & 0.683 & 0.333 & -- & -- \\
\midrule
\multicolumn{11}{@{}l}{\textit{SD1.5, DDIM, $N{=}4$, Hyper-SD unified LoRA; differences against the teacher}} \\
none (the teacher) & 5 & 8 & \textbf{0.1962} & 20.37 & 24.87 & \textbf{12.92} & 0.649 & \textbf{0.407} & -- & -- \\
the last (student finish) & 5 & 7 & \textbf{0.2424} & 21.44 & 26.16 & \textbf{5.65} & 0.638 & \textbf{0.393} & +0.0462 [+0.0445, +0.0479] & -0.014 [-0.019, -0.010] \\
the last 2 & 5 & 6 & 0.2712 & 21.95 & 25.99 & 6.41 & 0.637 & 0.363 & +0.0750 [+0.0726, +0.0775] & -0.044 [-0.052, -0.037] \\
all but the first (diversity distillation) & 5 & 5 & 0.2899 & 22.06 & 25.79 & 9.41 & 0.640 & 0.327 & +0.0937 [+0.0907, +0.0967] & -0.080 [-0.092, -0.068] \\
all but the first (diversity distillation) & 1 & 4 & 0.2837 & 21.77 & 25.58 & 10.63 & 0.654 & 0.358 & +0.0875 [+0.0840, +0.0910] & -0.049 [-0.063, -0.035] \\
all & 5 & 4 & 0.2850 & 21.71 & 25.58 & 14.65 & 0.670 & 0.316 & +0.0888 [+0.0853, +0.0923] & -0.091 [-0.104, -0.078] \\
\midrule
\multicolumn{11}{@{}l}{\textit{SD1.5, DDIM, $N{=}8$, Hyper-SD 4-step LoRA; differences against the teacher}} \\
none (the teacher) & 5 & 16 & \textbf{0.2315} & 21.11 & 26.05 & \textbf{7.27} & 0.668 & \textbf{0.410} & -- & -- \\
the last (student finish) & 5 & 15 & \textbf{0.2454} & 21.42 & 25.98 & \textbf{4.64} & 0.653 & \textbf{0.401} & +0.0139 [+0.0129, +0.0149] & -0.009 [-0.012, -0.006] \\
the last 2 & 5 & 14 & 0.2556 & 21.63 & 25.97 & 4.58 & 0.651 & 0.392 & +0.0241 [+0.0227, +0.0256] & -0.019 [-0.023, -0.014] \\
the last 3 & 5 & 13 & 0.2646 & 21.81 & 25.92 & 5.28 & 0.655 & 0.385 & +0.0331 [+0.0314, +0.0349] & -0.025 [-0.030, -0.020] \\
the last 4 & 5 & 12 & 0.2725 & 21.89 & 25.96 & 6.24 & 0.663 & 0.377 & +0.0410 [+0.0390, +0.0430] & -0.033 [-0.039, -0.028] \\
the last 6 & 5 & 10 & 0.2820 & 21.93 & 25.80 & 8.12 & 0.679 & 0.361 & +0.0505 [+0.0481, +0.0529] & -0.049 [-0.058, -0.041] \\
all but the first (diversity distillation) & 5 & 9 & 0.2832 & 21.85 & 25.62 & 9.11 & 0.683 & 0.350 & +0.0517 [+0.0490, +0.0542] & -0.061 [-0.072, -0.051] \\
all but the first (diversity distillation) & 1 & 8 & 0.2796 & 21.67 & 25.29 & 8.95 & 0.699 & 0.386 & +0.0482 [+0.0451, +0.0514] & -0.024 [-0.038, -0.010] \\
all & 5 & 8 & 0.2836 & 21.79 & 25.47 & 10.44 & 0.696 & 0.346 & +0.0521 [+0.0493, +0.0549] & -0.064 [-0.078, -0.051] \\
\midrule
\multicolumn{11}{@{}l}{\textit{SD1.5, DDIM, $N{=}8$, Hyper-SD unified LoRA; differences against the teacher}} \\
none (the teacher) & 5 & 16 & \textbf{0.2315} & 21.11 & 26.05 & \textbf{7.27} & 0.668 & \textbf{0.410} & -- & -- \\
the last (student finish) & 5 & 15 & \textbf{0.2475} & 21.53 & 25.97 & \textbf{4.79} & 0.651 & \textbf{0.401} & +0.0160 [+0.0151, +0.0170] & -0.009 [-0.013, -0.006] \\
the last 2 & 5 & 14 & 0.2568 & 21.72 & 25.92 & 5.01 & 0.644 & 0.390 & +0.0253 [+0.0239, +0.0268] & -0.021 [-0.025, -0.016] \\
the last 3 & 5 & 13 & 0.2657 & 21.86 & 25.88 & 5.48 & 0.641 & 0.380 & +0.0342 [+0.0323, +0.0361] & -0.031 [-0.036, -0.025] \\
the last 4 & 5 & 12 & 0.2742 & 21.91 & 25.87 & 6.34 & 0.641 & 0.367 & +0.0427 [+0.0404, +0.0448] & -0.043 [-0.050, -0.037] \\
the last 6 & 5 & 10 & 0.2845 & 21.85 & 25.75 & 10.32 & 0.643 & 0.337 & +0.0531 [+0.0504, +0.0557] & -0.073 [-0.084, -0.062] \\
all but the first (diversity distillation) & 5 & 9 & 0.2842 & 21.71 & 25.63 & 13.09 & 0.649 & 0.327 & +0.0528 [+0.0498, +0.0559] & -0.083 [-0.095, -0.071] \\
all but the first (diversity distillation) & 1 & 8 & 0.2816 & 21.54 & 25.58 & 15.55 & 0.663 & 0.348 & +0.0502 [+0.0468, +0.0535] & -0.062 [-0.077, -0.048] \\
all & 5 & 8 & 0.2809 & 21.57 & 25.39 & 16.24 & 0.665 & 0.325 & +0.0494 [+0.0461, +0.0529] & -0.085 [-0.099, -0.072] \\
\midrule
\multicolumn{11}{@{}l}{\textit{SDXL with DMD2, 100 prompts $\times$ 4 seeds; differences against DMD2 alone (stock pipeline)}} \\
DMD2 alone, 4 steps (stock pipeline) & -- & 4 & 0.3014 & 22.86 & 26.16 & 6.25 & 0.608 & 0.263 & -- & -- \\
DMD2 alone, 4 steps (re-noising walk) & -- & 4 & 0.3015 & 22.89 & 26.16 & 6.29 & 0.606 & 0.264 & +0.0001 [-0.0019, +0.0022] & +0.001 [-0.011, +0.013] \\
Hyper-SDXL alone, 4 steps (DDIM walk) & -- & 4 & 0.3130 & 22.92 & 26.27 & 8.97 & 0.586 & 0.246 & +0.0116 [+0.0089, +0.0142] & -0.018 [-0.032, -0.002] \\
diversity distillation: base step 1, DMD2 steps 2 to 4 & 1 & 4 & 0.2873 & 22.71 & 26.51 & 4.53 & 0.588 & 0.283 & -0.0142 [-0.0168, -0.0116] & +0.020 [+0.008, +0.032] \\
diversity distillation: base step 1, DMD2 steps 2 to 4 & 5 & 5 & 0.2825 & 22.53 & 26.20 & 4.30 & 0.613 & 0.318 & -0.0189 [-0.0218, -0.0161] & +0.055 [+0.042, +0.069] \\
diversity distillation: base step 1, Hyper-SDXL steps 2 to 4 & 1 & 4 & 0.2813 & 22.38 & 25.93 & 6.85 & 0.593 & 0.328 & -0.0201 [-0.0236, -0.0168] & +0.064 [+0.047, +0.082] \\
teacher, $N{=}4$ & 5 & 8 & 0.2209 & 21.21 & 25.95 & 10.37 & 0.598 & 0.356 & -0.0806 [-0.0839, -0.0773] & +0.093 [+0.075, +0.110] \\
teacher, $N{=}4$, DMD2 finish & 5 & 7 & 0.2557 & 22.00 & 25.95 & 5.42 & 0.586 & 0.346 & -0.0458 [-0.0490, -0.0427] & +0.083 [+0.064, +0.100] \\
teacher, $N{=}8$ & 5 & 16 & 0.2675 & 22.21 & 26.49 & 5.88 & 0.606 & 0.331 & -0.0340 [-0.0370, -0.0311] & +0.068 [+0.053, +0.084] \\
teacher, $N{=}8$, DMD2 finish & 5 & 15 & 0.2765 & 22.52 & 26.03 & 5.30 & 0.595 & 0.329 & -0.0250 [-0.0280, -0.0221] & +0.066 [+0.051, +0.082] \\
teacher, $N{=}25$ & 5 & 50 & 0.2804 & 22.62 & 26.18 & 6.10 & 0.606 & 0.319 & -0.0210 [-0.0240, -0.0183] & +0.055 [+0.040, +0.071] \\
\bottomrule
\end{tabular}

%% file: supplement/tab/cfg_solver_full.tex
\begin{tabular}{@{}lllrrrrrrr@{}}
\toprule
$N$ & CFG $w$ & solver & NFE teacher / finish & KID$\times10^3$ teacher / finish & HPSv2.1 teacher / finish & $\Delta$HPSv2.1 [95\% CI] & $\Delta$PickScore [95\% CI] & $\Delta$CLIP [95\% CI] & $\Delta$HF ratio [95\% CI] \\
\midrule
4 & 3 & DPM-Solver++ & 8 / 7 & 12.09 / 3.23 & 0.1894 / 0.2377 & +0.0483 [+0.0463, +0.0504] & +1.018 [+0.954, +1.085] & +0.89 [+0.63, +1.16] & +0.045 [+0.041, +0.048] \\
4 & 5 & DDIM & 8 / 7 & 11.96 / 4.44 & 0.1947 / 0.2391 & +0.0444 [+0.0425, +0.0464] & +1.002 [+0.938, +1.066] & +0.95 [+0.67, +1.20] & +0.029 [+0.026, +0.032] \\
4 & 7.5 & DPM-Solver++ & 8 / 7 & 11.08 / 4.92 & 0.2124 / 0.2421 & +0.0297 [+0.0279, +0.0315] & +0.717 [+0.664, +0.773] & +0.38 [+0.16, +0.60] & +0.021 [+0.019, +0.024] \\
8 & 3 & DPM-Solver++ & 16 / 15 & 3.74 / 2.14 & 0.2291 / 0.2417 & +0.0126 [+0.0116, +0.0135] & +0.318 [+0.286, +0.350] & -0.02 [-0.18, +0.15] & +0.026 [+0.024, +0.028] \\
8 & 5 & DDIM & 16 / 15 & 5.74 / 4.61 & 0.2295 / 0.2453 & +0.0158 [+0.0147, +0.0169] & +0.389 [+0.355, +0.426] & -0.18 [-0.32, -0.04] & +0.019 [+0.017, +0.021] \\
8 & 7.5 & DPM-Solver++ & 16 / 15 & 6.45 / 4.67 & 0.2497 / 0.2589 & +0.0092 [+0.0084, +0.0100] & +0.255 [+0.228, +0.281] & -0.21 [-0.33, -0.09] & +0.014 [+0.013, +0.016] \\
\bottomrule
\end{tabular}

%% file: supplement/tab/heldout_se_display.tex
\begin{tabular}{@{}lrrrrrllll@{}}
\toprule
Arm & NFE & HPS$\uparrow$ & Pick$\uparrow$ & CLIP$\uparrow$ & FID$\downarrow$ & KID$\times10^3\downarrow$ & $\Delta$KID (paired) & $\Delta$KID to $N=25$ & $\Delta$HPS to $N=25$ [95\% CI] \\
\midrule
teacher, $N{=}4$ & 8 & 0.2088 & 20.46 & 25.38 & 49.7 & \textbf{8.12}\,{\scriptsize$\pm$0.16} & -- & $+4.18\pm0.24$$^{*}$ & -0.0450 [-0.0461, -0.0439] \\
\quad Hyper-SD finish & 7 & 0.2471 & 21.36 & 25.86 & 38.7 & \textbf{3.44}\,{\scriptsize$\pm$0.17} & $-4.68\pm0.28$$^{*}$ & $-0.50\pm0.14$$^{*}$ & -0.0067 [-0.0077, -0.0057] \\
\quad LCM finish & 7 & 0.2323 & 20.88 & 25.49 & 40.0 & \textbf{3.28}\,{\scriptsize$\pm$0.10} & $-4.85\pm0.20$$^{*}$ & $-0.67\pm0.12$$^{*}$ & -0.0215 [-0.0226, -0.0205] \\
\quad TCD finish & 7 & 0.2208 & 20.67 & 25.44 & 43.1 & 4.66\,{\scriptsize$\pm$0.08} & $-3.47\pm0.14$$^{*}$ & $+0.71\pm0.15$$^{*}$ & -0.0331 [-0.0342, -0.0320] \\
\midrule
teacher, $N{=}8$ & 16 & 0.2431 & 21.14 & 26.14 & 41.2 & 4.44\,{\scriptsize$\pm$0.11} & -- & $+0.50\pm0.11$$^{*}$ & -0.0108 [-0.0115, -0.0100] \\
\quad Hyper-SD finish & 15 & 0.2540 & 21.45 & 25.95 & 37.7 & \textbf{3.14}\,{\scriptsize$\pm$0.19} & $-1.30\pm0.14$$^{*}$ & $-0.80\pm0.15$$^{*}$ & +0.0001 [-0.0006, +0.0009] \\
\quad LCM finish & 15 & 0.2512 & 21.30 & 25.96 & 38.8 & \textbf{3.59}\,{\scriptsize$\pm$0.15} & $-0.86\pm0.08$$^{*}$ & $-0.36\pm0.11$$^{*}$ & -0.0027 [-0.0034, -0.0020] \\
\quad TCD finish & 15 & 0.2461 & 21.21 & 26.03 & 39.4 & 3.71\,{\scriptsize$\pm$0.13} & $-0.73\pm0.05$$^{*}$ & $-0.23\pm0.10$$^{*}$ & -0.0078 [-0.0085, -0.0070] \\
\midrule
teacher, $N{=}25$ & 50 & 0.2539 & 21.39 & 26.11 & 39.5 & 3.94\,{\scriptsize$\pm$0.15} & -- & -- & -- \\
Hyper-SD alone, 4 steps & 4 & 0.2825 & 21.69 & 25.67 & 48.4 & 8.43\,{\scriptsize$\pm$0.16} & -- & $+4.49\pm0.15$$^{*}$ & +0.0286 [+0.0275, +0.0298] \\
LCM alone, 4 steps & 4 & 0.2431 & 21.11 & 24.92 & 49.6 & 9.18\,{\scriptsize$\pm$0.18} & -- & $+5.23\pm0.18$$^{*}$ & -0.0108 [-0.0121, -0.0095] \\
Hyper-SD alone, 8 steps & 8 & 0.2802 & 21.64 & 25.68 & 50.2 & 9.68\,{\scriptsize$\pm$0.19} & $+1.56\pm0.26$$^{*}$ & $+5.73\pm0.16$$^{*}$ & +0.0263 [+0.0252, +0.0275] \\
LCM alone, 8 steps & 8 & 0.2500 & 21.13 & 24.53 & 56.0 & 12.35\,{\scriptsize$\pm$0.18} & $+4.23\pm0.23$$^{*}$ & $+8.41\pm0.20$$^{*}$ & -0.0039 [-0.0053, -0.0024] \\
Hyper-SD-CFG alone, 8 steps & 16 & 0.2754 & 21.73 & 26.06 & 44.2 & 7.74\,{\scriptsize$\pm$0.26} & $+3.30\pm0.22$$^{*}$ & $+3.79\pm0.21$$^{*}$ & +0.0215 [+0.0205, +0.0226] \\
\bottomrule
\end{tabular}

%% file: supplement/tab/app_custom.tex
\begin{tabular}{@{}lrrrrrlll@{}}
\toprule
Arm & NFE & HPSv2.1$\uparrow$ & PickScore$\uparrow$ & CLIP$\uparrow$ & KID to own$\,\times10^3\downarrow$ & $\Delta$HPSv2.1 [95\% CI] & $\Delta$CLIP [95\% CI] & $\Delta$KID to own \\
\midrule
\multicolumn{9}{@{}l}{\emph{SD1.5 base model (the adapters were distilled from it)}} \\
base model, $N{=}4$ & 8 & 0.2098 & 20.47 & 25.49 & 5.54\,{\tiny$\pm$0.67} & -- & -- & -- \\
\quad $N{-}1$ + Hyper-SD finish & 7 & 0.2462 & 21.35 & 25.96 & 1.81\,{\tiny$\pm$0.19} & +0.0365 [+0.0348, +0.0381] & +0.46 [+0.20, +0.72] & $-3.73\pm0.64$$^{*}$ \\
\quad $N{-}1$ + LCM finish & 7 & 0.2325 & 20.88 & 25.62 & 1.14\,{\tiny$\pm$0.27} & +0.0227 [+0.0214, +0.0240] & +0.13 [-0.06, +0.33] & $-4.40\pm0.49$$^{*}$ \\
base model, $N{=}8$ & 16 & 0.2424 & 21.16 & 26.25 & 0.39\,{\tiny$\pm$0.18} & -- & -- & -- \\
\quad $N{-}1$ + Hyper-SD finish & 15 & 0.2523 & 21.47 & 26.03 & 1.23\,{\tiny$\pm$0.20} & +0.0099 [+0.0091, +0.0108] & -0.22 [-0.36, -0.09] & $+0.84\pm0.27$$^{*}$ \\
\quad $N{-}1$ + LCM finish & 15 & 0.2503 & 21.32 & 26.07 & 0.12\,{\tiny$\pm$0.14} & +0.0079 [+0.0073, +0.0084] & -0.18 [-0.26, -0.09] & $-0.27\pm0.19$ \\
base model, $N{=}25$ & 50 & 0.2535 & 21.40 & 26.31 & 0.13\,{\tiny$\pm$0.12} & -- & -- & -- \\
Hyper-SD adapter alone, 4 steps & 4 & 0.2817 & 21.70 & 25.85 & 1.99\,{\tiny$\pm$0.17} & +0.0393 [+0.0361, +0.0425] & -0.40 [-0.70, -0.12] & $+1.60\pm0.24$$^{*}$ \\
LCM adapter alone, 4 steps & 4 & 0.2408 & 21.04 & 25.01 & 2.46\,{\tiny$\pm$0.25} & -0.0016 [-0.0052, +0.0019] & -1.24 [-1.57, -0.92] & $+2.07\pm0.33$$^{*}$ \\
Hyper-SD adapter alone, 8 steps & 8 & 0.2761 & 21.58 & 25.67 & 1.95\,{\tiny$\pm$0.21} & +0.0663 [+0.0628, +0.0700] & +0.18 [-0.15, +0.51] & $-3.59\pm0.76$$^{*}$ \\
LCM adapter alone, 8 steps & 8 & 0.2471 & 21.10 & 24.55 & 3.58\,{\tiny$\pm$0.22} & +0.0374 [+0.0331, +0.0418] & -0.94 [-1.32, -0.57] & $-1.95\pm0.71$$^{*}$ \\
Hyper-SD guided adapter alone, 8 steps & 16 & 0.2733 & 21.72 & 26.15 & 1.45\,{\tiny$\pm$0.36} & +0.0309 [+0.0282, +0.0338] & -0.10 [-0.38, +0.18] & $+1.06\pm0.45$$^{*}$ \\
\midrule
\multicolumn{9}{@{}l}{\emph{DreamShaper 8 (community fine-tune of SD1.5)}} \\
fine-tune, $N{=}4$ & 8 & 0.2473 & 21.12 & 25.80 & 4.75\,{\tiny$\pm$0.70} & -- & -- & -- \\
\quad $N{-}1$ + Hyper-SD finish & 7 & 0.2720 & 22.03 & 26.02 & 3.25\,{\tiny$\pm$0.24} & +0.0247 [+0.0230, +0.0264] & +0.22 [+0.02, +0.44] & $-1.49\pm0.66$$^{*}$ \\
\quad $N{-}1$ + LCM finish & 7 & 0.2622 & 21.57 & 25.76 & 0.79\,{\tiny$\pm$0.21} & +0.0149 [+0.0136, +0.0161] & -0.04 [-0.22, +0.14] & $-3.96\pm0.57$$^{*}$ \\
fine-tune, $N{=}8$ & 16 & 0.2771 & 22.04 & 26.58 & 0.36\,{\tiny$\pm$0.26} & -- & -- & -- \\
\quad $N{-}1$ + Hyper-SD finish & 15 & 0.2839 & 22.44 & 26.45 & 1.88\,{\tiny$\pm$0.21} & +0.0068 [+0.0058, +0.0077] & -0.13 [-0.27, +0.01] & $+1.53\pm0.35$$^{*}$ \\
\quad $N{-}1$ + LCM finish & 15 & 0.2840 & 22.24 & 26.44 & 0.11\,{\tiny$\pm$0.18} & +0.0069 [+0.0063, +0.0074] & -0.14 [-0.23, -0.05] & $-0.25\pm0.16$ \\
fine-tune, $N{=}25$ & 50 & 0.2839 & 22.26 & 26.77 & -0.03\,{\tiny$\pm$0.16} & -- & -- & -- \\
Hyper-SD adapter alone, 4 steps & 4 & 0.2898 & 22.16 & 25.84 & 4.15\,{\tiny$\pm$0.35} & +0.0127 [+0.0100, +0.0154] & -0.74 [-1.04, -0.45] & $+3.79\pm0.29$$^{*}$ \\
LCM adapter alone, 4 steps & 4 & 0.2660 & 22.05 & 25.57 & 1.78\,{\tiny$\pm$0.23} & -0.0111 [-0.0142, -0.0079] & -1.01 [-1.30, -0.68] & $+1.42\pm0.34$$^{*}$ \\
Hyper-SD adapter alone, 8 steps & 8 & 0.3068 & 22.42 & 25.88 & 1.38\,{\tiny$\pm$0.18} & +0.0595 [+0.0563, +0.0626] & +0.08 [-0.20, +0.36] & $-3.37\pm0.69$$^{*}$ \\
LCM adapter alone, 8 steps & 8 & 0.2751 & 22.21 & 25.14 & 1.47\,{\tiny$\pm$0.22} & +0.0277 [+0.0243, +0.0314] & -0.66 [-1.00, -0.33] & $-3.28\pm0.78$$^{*}$ \\
Hyper-SD guided adapter alone, 8 steps & 16 & 0.2907 & 22.36 & 26.59 & 0.72\,{\tiny$\pm$0.17} & +0.0136 [+0.0113, +0.0160] & +0.01 [-0.25, +0.27] & $+0.36\pm0.30$ \\
DreamShaper 8 LCM (its author's variant) alone, 4 steps & 4 & 0.2646 & 22.05 & 25.56 & 1.68\,{\tiny$\pm$0.22} & -0.0125 [-0.0160, -0.0089] & -1.02 [-1.37, -0.67] & $+1.32\pm0.28$$^{*}$ \\
DreamShaper 8 LCM alone, 8 steps & 8 & 0.2775 & 22.28 & 25.31 & 1.79\,{\tiny$\pm$0.19} & +0.0004 [-0.0029, +0.0038] & -1.27 [-1.61, -0.91] & $+1.44\pm0.30$$^{*}$ \\
DreamShaper 8 LCM alone, 15 steps at guidance 2 (model card) & 30 & 0.2916 & 22.33 & 25.98 & 2.02\,{\tiny$\pm$0.37} & +0.0145 [+0.0114, +0.0178] & -0.60 [-0.92, -0.30] & $+1.66\pm0.31$$^{*}$ \\
\midrule
\multicolumn{9}{@{}l}{\emph{Realistic Vision 5.1 (community fine-tune of SD1.5)}} \\
fine-tune, $N{=}4$ & 8 & 0.2342 & 21.08 & 26.04 & 4.59\,{\tiny$\pm$0.70} & -- & -- & -- \\
\quad $N{-}1$ + Hyper-SD finish & 7 & 0.2600 & 21.96 & 26.07 & 2.30\,{\tiny$\pm$0.19} & +0.0258 [+0.0241, +0.0276] & +0.03 [-0.18, +0.24] & $-2.29\pm0.66$$^{*}$ \\
\quad $N{-}1$ + LCM finish & 7 & 0.2473 & 21.49 & 25.95 & 1.14\,{\tiny$\pm$0.32} & +0.0131 [+0.0118, +0.0143] & -0.10 [-0.25, +0.06] & $-3.45\pm0.48$$^{*}$ \\
fine-tune, $N{=}8$ & 16 & 0.2652 & 22.05 & 26.73 & 0.10\,{\tiny$\pm$0.12} & -- & -- & -- \\
\quad $N{-}1$ + Hyper-SD finish & 15 & 0.2719 & 22.47 & 26.43 & 1.63\,{\tiny$\pm$0.24} & +0.0067 [+0.0057, +0.0077] & -0.31 [-0.45, -0.16] & $+1.53\pm0.29$$^{*}$ \\
\quad $N{-}1$ + LCM finish & 15 & 0.2707 & 22.30 & 26.49 & 0.07\,{\tiny$\pm$0.14} & +0.0055 [+0.0048, +0.0061] & -0.24 [-0.35, -0.15] & $-0.03\pm0.18$ \\
fine-tune, $N{=}25$ & 50 & 0.2742 & 22.38 & 26.94 & 0.00\,{\tiny$\pm$0.13} & -- & -- & -- \\
Hyper-SD adapter alone, 4 steps & 4 & 0.2891 & 22.30 & 25.79 & 3.00\,{\tiny$\pm$0.21} & +0.0239 [+0.0209, +0.0271] & -0.94 [-1.24, -0.66] & $+2.90\pm0.20$$^{*}$ \\
LCM adapter alone, 4 steps & 4 & 0.2531 & 21.93 & 25.72 & 1.45\,{\tiny$\pm$0.22} & -0.0121 [-0.0151, -0.0089] & -1.01 [-1.31, -0.71] & $+1.34\pm0.26$$^{*}$ \\
Hyper-SD adapter alone, 8 steps & 8 & 0.3033 & 22.64 & 26.17 & 1.06\,{\tiny$\pm$0.15} & +0.0690 [+0.0656, +0.0726] & +0.12 [-0.21, +0.48] & $-3.54\pm0.70$$^{*}$ \\
LCM adapter alone, 8 steps & 8 & 0.2638 & 22.20 & 25.46 & 1.25\,{\tiny$\pm$0.21} & +0.0295 [+0.0260, +0.0331] & -0.59 [-0.94, -0.23] & $-3.35\pm0.79$$^{*}$ \\
Hyper-SD guided adapter alone, 8 steps & 16 & 0.2864 & 22.54 & 26.69 & 0.51\,{\tiny$\pm$0.16} & +0.0211 [+0.0190, +0.0234] & -0.04 [-0.30, +0.20] & $+0.41\pm0.19$$^{*}$ \\
\bottomrule
\end{tabular}

%% file: supplement/tab/app_own.tex
\begin{tabular}{@{}lrrrrrlll@{}}
\toprule
Arm & NFE & HPSv2.1$\uparrow$ & PickScore$\uparrow$ & CLIP$\uparrow$ & KID to own$\,\times10^3\downarrow$ & $\Delta$HPSv2.1 [95\% CI] & $\Delta$CLIP [95\% CI] & $\Delta$KID to own \\
\midrule
\multicolumn{9}{@{}l}{\emph{SDXL base model}} \\
teacher, $N{=}4$ & 8 & 0.2228 & 21.19 & 26.41 & 5.78\,{\tiny$\pm$0.88} & -- & -- & -- \\
\quad $N{-}1$ + DMD2 finish & 7 & 0.2558 & 21.92 & 26.21 & 2.08\,{\tiny$\pm$0.37} & +0.0330 [+0.0315, +0.0345] & -0.20 [-0.40, +0.01] & $-3.70\pm0.71$$^{*}$ \\
\quad $N{-}1$ + Hyper-SDXL finish & 7 & 0.2472 & 21.72 & 26.12 & 2.14\,{\tiny$\pm$0.55} & +0.0245 [+0.0233, +0.0256] & -0.29 [-0.44, -0.13] & $-3.64\pm0.53$$^{*}$ \\
\quad $N{-}1$ + Lightning finish & 7 & 0.2351 & 21.45 & 25.77 & 5.25\,{\tiny$\pm$1.04} & +0.0123 [+0.0112, +0.0135] & -0.64 [-0.83, -0.46] & $-0.54\pm0.58$ \\
teacher, $N{=}8$ & 16 & 0.2666 & 22.10 & 26.86 & 0.47\,{\tiny$\pm$0.37} & -- & -- & -- \\
\quad $N{-}1$ + DMD2 finish & 15 & 0.2755 & 22.39 & 26.33 & -0.37\,{\tiny$\pm$0.25} & +0.0089 [+0.0081, +0.0098] & -0.52 [-0.68, -0.37] & $-0.85\pm0.31$$^{*}$ \\
\quad $N{-}1$ + Hyper-SDXL finish & 15 & 0.2730 & 22.32 & 26.48 & -0.28\,{\tiny$\pm$0.27} & +0.0064 [+0.0057, +0.0070] & -0.38 [-0.52, -0.25] & $-0.75\pm0.21$$^{*}$ \\
\quad $N{-}1$ + Lightning finish & 15 & 0.2633 & 22.06 & 26.35 & 1.79\,{\tiny$\pm$0.44} & -0.0033 [-0.0043, -0.0025] & -0.50 [-0.63, -0.37] & $+1.32\pm0.28$$^{*}$ \\
teacher, $N{=}25$ & 50 & 0.2821 & 22.59 & 26.56 & -0.85\,{\tiny$\pm$0.26} & -- & -- & -- \\
DMD2 alone, 4 steps & 4 & 0.3003 & 22.71 & 26.62 & 1.32\,{\tiny$\pm$0.64} & +0.0336 [+0.0299, +0.0372] & -0.24 [-0.54, +0.07] & $+0.85\pm0.85$ \\
Hyper-SDXL alone, 4 steps & 4 & 0.3117 & 22.87 & 26.35 & 0.63\,{\tiny$\pm$0.44} & +0.0450 [+0.0413, +0.0486] & -0.51 [-0.80, -0.19] & $+0.15\pm0.64$ \\
Lightning alone, 4 steps & 4 & 0.2867 & 22.61 & 26.11 & -0.30\,{\tiny$\pm$0.33} & +0.0200 [+0.0164, +0.0236] & -0.74 [-1.04, -0.45] & $-0.78\pm0.53$ \\
diversity distillation: base step 1, DMD2 steps 2-4 & 4 & 0.2876 & 22.58 & 26.69 & 2.24\,{\tiny$\pm$0.41} & +0.0210 [+0.0178, +0.0241] & -0.17 [-0.44, +0.11] & $+1.76\pm0.57$$^{*}$ \\
\midrule
\multicolumn{9}{@{}l}{\emph{SD3-medium}} \\
teacher, $N{=}4$ & 8 & 0.2098 & 20.63 & 25.58 & 11.30\,{\tiny$\pm$1.50} & -- & -- & -- \\
\quad $N{-}1$ + Hyper-SD3 finish & 8 & 0.2177 & 20.78 & 25.55 & 9.53\,{\tiny$\pm$1.47} & +0.0079 [+0.0068, +0.0090] & -0.02 [-0.21, +0.15] & $-1.78\pm0.62$$^{*}$ \\
teacher, $N{=}8$ & 16 & 0.2620 & 21.84 & 26.86 & 0.38\,{\tiny$\pm$0.36} & -- & -- & -- \\
\quad $N{-}1$ + Hyper-SD3 finish & 16 & 0.2656 & 21.93 & 26.67 & 0.16\,{\tiny$\pm$0.34} & +0.0036 [+0.0028, +0.0045] & -0.19 [-0.32, -0.06] & $-0.22\pm0.17$ \\
teacher, $N{=}28$ & 56 & 0.2902 & 22.53 & 26.61 & -0.97\,{\tiny$\pm$0.21} & -- & -- & -- \\
Hyper-SD3 4-step LoRA alone (CFG 3) & 8 & 0.2800 & 22.18 & 26.34 & -0.11\,{\tiny$\pm$0.27} & +0.0180 [+0.0150, +0.0215] & -0.52 [-0.82, -0.21] & $-0.49\pm0.36$ \\
Hyper-SD3 8-step LoRA alone (CFG 5) & 16 & 0.2924 & 22.51 & 26.33 & -0.46\,{\tiny$\pm$0.22} & +0.0304 [+0.0273, +0.0340] & -0.53 [-0.83, -0.23] & $-0.84\pm0.40$$^{*}$ \\
\bottomrule
\end{tabular}

%% file: supplement/tab/app_control.tex
\begin{tabular}{@{}lrrrrrrll@{}}
\toprule
Arm & NFE & Edge F1$\uparrow$ & HPSv2.1$\uparrow$ & PickScore$\uparrow$ & CLIP$\uparrow$ & KID$\times10^3\downarrow$ & $\Delta$Edge F1 [95\% CI] & $\Delta$HPSv2.1 [95\% CI] \\
\midrule
teacher + ControlNet, $N{=}4$ & 8 & \textbf{0.678} & 0.2275 & 20.82 & 25.71 & \textbf{5.16}\,{\tiny$\pm$0.33} & -- & -- \\
\quad $N{-}1$ + Hyper-SD finish (with ControlNet) & 7 & \textbf{0.824} & 0.2429 & 21.25 & 25.54 & \textbf{1.91}\,{\tiny$\pm$0.23} & +0.146 [+0.132, +0.162] & +0.0154 [+0.0143, +0.0166] \\
\quad $N{-}1$ + Hyper-SD finish (student call without ControlNet) & 7 & \textbf{0.641} & 0.2536 & 21.57 & 25.86 & \textbf{2.59}\,{\tiny$\pm$0.45} & -0.037 [-0.056, -0.017] & +0.0261 [+0.0245, +0.0277] \\
\quad $N{-}1$ + LCM finish (with ControlNet) & 7 & 0.823 & 0.2399 & 21.04 & 25.39 & 2.22\,{\tiny$\pm$0.20} & +0.146 [+0.131, +0.161] & +0.0124 [+0.0115, +0.0134] \\
teacher + ControlNet, $N{=}8$ & 16 & 0.783 & 0.2372 & 21.05 & 25.79 & 3.56\,{\tiny$\pm$0.31} & -- & -- \\
\quad $N{-}1$ + Hyper-SD finish (with ControlNet) & 15 & \textbf{0.822} & 0.2445 & 21.27 & 25.60 & \textbf{1.76}\,{\tiny$\pm$0.20} & +0.039 [+0.031, +0.048] & +0.0073 [+0.0065, +0.0081] \\
\quad $N{-}1$ + Hyper-SD finish (student call without ControlNet) & 15 & \textbf{0.727} & 0.2488 & 21.40 & 25.71 & \textbf{1.98}\,{\tiny$\pm$0.24} & -0.056 [-0.066, -0.045] & +0.0116 [+0.0106, +0.0126] \\
\quad $N{-}1$ + LCM finish (with ControlNet) & 15 & 0.822 & 0.2431 & 21.14 & 25.55 & 2.18\,{\tiny$\pm$0.22} & +0.039 [+0.031, +0.047] & +0.0058 [+0.0052, +0.0065] \\
\midrule
teacher + ControlNet, $N{=}25$ & 50 & 0.804 & 0.2411 & 21.11 & 25.59 & 2.54\,{\tiny$\pm$0.27} & -- & -- \\
Hyper-SD alone + ControlNet, 4 steps & 4 & 0.867 & 0.2513 & 20.95 & 24.80 & 6.06\,{\tiny$\pm$0.49} & +0.084 [+0.070, +0.096] & +0.0140 [+0.0118, +0.0163] \\
LCM alone + ControlNet, 4 steps & 4 & 0.895 & 0.2459 & 20.86 & 24.79 & 4.78\,{\tiny$\pm$0.39} & +0.112 [+0.102, +0.122] & +0.0087 [+0.0064, +0.0110] \\
Hyper-SD alone + ControlNet, 8 steps & 8 & 0.869 & 0.2551 & 20.89 & 24.95 & 7.60\,{\tiny$\pm$0.55} & +0.192 [+0.171, +0.215] & +0.0277 [+0.0255, +0.0298] \\
LCM alone + ControlNet, 8 steps & 8 & 0.899 & 0.2476 & 20.87 & 24.62 & 5.76\,{\tiny$\pm$0.50} & +0.222 [+0.203, +0.241] & +0.0201 [+0.0177, +0.0225] \\
Hyper-SD guided alone + ControlNet, 8 steps & 16 & 0.853 & 0.2518 & 21.25 & 25.77 & 3.86\,{\tiny$\pm$0.24} & +0.069 [+0.059, +0.079] & +0.0145 [+0.0134, +0.0158] \\
\midrule
no ControlNet: teacher, $N{=}4$ & 8 & 0.184 & 0.2098 & 20.47 & 25.49 & 8.24\,{\tiny$\pm$0.39} & -- & -- \\
no ControlNet: teacher, $N{=}8$ & 16 & 0.272 & 0.2424 & 21.16 & 26.25 & 5.14\,{\tiny$\pm$0.43} & -- & -- \\
no ControlNet: Hyper-SD alone, 4 steps & 4 & 0.365 & 0.2817 & 21.70 & 25.85 & 9.43\,{\tiny$\pm$0.56} & -- & -- \\
\bottomrule
\end{tabular}

%% file: supplement/tab/app_sdedit.tex
\begin{tabular}{@{}llrrrrrrr@{}}
\toprule
$t_r$ & $N$ & NFE teacher / finish & KID$\times10^3$ teacher / finish & source LPIPS teacher / finish & $\Delta$HPSv2.1 [95\% CI] & $\Delta$PickScore & $\Delta$CLIP [95\% CI] & $\Delta$source LPIPS [95\% CI] \\
\midrule
0.6 & 4 & 8 / 7 & 4.16 / 2.85 & 0.390 / 0.359 & +0.0142 [+0.0132, +0.0152] & +0.412 & -0.25 [-0.42, -0.07] & -0.031 [-0.034, -0.028] \\
0.6 & 8 & 16 / 15 & 2.72 / 1.68 & 0.372 / 0.361 & +0.0052 [+0.0044, +0.0061] & +0.107 & -0.19 [-0.31, -0.06] & -0.011 [-0.013, -0.009] \\
0.75 & 4 & 8 / 7 & 5.84 / 3.46 & 0.517 / 0.483 & +0.0205 [+0.0193, +0.0217] & +0.583 & -0.12 [-0.32, +0.07] & -0.035 [-0.039, -0.031] \\
0.75 & 8 & 16 / 15 & 3.35 / 2.38 & 0.499 / 0.483 & +0.0070 [+0.0062, +0.0078] & +0.208 & -0.21 [-0.34, -0.08] & -0.016 [-0.018, -0.014] \\
\bottomrule
\end{tabular}